\documentclass[10pt,twocolumn,letterpaper]{article}

\usepackage[pagenumbers]{cvpr}

\usepackage{multirow}
\usepackage{makecell}
\usepackage{array}
\usepackage{colortbl}   \usepackage{placeins}
 
\definecolor{cvprblue}{rgb}{0.21,0.49,0.74}
\usepackage[breaklinks,colorlinks,allcolors=cvprblue]{hyperref}

\hypersetup{pdftitle={Palette Augmentation: When Texture Matters for Domain Generalization in Medical Image Segmentation},
  pdfauthor={Paul Hoareau, Hendrik M\"oller, Nathan Molinier, Julien Cohen-Adad}}

\title{Palette Augmentation: When Texture Matters for\\Domain Generalization in Medical Image Segmentation}

\author{Paul Hoareau$^{1,2,3}$\qquad Hendrik M\"oller$^{4}$\qquad Nathan Molinier$^{1,2}$\qquad Julien Cohen-Adad$^{1,2,5,6}$\\[0.5em]
{\small $^1$NeuroPoly Lab, Department of Electrical Engineering, Polytechnique Montr\'eal, Montr\'eal, QC, Canada}\\
{\small $^2$Mila -- Quebec AI Institute, Montr\'eal, QC, Canada\qquad $^3$\'Ecole Centrale de Lyon, Lyon, France}\\
{\small $^4$Technical University of Munich (TUM), Munich, Germany}\\
{\small $^5$Functional Neuroimaging Unit, CRIUGM, Universit\'e de Montr\'eal, Montr\'eal, QC, Canada}\\
{\small $^6$Centre de recherche du CHU Sainte-Justine, Universit\'e de Montr\'eal, Montr\'eal, QC, Canada}\\
{\tt\small paul.hoareau@etud.polymtl.ca}
}

\begin{document}
\twocolumn[{\renewcommand\twocolumn[1][]{#1}\maketitle
\vspace{-2.6em}
\begin{center}
  \captionsetup{type=figure}
  \includegraphics[width=\textwidth]{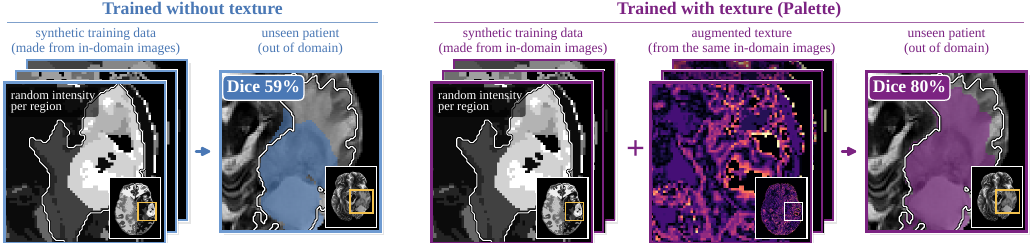}
  \captionof{figure}{Segmentation models trained on synthetic images, without
  texture (left) or with texture added back (Palette, right), tested on an unseen patient in an unseen domain.
  Augmented texture: texture signal present only in Palette's training image
  (brighter: stronger). White outline:
  ground-truth whole tumor; blue, purple: predicted whole tumor and the patient's 3D whole-tumor Dice.}
  \label{fig:teaser}
\end{center}
\vspace{-0.4em}
}]
\begin{abstract}
\textbf{Introduction.} Convolutional networks trained on one image domain often
fail on another. A standard answer is domain randomization, which trains networks on images
whose appearance is randomized. On natural images, these networks are
biased toward texture, and training them on stylized images, in which a random
painting style replaces the texture, shifts them toward shape and makes them
more robust. In medical images, the leading method for domain
generalization, SynthSeg, goes further and fills each region of a label map
with random noise, discarding texture altogether. Yet texture is sometimes
what defines the target. Medical image segmentation is a natural test of
whether domain randomization should keep texture. Domain shifts between MRI
contrasts and CT are severe, and targets come in two kinds: some, such as
organs, are bounded by an anatomical interface; others, such as lesions and
tumors, are defined by their appearance.
\textbf{Methods.} We introduce Palette Augmentation, which changes the contrast
of a training image by remapping the real intensities of each region around a
random new mean, preserving the texture information. Our benchmark has ten tasks, four with appearance-defined
targets and six with interface-bounded ones, covering 18 imaging domains
across MRI and CT. Each model is trained on one domain of a task and tested
on the others. To isolate texture, we compare Palette with an otherwise identical
flat-fill variant, which fills each region with the new mean intensity alone, discarding
most of the texture information. We run this texture test both on its own and inside
a strong, recently developed augmentation pipeline (AugLab). We also compare Palette added to AugLab
with four other domain generalization methods.
\textbf{Results.} Texture helps where it defines the target: compared with
the flat-fill variant, Palette raises out-of-domain Dice by $1.3$ to $8.7$
points on all four appearance-defined tasks, and changes it by at most $0.7$ on
the interface-bounded ones ($p=0.008$ for the difference between the two
groups). Inside AugLab, the texture
gains are smaller but again largest on the appearance-defined tasks.
Added to its strongest competitor, AugLab, Palette significantly improves it on
eight of ten tasks, and the combination significantly outperforms every
competitor on six.
\textbf{Conclusion.} Keeping texture improves domain generalization on
appearance-defined targets and costs little on interface-bounded ones. Palette
is also practical and strengthens an existing augmentation pipeline as an
additional operator. Code is available at \href{https://github.com/ivadomed/palette-aug-domain-generalization}{github.com/ivadomed/palette-aug-domain-generalization}.
\end{abstract}

 \section{Introduction}
\label{sec:intro}

Deep networks often lose accuracy on images from a domain they were not
trained on. Domain randomization counters this shift by randomizing the
appearance of the training images, so that a network trained on one domain
transfers to unseen ones~\cite{tobin2017domain,xu2021randconv}. On natural images, randomizing
appearance works against a known bias. ImageNet-trained convolutional
networks rely more on texture than on shape, and training them on
style-randomized images shifts them toward shape and improves
robustness~\cite{geirhos2019texturebias}. In medical imaging, the leading
method for training across domains from one labeled source is
SynthSeg~\cite{billot2023synthseg}, which introduced label-generative domain
randomization and has since been applied across
neuroimaging~\cite{gopinath2024synthetic} (\cref{subsec:synth}). SynthSeg
builds each training image from a label map and fills each labeled structure
with Gaussian noise of random mean and variance. The resulting images have
arbitrary contrast, which forces the network to rely on shape and
layout~\cite{billot2023synthseg}. But SynthSeg goes further than stylization
and discards texture altogether, because the noise replaces the texture
inside each structure. By texture we mean the spatial pattern of real
intensities inside a structure around its mean intensity, such as edges,
gradients and partial-volume transitions, which can carry information that
the mean intensity alone does not. Medical domain generalization often treats texture as a
domain-dependent nuisance and shape as the cue to rely
on~\cite{ouyang2022gin,zhang2024rarelyshape}. Under this view, discarding
texture should cost nothing on an unseen domain.

Yet texture is sometimes what defines the target. On MRI, texture
features~\cite{haralick1973texture} separate brain tumors, the swelling around
them (edema) and the lesions of multiple sclerosis (MS) from normal brain
tissue~\cite{kassner2010textureneuro,herlidou2003mritexture,zhang2008mstexture,harrison2010mstexture}.
They also separate malignant from benign breast
lesions~\cite{gibbs2003breasttexture,chitalia2019breasttexture} and liver
cancer (hepatocellular carcinoma, HCC) from other liver
lesions~\cite{oyama2019hepatictexture}, and carry prognostic
value~\cite{chitalia2019breasttexture}. We ask whether domain randomization
should keep texture when it defines the target.

This question is hard to test on natural images, where real domain shifts
(photographs vs.\ paintings, rendered vs.\ real street
scenes~\cite{li2017pacs,richter2016playing,cordts2016cityscapes}) change
content and shape along with appearance, and controlled shifts must be built
artificially, by style transfer or cue-conflict
images~\cite{geirhos2019texturebias}. Medical imaging offers a way around
this problem. The same anatomy is imaged with many MRI contrasts and imaging
modalities, acquisitions that change tissue brightness while the anatomy stays
fixed~\cite{bitar2006pulsesequences}. These acquisitions are real appearance
shifts with shape held constant. The shifts are severe, and a model trained on
one scanner or contrast often fails on
another~\cite{ghafoorian2017transfer,karani2018lifelong}. We address single-source domain
generalization (DG): train on one labeled dataset in one imaging domain, then
generalize to unseen domains without target-domain
data~\cite{zhang2020bigaug,ouyang2022gin,su2023slaug}. This setting requires
domains to share information about the target, and they do in part. One MRI
contrast can be partly synthesized from
another~\cite{dar2019multicontrast,jayachandranpreetha2021synthetic,narayana2020mslesions},
and CT from MRI~\cite{nie2018synthesis}. Medical targets also differ in the
very property at stake. Some, such as organs and bones, are
\emph{interface-bounded}: they are delineated at their border with another
tissue. Others, such as lesions and tumors, are \emph{appearance-defined}:
they are abnormal tissue, identified by its own signal.

We propose \textbf{Palette Augmentation}, which randomizes contrast and keeps
this texture. Palette splits a training image into regions of nearby voxels
with similar intensity and gives each region a random new mean intensity. The
real intensities of each region are shifted to this mean and rescaled,
sometimes inverted, so the texture inside the region survives the change of
contrast (\cref{sec:method}). With a segmentation-free
gradient measurement, we confirm that Palette keeps more of the source texture
than the domain generalization methods we compare it with
(\cref{subsec:e-ngf}).

We test Palette in two ways. First, we ask whether keeping texture improves
robustness to unseen domains, with a controlled ablation that changes only how
Palette fills each region of its training images and keeps the regions and the
new mean intensity drawn for each. A region is filled either with that mean
alone (flat fill, no texture) or with its remapped real intensities (texture
fill, \ie Palette). We run this ablation alone and inside
AugLab~\cite{molinier2026auglab}, a recently developed augmentation pipeline.
Second, we ask whether Palette's contrast randomization is useful, alone and
added to AugLab (Palette+AugLab). We compare both with Plain nnU-Net (the
nnU-Net segmentation framework~\cite{isensee2021nnunet} with its default
augmentation only), SynthSeg with and without its expectation-maximization
(EM) label splitting (SynthSeg-EM, SynthSeg-noEM), SRCSM (semantic-aware random
convolution and source matching)~\cite{thaler2025semrandconv} and AugLab, on a
cross-domain benchmark of ten tasks covering 18 imaging domains and
twenty-three cohorts, where each method trains one model per training domain
of each task (\cref{sec:experiments}).

We make the following contributions:
\begin{itemize}
    \item \textbf{A conditional texture bias.} In a controlled ablation,
    adding the real texture to a flat fill of the same partition helps
    appearance-defined targets more than interface-bounded ones, alone and
    inside AugLab (\cref{fig:teaser}, \cref{subsec:e-ablation}). Removing
    texture costs accuracy mainly on appearance-defined targets, which we call
    a \emph{conditional texture bias}, so domain randomization that discards
    texture may not suit every target.
    \item \textbf{Palette Augmentation}, a texture-preserving contrast
    randomization that makes this ablation possible. It gives each region of
    an unsupervised partition of the real image a random new contrast and
    keeps its texture.
    \item \textbf{A cross-domain benchmark} of ten tasks, 18 imaging domains
    and twenty-three cohorts, with one configuration reused throughout. On
    this benchmark, Palette alone is competitive, and added to its strongest
    competitor, AugLab, it significantly improves AugLab on eight of ten tasks.
    The combination is significantly better than all competitors on six
    (\cref{subsec:e-main}).
\end{itemize}
 \section{Related Work}
\label{sec:related}

\subsection{Texture as a segmentation signal}
\label{subsec:texture}

On natural images, the texture bias of ImageNet-trained convolutional
networks~\cite{geirhos2019texturebias} depends mostly on the training data
and augmentation~\cite{hermann2020texturebias}. Relying on either cue alone
costs accuracy~\cite{li2021shapetexture}, and the robustness gain from
stylization does not come from shape bias~\cite{mummadi2021shapebias}.
Instance-segmentation networks are biased toward texture but also use
contours~\cite{theodoridis2022trapped}. When one cue is suppressed at a time,
the preference differs between natural and medical
images~\cite{burgert2025texture}. Zhang et al.\ find that segmentation
networks rarely learn shape unless it is the only reliable cue, and suggest
that shape-forcing augmentation may even hurt targets that intensity and
texture identify, such as brain tumors~\cite{zhang2024rarelyshape}.
Closest to our thesis, TLDR (texture learning domain randomization)~\cite{kim2023tldr} argues that shape-forcing
discards useful texture and adds texture-learning losses for natural-scene DG
segmentation. We instead remove only the texture inside a fixed partition of
the input and find that its benefit depends on what defines the target. To our knowledge, no prior augmentation work tests \emph{which}
segmentation targets texture preservation helps.

\subsection{Domain generalization in medical imaging}
\label{subsec:dg}

DG targets unseen distributions without access to
target data, unlike unsupervised domain adaptation, which assumes unlabeled
target images~\cite{shin2023sdcuda}. General
DG methods, developed on natural images, perturb feature statistics~\cite{zhou2021mixstyle,li2022dsu} or
Fourier amplitude spectra~\cite{xu2021fact}, and single-source ones learn
from generated fictitious domains~\cite{qiao2020mada,li2021pden}. Many
medical DG methods are \emph{multi-source} and rely on the diversity of
several labeled domains~\cite{wang2020dofe,liu2021feddg}. We study the \emph{single-source}
setting~\cite{zhang2020bigaug,ouyang2022gin}, with one labeled training domain
and no target data.

\subsection{Synthesis-based contrast-agnostic training}
\label{subsec:synth}

SynthSeg~\cite{billot2023synthseg} introduced \emph{label-generative}
domain randomization (\cref{sec:intro}). Each training image is synthesized
from a deformed label map, with each structure filled with Gaussian noise of
random mean and variance, then given a random bias field and resolution, so that
one network segments brain MRI of any contrast and resolution. The same
generator trains contrast-agnostic registration~\cite{hoffmann2022synthmorph},
skull stripping~\cite{hoopes2022synthstrip} and
super-resolution~\cite{iglesias2023synthsr}
(review:~\cite{gopinath2024synthetic}), and extends to brain lesions and
curated templates~\cite{laso2024wmhsynthseg,caselles2026timelesseg,valabregue2026siam}.
Contrast-adaptive atlas-based segmentation~\cite{cerri2021samseg} is a related,
model-based route. The design has two limits. First, the generator needs a
label map of the whole image, hence large collections of expert
annotations~\cite{dey2025randomized}. SynthSeg's authors mitigate this limit by
splitting each available label into intensity clusters found by
EM~\cite[Sec.~5.4]{billot2023synthseg}. Label
maps can also be synthesized from random shapes~\cite{hoffmann2022synthmorph}
or organ shapes~\cite{dey2025randomized}. Second, the noise fill replaces
the texture inside each structure. In contrast, Palette starts from the real
image. It changes the contrast of each region of an unsupervised partition of
the image, keeps the texture inside each region and uses only the task labels.

\subsection{Single-source appearance augmentation}
\label{subsec:aug}

A second line of single-source methods creates appearance diversity directly
from the real image, with no generative label model.
AugLab~\cite{molinier2026auglab}, our strongest competitor, is a GPU
augmentation pipeline proposed for cross-domain CT and MRI spine
segmentation. It chains generic intensity, artifact and spatial operators,
among them a label-wise intensity redistribution that randomly brightens or
darkens the voxels close to a label's mean intensity. BigAug stacks comparable
intensity, quality and spatial perturbations under the same single-source
protocol we use~\cite{zhang2020bigaug}. Dual-Norm maps each image through one
random increasing or decreasing intensity curve~\cite{zhou2022dualnorm}, so
tissues that look alike in the source still look alike after augmentation.

Other methods vary appearance with random filters or per mask class.
GIN-IPA~\cite{ouyang2022gin} passes the image through shallow random
convolutional networks and trains on two augmented views with a consistency
loss. Its principle comes from natural images~\cite{xu2021randconv} and
extends to Fourier amplitude spectra~\cite{li2024raffesdg,qiao2024ras}.
SLAug (saliency-balancing location-scale augmentation)~\cite{su2023slaug}
maps each class of the ground-truth mask through its own random intensity
curve and fuses the result with a globally remapped copy, using a saliency map
that costs an extra forward and backward pass.
SRCSM~\cite{thaler2025semrandconv} applies a separate random shallow
convolutional network to each class and matches each test image's histogram to
the source at test time. In SLAug and SRCSM, all unlabeled tissue forms one
class. Palette instead varies contrast per region of an unsupervised partition
of the image, hence also inside the unlabeled anatomy and inside each labeled
structure, and it only transforms the training input.
 \begin{figure*}[t]
  \centering
  \includegraphics[width=\linewidth]{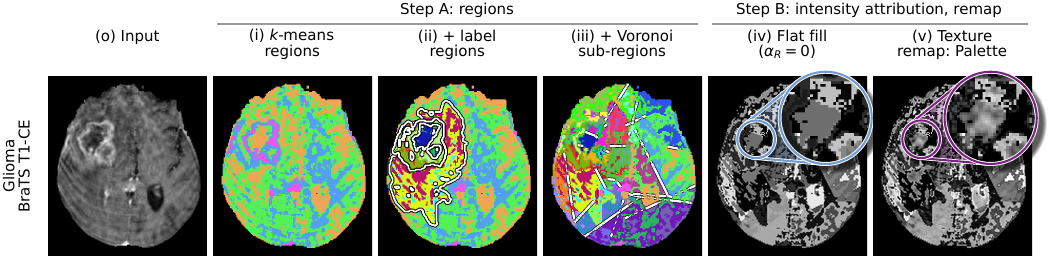}
  \caption{The Palette transform (\cref{subsec:m-transform}) on a glioma training slice (o, BraTS T1-CE). Step A:
  regions, one random color each, with new regions in new colors. The $k$-means classes (i) are split by the tumor
  labels (ii, white outlines), then into Voronoi sub-regions, each class with its own seeds (iii; lines: cell borders, dotted where they only cross other classes). Step B: each region's real intensities remapped
  around a new mean (v, Palette), or set to that mean (iv, flat fill). Insets: zoom on the tumor core (circle). Suppl.~\cref{fig:suppl-pa-examples}
  shows more tasks.}
  \label{fig:method-pipeline}
\end{figure*}

\section{Method}
\label{sec:method}

\subsection{The Palette transform}
\label{subsec:m-transform}

The Palette transform changes the contrast of a training image region by region,
in two steps (\cref{fig:method-pipeline}). Step A partitions the image into
regions. Step B draws a new mean intensity for each region and remaps the
region's real intensities around it.
Let $x$ be a training volume min-max normalized to $[0,1]$, $x_v$ its
intensity at voxel $v$, and $F = \{v : x_v > 0.01\}$ its foreground.

\paragraph{Step A: regions.}
(i) \emph{Intensity partition.} We run 1-D $k$-means on the foreground
intensities $\{x_v : v \in F\}$ with $k$ sampled per iteration from
$\{2,\dots,6\}$, producing $k$ intensity classes $C_1, \dots, C_k$
(\cref{fig:method-pipeline}(i)). This partition
groups voxels by intensity alone, with no label map, so it applies unchanged
to any domain.
(ii) \emph{Label regions.} Where a target's boundary is faint,
the intensity partition can merge both sides into one region or give them
similar target means, which weakens that boundary further. Each task label
$\ell$ therefore becomes its own region with probability $0.5$
(\cref{fig:method-pipeline}(ii)). The anatomy is unchanged, and only the task labels are used.
(iii) \emph{Spatial sub-parcellation.} A Voronoi partition seeded with
points sampled within each class $C_i$ splits it into sub-regions
$R_{i,1}, \dots, R_{i,m_i}$ that are spatially localized and similar in
intensity (\cref{fig:method-pipeline}(iii)).
Two voxels of equal intensity in different parts of the anatomy can thus
receive independent remaps. Each class is usually sub-split.
\paragraph{Step B: intensity attribution and texture remap.} Each sub-region $R$
draws a target mean $\mu_R \sim U(0,1)$ and a factor
$\alpha_R \sim \pm U(0.5, 2.0)$ (random sign), and each voxel $v \in R$ is
remapped from its real intensity around the region's mean intensity $\bar{x}_R$, a
signed affine remap:
\begin{equation}
  y_v = \mu_R + \alpha_R \, (x_v - \bar{x}_R).
  \label{eq:affine}
\end{equation}
Because \cref{eq:affine} is affine in the \emph{real} intensity $x_v$, it
preserves the relative structure within the region. Edges,
gradients and partial-volume transitions are kept, scaled by $\alpha_R$.
$\mu_R$ sets the region's new mean, hence the differences between regions. $\alpha_R$ scales the
intensity variation within $R$ and, if negative, inverts it, as tissue brightness inverts
between domains (\eg, between T1-weighted and T2-weighted MRI). Bounding $|\alpha_R|$ below by
$0.5$ keeps that structure visible.
Each label region $\ell$ also draws its own $\mu_\ell$ and $\alpha_\ell$,
independent of the partition. The remap is therefore applied twice. It is
applied first to each sub-region, as above, which keeps the texture inside each
region, and then to each label region of the result, again through
\cref{eq:affine} (\cref{fig:method-pipeline}(v)). The second remap composes
with the first and keeps the label's internal structure, and a remapped
label's brightness relative to its neighbors is independent of the partition.
With $\alpha_R=0$ in the first remap, each sub-region takes its target mean
instead, which gives the flat image of \cref{fig:method-pipeline}(iv) used by
the ablation (\cref{subsec:m-ablation}). The result is then randomly blurred and
normalized. Suppl.~\cref{sec:suppl-config} gives these settings and the probability of each step.

\subsection{Training configurations}
\label{subsec:m-training}

We train with the transform in two configurations. In both, it
replaces the training image on half of the iterations, on the fly on the GPU,
with no learned parameters. Palette uses the transform as the only intensity
augmentation, together with AugLab's spatial augmentation (rotation, scaling,
flips). Palette is also the texture fill of the ablation
(\cref{subsec:m-ablation}). Palette+AugLab adds the transform as an additional
operator to the full AugLab pipeline (\cref{subsec:aug}). The Palette
transform runs first, so AugLab's intensity and artifact operators act on its output, and
Palette+AugLab and AugLab differ by exactly this transform. Both configurations
act on the input only, so they can train any segmentation network and apply
unchanged to any training domain.

\begin{table}[t]
\centering
\footnotesize
\setlength{\tabcolsep}{3pt}
\newcolumntype{Q}[1]{>{\raggedright\arraybackslash}p{#1}}
\begin{tabular}{@{}lQ{5.7cm}c@{}}
\toprule
Task & Domains (\textbf{training}, test-only) & Cohorts \\
\midrule
\multicolumn{3}{@{}l}{\emph{Appearance-defined}: identified by its own signal} \\
Glioma   & \textbf{T1w}, \textbf{T1-CE}, \textbf{T2w}, \textbf{FLAIR} & 1 \\
MS       & \textbf{FLAIR}, \textbf{T1w}, T2w & 1 \\
Breast   & \textbf{T1-CE}, \textbf{T2w}, pre-contrast T1, DWI & 4 \\
HCC      & \textbf{T1-CE}, T2w, DWI, Dixon in-/out-phase & 3 \\
\midrule
\multicolumn{3}{@{}l}{\emph{Interface-bounded}: delineated at a tissue border} \\
Abdomen  & \textbf{T1in}, \textbf{T2spir}, T1out, CT, T2w & 3 \\
Brain    & \textbf{T1w}, \textbf{FLAIR}, \textbf{DWI}, BOLD, EPI, SWI & 1 \\
Mandible & \textbf{CBCT}, CT, T1w & 3 \\
Spine    & \textbf{CT}, \textbf{Dixon in-phase}, Dixon fat, water, T1w, T2w & 2 \\
Pelvis   & \textbf{CT}, \textbf{MRI$^a$} & 2 \\
Pancreas & \textbf{T1-CE}, \textbf{T2w}, T1 GRE, CT & 3 \\
\bottomrule
\end{tabular}
\caption{The ten tasks. Three models, one per fold, are trained on each training domain (bold; 21 in all) and tested on all domains
of its task. Test-only domains are never trained on. Cohorts: training and external test cohorts, pooled by domain.
All tasks but Spine have the texture ablation. T1w/T2w: T1-/T2-weighted; FLAIR: fluid-attenuated inversion recovery; T1-CE: contrast-enhanced T1; T1in/T1out: in-/opposed-phase T1;
T2spir: fat-suppressed T2; DWI: diffusion-weighted; BOLD, EPI: functional, echo-planar MRI; SWI: susceptibility-weighted; GRE: gradient echo;
CBCT: dental cone-beam CT. $^a$Mixed sequences. Suppl.~\cref{tab:datasets} lists targets, cohorts and test cases.}
\label{tab:tasks}
\end{table}

\subsection{Texture ablation: flat vs.\ texture fill}
\label{subsec:m-ablation}

\begin{figure}[t]
\centering
\includegraphics[width=\linewidth]{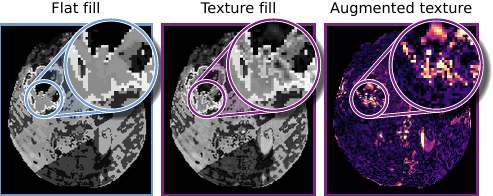}
\caption{Flat and texture fill of one partition and one set of draws on a glioma training slice (BraTS T1-CE):
each region's target mean (flat) or its remapped real intensities (texture, Palette). Augmented texture: absolute difference
between the texture and flat fills (brighter: larger). Insets: zoom on the enhancing tumor (circle). Suppl.~\cref{fig:fill-swap-noise}
adds a SynthSeg-style noise fill.}
\label{fig:fill-swap-example}
\end{figure}

To test whether texture itself matters, we run steps A and B with the same
regions and draws and vary only $\alpha_R$. The \emph{flat fill} sets
$\alpha_R=0$ in the first remap of step B. Each sub-region then takes its
target mean, so the image keeps the partition but has no texture, and the label
remap, applied to these flat values, adds none. We use the flat fill as the
reference because the step from it to the texture fill changes one mechanism,
the texture inside each region. A noise-filled reference would also mix in
robustness to noise. The \emph{texture fill} is the Palette transform itself.
We run the ablation in both training configurations (\cref{subsec:m-training}).
We compare the flat fill with Palette, and flat fill+AugLab, which swaps only
the fill inside Palette+AugLab, with Palette+AugLab. Each pair shares the
network, labels, partition and test images, and differs only in whether the
texture inside each region is kept. The step from flat
to texture fill, which we call the \emph{texture step}, therefore isolates
whether the texture signal carries information useful for out-of-domain
segmentation (\cref{fig:fill-swap-example}). Suppl.~\cref{sec:suppl-ladder}
gives the full step-by-step ablation.

\paragraph{Target types.} We report the texture step separately for the two
target types of \cref{sec:intro}, assigned by how each target is defined
(clinical definitions for lesions and tumors, annotation protocols otherwise)
and independently of any result. A target is
\emph{appearance-defined} if it is a tissue identified and delineated by its own signal, and
\emph{interface-bounded} if it is a structure delineated at its border with another tissue. An appearance-defined
target is recognized partly by the texture inside it, which a flat fill
erases. An interface-bounded one keeps its border in both fills, and boundary cues,
given a few seed points, suffice to segment, \eg, the liver~\cite{lee2007gaclivers}.
We therefore hypothesize a larger gain on appearance-defined targets. Of the nine
ablation tasks, these are Glioma's four tumor regions~\cite{deverdier2024brats2024,wen2023rano2},
MS lesions~\cite{filippi2019mslesions}, and the Breast and HCC tumors, identified by their
enhancement (brightening after contrast-agent injection) and their signal on the other
sequences~\cite{acr2013birads,chernyak2018lirads}. The interface-bounded ones are the Abdomen
organs, Brain's 31 FreeSurfer regions~\cite{fischl2002wholebrain}, the mandible~\cite{brouwer2015hnoar},
the Pelvis bones and muscles, and the whole pancreas (Suppl.~\cref{sec:suppl-data}).

 \section{Experiments}
\label{sec:experiments}

\begin{figure*}[t]
\centering
\includegraphics[width=\textwidth]{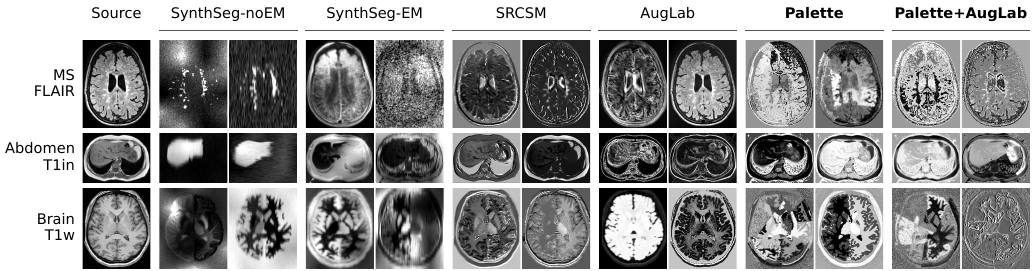}
\caption{Training images of each method: the source slice, then two random draws per method, with Palette's
synthesis always on and spatial augmentation off (protocol: Suppl.~\cref{sec:suppl-config}).}
\label{fig:method-examples}
\end{figure*}

\subsection{Experimental setup}
\label{subsec:e-setup}

\paragraph{Tasks and data.} \Cref{tab:tasks} summarizes the ten tasks, which
cover MRI, CT and dental cone-beam CT (CBCT). For each task, we train on each of
its training domains in turn (21 in all) and test each model on all domains of
the task, including the training domain. We call the results on the training
domain \emph{in-domain}, and those on the other domains \emph{out-of-domain}
(Suppl.~\cref{sec:suppl-data}).

\paragraph{Training.} All methods and experiments use the same 3D
nnU-Net~\cite{isensee2021nnunet}, the current standard for 3D medical image
segmentation~\cite{isensee2024revisited,bassi2024touchstone}, with one
configuration, optimizer, learning-rate schedule and per-task epoch budget.
Only the training augmentation differs between methods. For each method and
training domain, we train three models, one per train/validation fold, and
score all three on the same held-out test set. Splits are by subject, and no
target-domain data is seen in training. We designed Palette on BraTS 2017
scans~\cite{menze2015brats,bakas2017brats}, which are not in the benchmark,
chose its synthesis rate on one training set (Abdomen T1in), and kept all
values for all tasks (Suppl.~\cref{sec:suppl-config}).

\paragraph{Scoring.} We score segmentations with Dice and pool cohorts that
share a domain into one \emph{domain group}. Since a deployed model meets both
its training domain and new ones, we look for the method that works on the most
domains, the training domain included. The benchmark therefore scores each task
on all its domain groups, weighted equally (the \emph{all-domain} score), and
reports out-of-domain results beside it (\cref{subsec:e-main},
Suppl.~\cref{tab:suppl-ind-ood-dice-task}). The texture ablation asks whether
texture carries over to unseen domains, so we score it out of domain. Within a
task, we compare methods with paired sign-flip tests over patients,
Holm-corrected (Suppl.~\cref{sec:suppl-stats}). Across tasks, we count the
tasks a method wins, that is, those on which it is significantly better than a
given competitor.

\paragraph{Compared methods.} We compare Palette and Palette+AugLab with five
methods that also change only the training images (SRCSM also matches each test image to the source; examples in
\cref{fig:method-examples}). All run with the same
nnU-Net training configuration, each with its authors' augmentation settings
(Suppl.~\cref{sec:suppl-config}):
\begin{itemize}
\setlength{\itemsep}{0pt}\setlength{\parskip}{0pt}
\item \emph{Plain nnU-Net}: nnU-Net's default augmentation only.
\item \emph{SynthSeg-noEM}: SynthSeg's generator~\cite{billot2023synthseg},
designed for dense labels covering the whole image, which only Brain provides.
\item \emph{SynthSeg-EM}: its variant for sparse labels, which first splits each
label into intensity clusters~\cite[Sec.~5.4]{billot2023synthseg}.
\item \emph{SRCSM}~\cite{thaler2025semrandconv}: random convolutions per mask
class, with test-time source matching.
\item \emph{AugLab}~\cite{molinier2026auglab}: a strong augmentation pipeline
in the line of BigAug~\cite{zhang2020bigaug}.
\end{itemize}
The SynthSeg variants and SRCSM synthesize on every training iteration, as in
their papers, and Palette on half of them. Palette+AugLab adds about 2\% to
AugLab's training time per epoch and leaves inference unchanged.
Suppl.~\cref{tab:latency} compares the training time per epoch of the methods.

\subsection{Effect of texture}
\label{subsec:e-texture}

\subsubsection{Texture kept by each method}
\label{subsec:e-ngf}

\begin{figure}[t]
\centering
\includegraphics[width=0.8\linewidth]{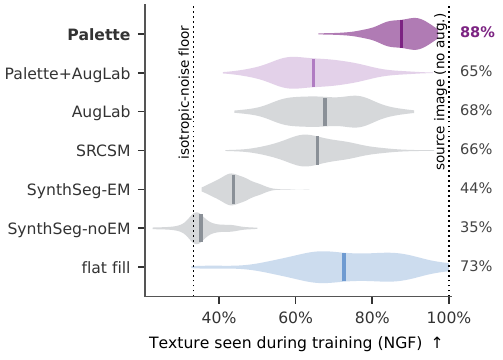}
\caption{Texture kept by each augmentation: NGF similarity (\%) of the augmented
volume to its source scan on the nine ablation tasks (violin: all scans, each
averaged over $5$ draws; bar: mean of the task means), each
method as used in training. Dotted lines: isotropic noise and the source image.}
\label{fig:ngf-methods}
\end{figure}

We first check, without any segmentation, that Palette keeps the texture that
label-generative synthesis replaces with noise (\cref{fig:method-examples}). To do so, we measure the
normalized-gradient-field (NGF) similarity~\cite{haber2006ngf} between each
augmented volume and its source scan. NGF is the squared cosine between their
image gradients, which we report in \%. It is $100\%$ when all edges are kept
and about $33\%$ for isotropic noise. It ignores the gradient sign, so an
inverted contrast still scores $100\%$. NGF therefore measures how much source
texture the network sees in training. It does not tell whether that texture
comes with randomized contrasts. \Cref{fig:ngf-methods} reports NGF for
Palette, Palette+AugLab, the flat fills of the texture ablation
(\cref{subsec:m-ablation}) and all competitors except Plain nnU-Net, each as
used in training. Palette keeps the most texture, on each task and on average
($88\%$; Suppl.~\cref{tab:ngf}). AugLab ($68\%$), SRCSM ($66\%$) and
Palette+AugLab ($65\%$) keep part of it, whereas SynthSeg keeps little ($44\%$
with EM and $35\%$ without, near the noise floor). The flat fill ($73\%$) sees
texture only on the images it leaves untouched, and none inside the regions of
its synthetic images.

\begin{table*}[t]
\centering
\footnotesize
\setlength{\tabcolsep}{5pt}
\newcommand{\gr}[1]{\textcolor{gray}{#1}}
\begin{tabular}{@{}l*{10}{c}@{}}
\toprule
Method & Glioma & MS & Breast & HCC & Abdomen & Brain & Mandible & Spine & Pelvis & Pancreas \\
\midrule
\multicolumn{11}{@{}l}{\emph{Competitors that synthesize the image from labels (real texture discarded)}} \\
\quad SynthSeg-noEM & \phantom{0}8.8 & \phantom{0}4.3 & 16.5 & 11.7 & 60.9 & 64.1 & 53.6 & 47.5 & 15.0 & \phantom{0}1.6 \\
\quad SynthSeg-EM   & 43.1 & 33.9 & 39.6 & 34.9 & 84.0 & 66.1 & 76.3 & 80.6 & 62.5 & 67.9 \\
\addlinespace[3pt]
\multicolumn{11}{@{}l}{\emph{Competitors that start from the real image}} \\
\quad Plain nnU-Net & 23.4 & 21.0 & 35.0 & 27.6 & 29.5 & 34.5 & 59.2 & 48.5 & 29.8 & 33.4 \\
\quad SRCSM         & 36.9 & 27.5 & 14.7 & 23.4 & 85.6 & 66.5 & \textbf{79.8} & 73.1 & 62.9 & 65.1 \\
\quad AugLab        & \underline{44.8} & 34.3 & 40.1 & 33.0 & 84.6 & 66.0 & \underline{78.3} & 80.9 & 64.3 & \underline{68.6} \\
\midrule
\multicolumn{11}{@{}l}{\emph{Ours (real texture kept)}} \\
\quad\textbf{Palette} & 43.7 & \textbf{41.1} & \underline{40.3} & \underline{36.3} & \textbf{86.4} & \textbf{67.0} & \underline{78.3} & \underline{82.1} & \textbf{65.7} & \textbf{70.6} \\
\quad\textbf{Palette+AugLab} & \textbf{45.9} & \underline{38.5} & \textbf{41.2} & \textbf{36.9} & \underline{85.9} & \underline{66.7} & 77.7 & \textbf{82.3} & \underline{65.6} & 68.2 \\
\midrule
Palette wins against ($p<0.05$) & 3/5 & 5/5 & 3/5 & 4/5 & 4/5 & 3/5 & 3/5 & 5/5 & 5/5 & 5/5 \\
Palette+AugLab wins against ($p<0.05$) & 5/5 & 5/5 & 5/5 & 5/5 & 4/5 & 3/5 & 3/5 & 5/5 & 5/5 & 3/5 \\
\bottomrule
\end{tabular}
\caption{Task-level Dice (\%) on all test domains of each task, training domain included (\cref{subsec:e-setup}). Bold: best; underlined: second. \emph{Bottom rows}, within each task: number of competitors the method wins against (Holm-corrected one-sided sign-flip test over patients). Suppl.~\cref{tab:suppl-ind-ood-dice-task} gives the out-of-domain Dice.}
\label{tab:meta}
\end{table*}

\subsubsection{Dice gain from texture}
\label{subsec:e-ablation}

On the nine tasks with the ablation (all but Spine), we compare flat with
texture fill (Palette; \cref{subsec:m-ablation}, \cref{tab:texture}), and
flat fill+AugLab with texture fill+AugLab (Palette+AugLab).

\begin{table}[t]
\centering
\footnotesize
\setlength{\tabcolsep}{4pt}
\begin{tabular}{@{}lccc@{}}
\toprule
Task & \makecell{Flat-fill\\Dice (\%)} & \makecell{Texture\\step} & \makecell{Texture step\\inside AugLab} \\
\midrule
\multicolumn{4}{@{}l}{\textbf{Appearance-defined}} \\
Glioma & 35.8 & $+3.68^{*}$ & $+0.27$ \\
MS & 24.9 & $+8.74^{*}$ & $+2.92^{*}$ \\
Breast & 34.4 & $+1.36^{*}$ & $+0.54^{*}$ \\
HCC & 32.1 & $+1.30$ & $+3.42^{*}$ \\
\midrule
\multicolumn{4}{@{}l}{\textbf{Interface-bounded}} \\
Abdomen & 85.4 & $+0.43$ & $+0.14$ \\
Brain & 63.9 & $-0.72^{*}$ & $-0.06$ \\
Mandible & 67.7 & $+0.48$ & $-0.78^{*}$ \\
Pelvis & 56.0 & $+0.04$ & $-0.37$ \\
Pancreas & 68.8 & $-0.48^{*}$ & $-0.97^{*}$ \\
\midrule
\multicolumn{2}{@{}l}{Appearance vs.\ interface, $p$} & 0.008 & 0.008 \\
\bottomrule
\end{tabular}
\caption{Out-of-domain Dice of the flat fill and its change (points) when the flat fill is replaced, on the same partition, by the texture fill (texture step, Palette) or, inside AugLab, flat fill+AugLab by Palette+AugLab. $^*$: $p<0.05$, two-sided within-task sign-flip test, uncorrected across tasks. Appearance vs.\ interface: exact permutation test over the $126$ splits of the nine tasks into four and five. Suppl.~\cref{tab:texture-noise} adds the step from flat fill to SynthSeg-style noise, and Suppl.~\cref{tab:texture-steps} gives the values per training domain.}
\label{tab:texture}
\end{table}
 
Texture helps appearance-defined targets more than interface-bounded ones
(\cref{tab:texture}). On the four appearance-defined tasks, the texture fill
raises out-of-domain Dice by $1.3$ (HCC) to $8.7$ points (MS), significantly on
MS, Glioma and Breast (HCC: $p=0.055$). On the five interface-bounded tasks,
the change stays within $\pm0.7$ points. The smallest gain in the first group
thus exceeds the largest in the second, and the two groups differ by $3.8$ Dice
on average (group test $p=0.008$).

\paragraph{Controls.} We tested three simpler explanations of this gain
(Suppl.~\cref{sec:suppl-ladder}). Adding SynthSeg-style Gaussian noise to the
flat fill does not reproduce the gain (group test $p=0.40$). Targets vanish from
flat-fill training images about as often in both groups ($6.7\%$ vs.\ $6.3\%$ of
draws). Appearance-defined targets are also harder, but within tasks, where the
target type is fixed, harder structures do not gain more.

\paragraph{Inside AugLab.} Palette+AugLab keeps less texture than Palette (NGF
$65\%$ vs.\ $88\%$), and the gain from texture is smaller, with a difference of
$2.2$ Dice between the groups instead of $3.8$. The order of the groups still
holds: the smallest appearance-defined gain (Glioma, $+0.3$) exceeds the
largest interface-bounded one (Abdomen, $+0.1$), and the group test gives
$p=0.008$ (\cref{tab:texture}, Suppl.~\cref{tab:texture-steps}).

\subsection{Comparison with DG methods}
\label{subsec:e-main}

We now compare Palette, alone and added to AugLab, with the four domain
generalization methods and Plain nnU-Net. Within each task, the test unit is the patient
(\cref{tab:meta}, bottom rows).

\paragraph{Palette+AugLab.} Palette+AugLab significantly improves AugLab on
eight of ten tasks, all but Mandible and Pancreas
(Suppl.~\cref{tab:suppl-ood-tests}), by up to $4.2$ Dice (MS: $38.5$ vs.\
$34.3$). AugLab is the strongest of the five competitors, with the best Dice on
six tasks (\cref{tab:meta}), and already keeps part of the texture (NGF $68\%$,
\cref{subsec:e-ngf}). Palette adds its region-wise contrast randomization to it. The
combination significantly outperforms all five competitors on six
tasks (Glioma, MS, Breast, HCC, Spine, Pelvis). It falls significantly behind a
competitor on a single task, Mandible, where AugLab is ahead
(Suppl.~\cref{sec:suppl-persetting}). Out of domain, Palette+AugLab has a
higher Dice than all competitors on eight tasks and is significantly above all
of them on three (Glioma, Spine, Pelvis;
Suppl.~\cref{tab:suppl-ind-ood-dice-task,tab:suppl-ood-tests}). In domain,
however, AugLab's other operators cost part of Palette's accuracy.
Palette+AugLab falls significantly behind AugLab on eight tasks, and behind Plain nnU-Net by
up to $11$ Dice (MS: $48.3$ vs.\ $59.4$).

\paragraph{Palette alone.} Palette alone has the best Dice on five tasks and
significantly outperforms all competitors on four (MS, Spine, Pelvis,
Pancreas; \cref{tab:meta}). Its largest margin is on MS, with $41.1$ Dice
against $34.3$ for AugLab, the best competitor there. Out of domain, Palette
alone has a higher Dice than all competitors on five tasks (MS, Abdomen, Brain,
Spine, Pancreas) and ties with SynthSeg-EM, the strongest competitor out of
domain: Palette is higher on six of ten tasks
(Suppl.~\cref{tab:suppl-ind-ood-dice-task}). Retrained at Palette's synthesis rate of $50\%$, SynthSeg-EM keeps its
out-of-domain lead only on HCC and Pelvis and loses it on Glioma and Breast
(Suppl.~\cref{sec:suppl-sem50}). In domain,
Palette alone significantly outperforms AugLab on nine of ten tasks and has a
higher Dice than SynthSeg-EM on all ten.

 \section{Discussion and Limitations}
\label{sec:discussion}

\paragraph{Removing texture is the default.} On natural images, convolutional
networks are more robust when they rely more on shape than on
texture~\cite{geirhos2019texturebias}, and medical DG treats texture as a
nuisance that varies with the domain and shape as the reliable
cue~\cite{ouyang2022gin}. Label-generative domain randomization takes this view
to its end. It fills each structure with noise and is now being extended from
anatomy to lesions~\cite{laso2024wmhsynthseg,caselles2026timelesseg}. We find
that removing the texture inside each region costs more on all four
appearance-defined tasks than on any of the five interface-bounded ones, both
alone and inside AugLab (\cref{tab:texture}). Earlier work had hinted at this
cost. Networks that rely on a single cue lose
accuracy~\cite{li2021shapetexture}, the robustness gained from stylization is
not explained by shape bias~\cite{mummadi2021shapebias}, and shape-forcing
augmentation was suggested to hurt segmentation targets that intensity and
texture identify~\cite{zhang2024rarelyshape}. The conditional texture bias explains the gain from
texture. It does not explain the ranking between methods, much as the shape and
texture biases of ImageNet models do not predict their
generalization~\cite{gavrikov2024biases}.

\paragraph{A conditional texture bias.} So the question of \cref{sec:intro} has
a conditional answer. Domain randomization should keep texture when the target
is identified by its own signal, and can discard it when the target is bounded
by an interface. Which case applies can be decided before training, from how
the target is defined. MS lesions, which gain the most, are identified by their
signal, and texture features separate them from the normal-appearing white
matter around them, with no significant difference between the three MRI
sequences compared~\cite{harrison2010mstexture}. In Glioma, texture helps the
edema around the tumor most (Suppl.~\cref{tab:glioma-regions}). Natural images
also hold targets of both kinds. Objects are recognized largely by their shape,
whereas materials, surface defects or land cover are defined by their texture.
We expect the same condition to hold there, but our medical test bed cannot
check this hypothesis.

\paragraph{Texture pays only under randomized contrast.} The flat-fill model trains on
two kinds of image: real images with their texture, on the half of its
iterations that the transform leaves untouched, and randomized-contrast images
with no texture inside the regions, on the other half. Yet it still generalizes
worse than Palette on appearance-defined targets. So the texture the network
can use is the texture it sees under randomized contrast, consistent with an
augmentation defining what a network treats as content and what as
style~\cite{vonkugelgen2021content}. Randomization that erodes texture also
loses part of the gain. AugLab's operators act on Palette's output, and
Palette+AugLab keeps less texture than Palette (\cref{fig:ngf-methods}). The
gap between the two target groups also shrinks (\cref{subsec:e-ablation}), and
on MS, Palette alone even beats Palette+AugLab (\cref{tab:meta}). A natural next step is
to apply some AugLab operators before Palette, which may keep more of the
texture.

\paragraph{Benchmarking DG.} An out-of-domain gain reported alone can hide an
in-domain loss, as for SynthSeg-EM (\cref{subsec:e-main}). When we read the two
scores together, Palette+AugLab is the most versatile method, and Palette alone
keeps more in-domain accuracy.

\paragraph{Limitations.} We assign each target to a group by its clinical
definition or annotation protocol (\cref{subsec:m-ablation}), without any
measure taken from the images. The network sees only images, so an image
statistic should carry the distinction, and we have not yet identified it. On
HCC, the gain from texture alone is not significant, and Gaussian noise in the same
regions gains more (Suppl.~\cref{tab:texture-noise}). On this task, added
variation helps more than the real texture. The gain also depends on the
training domain. On Glioma, for example, it is largest when trained on T1-CE
and smallest on FLAIR (Suppl.~\cref{tab:texture-steps}). We cannot yet say
which property of a task, or of a pair of domains, predicts it.

\section{Conclusion}
\label{sec:conclusion}

Domain randomization should keep texture when the target is defined by its
appearance: keeping it improves out-of-domain segmentation of these targets and
costs little on interface-bounded ones. Added to its strongest competitor, AugLab, Palette significantly improves it on
most tasks. All cohorts but three are public
(Suppl.~\cref{tab:datasets}). Code is available at \href{https://github.com/ivadomed/palette-aug-domain-generalization}{github.com/ivadomed/palette-aug-domain-generalization}.

\section*{Acknowledgments}

Funded by the Canada Research Chair in Quantitative Magnetic Resonance Imaging
[CRC-2020-00179], the Canadian Institutes of Health Research [PJT-190258,
PJT-203803], the Canada Foundation for Innovation [32454, 34824], the Fonds de
Recherche du Qu\'ebec -- Sant\'e [322736, 324636], the Natural Sciences and
Engineering Research Council of Canada [RGPIN-2025-05074], the Canada First
Research Excellence Fund (IVADO and TransMedTech), Praxis Institute and France
Scl\'erose en Plaques. We thank the Digital Research Alliance of Canada
(alliancecan.ca) for providing the supercomputing infrastructure.
 \label{endofmaintext}
\section*{LLM Usage Statement}

We used Claude (Anthropic) as a coding and writing assistant. In the research,
it helped write and debug the training, evaluation and analysis scripts and
the figure-generation code, which the authors reviewed and ran. In the writing,
it helped draft and edit text across sections and check numbers against the
generated result tables. The experimental design, results and scientific
claims are the work of the authors.
 {
    \small
    \setlength{\bibsep}{0pt}
    \bibliographystyle{ieeenat_fullname}
    \bibliography{main}

\begin{thebibliography}{98}
\providecommand{\natexlab}[1]{#1}
\providecommand{\url}[1]{\texttt{#1}}
\expandafter\ifx\csname urlstyle\endcsname\relax
  \providecommand{\doi}[1]{doi: #1}\else
  \providecommand{\doi}{doi: \begingroup \urlstyle{rm}\Url}\fi

\bibitem[{Akinci D'Antonoli} et~al.(2025){Akinci D'Antonoli}, Berger,
  Indrakanti, Vishwanathan, Weiss, Jung, Berkarda, Rau, Reisert, K{\"u}stner,
  Walter, Merkle, Boll, Breit, Nicoli, Segeroth, Cyriac, Yang, and
  Wasserthal]{dantonoli2025totalsegmri}
Tugba {Akinci D'Antonoli}, Lucas~K. Berger, Ashraya~K. Indrakanti, Nathan
  Vishwanathan, Jakob Weiss, Matthias Jung, Zeynep Berkarda, Alexander Rau,
  Marco Reisert, Thomas K{\"u}stner, Alexandra Walter, Elmar~M. Merkle,
  Daniel~T. Boll, Hanns-Christian Breit, Andrew~Phillip Nicoli, Martin
  Segeroth, Joshy Cyriac, Shan Yang, and Jakob Wasserthal.
\newblock {TotalSegmentator MRI}: Robust sequence-independent segmentation of
  multiple anatomic structures in {MRI}.
\newblock \emph{Radiology}, 314\penalty0 (2):\penalty0 e241613, 2025.

\bibitem[Antonelli et~al.(2022)Antonelli, Reinke, Bakas, Farahani,
  Kopp-Schneider, Landman, Litjens, Menze, Ronneberger, Summers,
  et~al.]{antonelli2022decathlon}
Michela Antonelli, Annika Reinke, Spyridon Bakas, Keyvan Farahani, Annette
  Kopp-Schneider, Bennett~A. Landman, Geert Litjens, Bjoern Menze, Olaf
  Ronneberger, Ronald~M. Summers, et~al.
\newblock The {Medical Segmentation Decathlon}.
\newblock \emph{Nature Communications}, 13\penalty0 (1):\penalty0 4128, 2022.

\bibitem[Avants et~al.(2008)Avants, Epstein, Grossman, and Gee]{avants2008ants}
Brian~B. Avants, Charles~L. Epstein, Murray Grossman, and James~C. Gee.
\newblock Symmetric diffeomorphic image registration with cross-correlation:
  Evaluating automated labeling of elderly and neurodegenerative brain.
\newblock \emph{Medical Image Analysis}, 12\penalty0 (1):\penalty0 26--41,
  2008.

\bibitem[Bakas et~al.(2017)Bakas, Akbari, Sotiras, Bilello, Rozycki, Kirby,
  Freymann, Farahani, and Davatzikos]{bakas2017brats}
Spyridon Bakas, Hamed Akbari, Aristeidis Sotiras, Michel Bilello, Martin
  Rozycki, Justin~S. Kirby, John~B. Freymann, Keyvan Farahani, and Christos
  Davatzikos.
\newblock Advancing {The Cancer Genome Atlas} glioma {MRI} collections with
  expert segmentation labels and radiomic features.
\newblock \emph{Scientific Data}, 4:\penalty0 170117, 2017.

\bibitem[Bassi et~al.(2024)Bassi, Li, Tang, Isensee, Wang, Chen, Chou,
  et~al.]{bassi2024touchstone}
Pedro R. A.~S. Bassi, Wenxuan Li, Yucheng Tang, Fabian Isensee, Zifu Wang,
  Jieneng Chen, Yu-Cheng Chou, et~al.
\newblock Touchstone benchmark: Are we on the right way for evaluating {AI}
  algorithms for medical segmentation?
\newblock In \emph{Advances in Neural Information Processing Systems (NeurIPS),
  Datasets and Benchmarks Track}, pages 15184--15201, 2024.

\bibitem[Billot et~al.(2023)Billot, Greve, Puonti, Thielscher, Van~Leemput,
  Fischl, Dalca, and Iglesias]{billot2023synthseg}
Benjamin Billot, Douglas~N. Greve, Oula Puonti, Axel Thielscher, Koen
  Van~Leemput, Bruce Fischl, Adrian~V. Dalca, and Juan~Eugenio Iglesias.
\newblock {SynthSeg}: Segmentation of brain {MRI} scans of any contrast and
  resolution without retraining.
\newblock \emph{Medical Image Analysis}, 86:\penalty0 102789, 2023.

\bibitem[Bitar et~al.(2006)Bitar, Leung, Perng, Tadros, Moody, Sarrazin,
  McGregor, Christakis, Symons, Nelson, and Roberts]{bitar2006pulsesequences}
Richard Bitar, General Leung, Richard Perng, Sameh Tadros, Alan~R. Moody, Josee
  Sarrazin, Caitlin McGregor, Monique Christakis, Sean Symons, Andrew Nelson,
  and Timothy~P. Roberts.
\newblock {MR} pulse sequences: What every radiologist wants to know but is
  afraid to ask.
\newblock \emph{RadioGraphics}, 26\penalty0 (2):\penalty0 513--537, 2006.

\bibitem[Bolelli et~al.(2026)Bolelli, Lumetti, van Nistelrooij, Vinayahalingam,
  {Di Bartolomeo}, Marchesini, Pellacani, Candeloro, Rosati, Xi,
  et~al.]{bolelli2025toothfairy2}
Federico Bolelli, Luca Lumetti, Niels van Nistelrooij, Shankeeth
  Vinayahalingam, Mattia {Di Bartolomeo}, Kevin Marchesini, Arrigo Pellacani,
  Ettore Candeloro, Gabriele Rosati, Tong Xi, et~al.
\newblock Multi-structure segmentation in {CBCT} volumes: The {ToothFairy2}
  challenge.
\newblock \emph{Medical Image Analysis}, 112:\penalty0 104095, 2026.

\bibitem[Brouwer et~al.(2015)Brouwer, Steenbakkers, Bourhis, Budach, Grau,
  Gr{\'e}goire, van Herk, Lee, Maingon, Nutting, O'Sullivan, Porceddu,
  Rosenthal, Sijtsema, and Langendijk]{brouwer2015hnoar}
Charlotte~L. Brouwer, Roel J. H.~M. Steenbakkers, Jean Bourhis, Wilfried
  Budach, Cai Grau, Vincent Gr{\'e}goire, Marcel van Herk, Anne Lee, Philippe
  Maingon, Chris Nutting, Brian O'Sullivan, Sandro~V. Porceddu, David~I.
  Rosenthal, Nanna~M. Sijtsema, and Johannes~A. Langendijk.
\newblock {CT}-based delineation of organs at risk in the head and neck region:
  {DAHANCA}, {EORTC}, {GORTEC}, {HKNPCSG}, {NCIC CTG}, {NCRI}, {NRG Oncology}
  and {TROG} consensus guidelines.
\newblock \emph{Radiotherapy and Oncology}, 117\penalty0 (1):\penalty0 83--90,
  2015.

\bibitem[Burgert et~al.(2025)Burgert, Stoll, Rota, and
  Demir]{burgert2025texture}
Tom Burgert, Oliver Stoll, Paolo Rota, and Beg{\"u}m Demir.
\newblock {ImageNet}-trained {CNNs} are not biased towards texture: Revisiting
  feature reliance through controlled suppression.
\newblock In \emph{Advances in Neural Information Processing Systems
  (NeurIPS)}, pages 67668--67689, 2025.

\bibitem[Caselles-Ballester et~al.(2026)Caselles-Ballester, Mart\'{i}nez-Heras,
  Pontillo, Mendelsohn, Marr\'{o}n, Garc\'{i}a~Fern\'{a}ndez, Subirats,
  Stutters, Chataway, Barkhof, Llufriu, and Prados]{caselles2026timelesseg}
Vicent Caselles-Ballester, Eloy Mart\'{i}nez-Heras, Giuseppe Pontillo, Zoe
  Mendelsohn, Elena~M. Marr\'{o}n, Juan~Luis Garc\'{i}a~Fern\'{a}ndez, Laia
  Subirats, Jon Stutters, Jeremy Chataway, Frederik Barkhof, Sara Llufriu, and
  Ferran Prados.
\newblock {TimeLesSeg}: Unified contrast-agnostic cross-sectional and
  longitudinal {MS} lesion segmentation via a stochastic generative model.
\newblock \emph{arXiv preprint arXiv:2605.07955}, 2026.

\bibitem[Cerri et~al.(2021)Cerri, Puonti, Meier, Wuerfel, Muehlau, Siebner, and
  Van~Leemput]{cerri2021samseg}
Stefano Cerri, Oula Puonti, Dominik~S. Meier, Jens Wuerfel, Mark Muehlau,
  Hartwig~R. Siebner, and Koen Van~Leemput.
\newblock A contrast-adaptive method for simultaneous whole-brain and lesion
  segmentation in multiple sclerosis.
\newblock \emph{NeuroImage}, 225:\penalty0 117471, 2021.

\bibitem[Chernyak et~al.(2018)Chernyak, Fowler, Kamaya, Kielar, Elsayes,
  Bashir, Kono, Do, Mitchell, Singal, Tang, and Sirlin]{chernyak2018lirads}
Victoria Chernyak, Kathryn~J. Fowler, Aya Kamaya, Ania~Z. Kielar, Khaled~M.
  Elsayes, Mustafa~R. Bashir, Yuko Kono, Richard~K. Do, Donald~G. Mitchell,
  Amit~G. Singal, An Tang, and Claude~B. Sirlin.
\newblock {Liver Imaging Reporting and Data System (LI-RADS)} version 2018:
  Imaging of hepatocellular carcinoma in at-risk patients.
\newblock \emph{Radiology}, 289\penalty0 (3):\penalty0 816--830, 2018.

\bibitem[Chitalia and Kontos(2019)]{chitalia2019breasttexture}
Rhea~D. Chitalia and Despina Kontos.
\newblock Role of texture analysis in breast {MRI} as a cancer biomarker: A
  review.
\newblock \emph{Journal of Magnetic Resonance Imaging}, 49\penalty0
  (4):\penalty0 927--938, 2019.

\bibitem[Cordts et~al.(2016)Cordts, Omran, Ramos, Rehfeld, Enzweiler, Benenson,
  Franke, Roth, and Schiele]{cordts2016cityscapes}
Marius Cordts, Mohamed Omran, Sebastian Ramos, Timo Rehfeld, Markus Enzweiler,
  Rodrigo Benenson, Uwe Franke, Stefan Roth, and Bernt Schiele.
\newblock The cityscapes dataset for semantic urban scene understanding.
\newblock In \emph{Proceedings of the IEEE Conference on Computer Vision and
  Pattern Recognition (CVPR)}, pages 3213--3223, 2016.

\bibitem[Dar et~al.(2019)Dar, Yurt, Karacan, Erdem, Erdem, and
  {\c{C}}ukur]{dar2019multicontrast}
Salman U.~H. Dar, Mahmut Yurt, Levent Karacan, Aykut Erdem, Erkut Erdem, and
  Tolga {\c{C}}ukur.
\newblock Image synthesis in multi-contrast {MRI} with conditional generative
  adversarial networks.
\newblock \emph{IEEE Transactions on Medical Imaging}, 38\penalty0
  (10):\penalty0 2375--2388, 2019.

\bibitem[de~Verdier et~al.(2024)de~Verdier, Saluja, Gagnon, LaBella, Baid,
  Tahon, Foltyn-Dumitru, Zhang, Alafif, Baig, et~al.]{deverdier2024brats2024}
Maria~Correia de Verdier, Rachit Saluja, Louis Gagnon, Dominic LaBella, Ujjwal
  Baid, Nourel~Hoda Tahon, Martha Foltyn-Dumitru, Jikai Zhang, Maram Alafif,
  Saif Baig, et~al.
\newblock The 2024 {Brain Tumor Segmentation} ({BraTS}) {Challenge}: Glioma
  segmentation on post-treatment {MRI}.
\newblock \emph{arXiv preprint arXiv:2405.18368}, 2024.

\bibitem[Dey et~al.(2025)Dey, Billot, Wong, Wang, Ren, Grant, Dalca, and
  Golland]{dey2025randomized}
Neel Dey, Benjamin Billot, Hallee~E. Wong, Clinton~J. Wang, Mengwei Ren,
  P.~Ellen Grant, Adrian~V. Dalca, and Polina Golland.
\newblock Learning general-purpose biomedical volume representations using
  randomized synthesis.
\newblock In \emph{International Conference on Learning Representations
  (ICLR)}, 2025.

\bibitem[D'Orsi et~al.(2013)D'Orsi, Sickles, Mendelson, Morris,
  et~al.]{acr2013birads}
Carl~J. D'Orsi, Edward~A. Sickles, Ellen~B. Mendelson, Elizabeth~A. Morris,
  et~al.
\newblock \emph{{ACR BI-RADS} Atlas, Breast Imaging Reporting and Data System}.
\newblock American College of Radiology, Reston, VA, 5th edition, 2013.

\bibitem[Ernst(2004)]{ernst2004permutation}
Michael~D. Ernst.
\newblock Permutation methods: A basis for exact inference.
\newblock \emph{Statistical Science}, 19\penalty0 (4):\penalty0 676--685, 2004.

\bibitem[Filippi et~al.(2019)Filippi, Preziosa, Banwell, Barkhof, Ciccarelli,
  De~Stefano, Geurts, Paul, Reich, Toosy, Traboulsee, Wattjes, Yousry, Gass,
  Lubetzki, Weinshenker, and Rocca]{filippi2019mslesions}
Massimo Filippi, Paolo Preziosa, Brenda~L. Banwell, Frederik Barkhof, Olga
  Ciccarelli, Nicola De~Stefano, Jeroen J.~G. Geurts, Friedemann Paul,
  Daniel~S. Reich, Ahmed~T. Toosy, Anthony Traboulsee, Mike~P. Wattjes,
  Tarek~A. Yousry, Achim Gass, Catherine Lubetzki, Brian~G. Weinshenker, and
  Maria~A. Rocca.
\newblock Assessment of lesions on magnetic resonance imaging in multiple
  sclerosis: Practical guidelines.
\newblock \emph{Brain}, 142\penalty0 (7):\penalty0 1858--1875, 2019.

\bibitem[Fischl(2012)]{fischl2012freesurfer}
Bruce Fischl.
\newblock {FreeSurfer}.
\newblock \emph{NeuroImage}, 62\penalty0 (2):\penalty0 774--781, 2012.

\bibitem[Fischl et~al.(2002)Fischl, Salat, Busa, Albert, Dieterich, Haselgrove,
  van~der Kouwe, Killiany, Kennedy, Klaveness, Montillo, Makris, Rosen, and
  Dale]{fischl2002wholebrain}
Bruce Fischl, David~H. Salat, Evelina Busa, Marilyn Albert, Megan Dieterich,
  Christian Haselgrove, Andre van~der Kouwe, Ron Killiany, David Kennedy, Shuna
  Klaveness, Albert Montillo, Nikos Makris, Bruce Rosen, and Anders~M. Dale.
\newblock Whole brain segmentation: Automated labeling of neuroanatomical
  structures in the human brain.
\newblock \emph{Neuron}, 33\penalty0 (3):\penalty0 341--355, 2002.

\bibitem[Garrucho et~al.(2025)Garrucho, Kushibar, Reidel, Joshi, Osuala,
  Tsirikoglou, Bobowicz, del Riego, Catanese, Gwo{\'z}dziewicz,
  et~al.]{garrucho2025mamamia}
Lidia Garrucho, Kaisar Kushibar, Claire-Anne Reidel, Smriti Joshi, Richard
  Osuala, Apostolia Tsirikoglou, Maciej Bobowicz, Javier del Riego, Alessandro
  Catanese, Katarzyna Gwo{\'z}dziewicz, et~al.
\newblock A large-scale multicenter breast cancer {DCE-MRI} benchmark dataset
  with expert segmentations.
\newblock \emph{Scientific Data}, 12\penalty0 (1):\penalty0 453, 2025.

\bibitem[Gavrikov and Keuper(2024)]{gavrikov2024biases}
Paul Gavrikov and Janis Keuper.
\newblock Can biases in {ImageNet} models explain generalization?
\newblock In \emph{Proceedings of the IEEE/CVF Conference on Computer Vision
  and Pattern Recognition (CVPR)}, pages 22184--22194, 2024.

\bibitem[Geirhos et~al.(2019)Geirhos, Rubisch, Michaelis, Bethge, Wichmann, and
  Brendel]{geirhos2019texturebias}
Robert Geirhos, Patricia Rubisch, Claudio Michaelis, Matthias Bethge, Felix~A.
  Wichmann, and Wieland Brendel.
\newblock {ImageNet}-trained {CNNs} are biased towards texture; increasing
  shape bias improves accuracy and robustness.
\newblock In \emph{International Conference on Learning Representations
  (ICLR)}, 2019.

\bibitem[Ghafoorian et~al.(2017)Ghafoorian, Mehrtash, Kapur, Karssemeijer,
  Marchiori, Pesteie, Guttmann, de~Leeuw, Tempany, van Ginneken, Fedorov,
  Abolmaesumi, Platel, and Wells]{ghafoorian2017transfer}
Mohsen Ghafoorian, Alireza Mehrtash, Tina Kapur, Nico Karssemeijer, Elena
  Marchiori, Mehran Pesteie, Charles R.~G. Guttmann, Frank-Erik de Leeuw,
  Clare~M. Tempany, Bram van Ginneken, Andriy Fedorov, Purang Abolmaesumi, Bram
  Platel, and William~M. Wells.
\newblock Transfer learning for domain adaptation in {MRI}: Application in
  brain lesion segmentation.
\newblock In \emph{Medical Image Computing and Computer Assisted Intervention
  (MICCAI)}, pages 516--524, 2017.

\bibitem[Gibbs and Turnbull(2003)]{gibbs2003breasttexture}
Peter Gibbs and Lindsay~W. Turnbull.
\newblock Textural analysis of contrast-enhanced {MR} images of the breast.
\newblock \emph{Magnetic Resonance in Medicine}, 50\penalty0 (1):\penalty0
  92--98, 2003.

\bibitem[Gopinath et~al.(2024)Gopinath, Hoopes, Alexander, Arnold, Balbastre,
  Billot, Casamitjana, Cheng, Chua, Edlow, Fischl, Gazula, Hoffmann, Keene,
  Kim, Kimberly, Laguna, Larson, Van~Leemput, Puonti, Rodrigues, Rosen,
  Tregidgo, Varadarajan, Young, Dalca, and Iglesias]{gopinath2024synthetic}
Karthik Gopinath, Andrew Hoopes, Daniel~C. Alexander, Steven~E. Arnold, Yael
  Balbastre, Benjamin Billot, Adri{\`a} Casamitjana, You Cheng, Russ Yue~Zhi
  Chua, Brian~L. Edlow, Bruce Fischl, Harshvardhan Gazula, Malte Hoffmann,
  C.~Dirk Keene, Seunghoi Kim, W.~Taylor Kimberly, Sonia Laguna, Kathleen~E.
  Larson, Koen Van~Leemput, Oula Puonti, Livia~M. Rodrigues, Matthew~S. Rosen,
  Henry F.~J. Tregidgo, Divya Varadarajan, Sean~I. Young, Adrian~V. Dalca, and
  Juan~Eugenio Iglesias.
\newblock Synthetic data in generalizable, learning-based neuroimaging.
\newblock \emph{Imaging Neuroscience}, 2:\penalty0 1--22, 2024.

\bibitem[Gross et~al.(2023)Gross, Arora, Huber, K{\"u}c{\"u}kkaya, and
  Onofrey]{gross2023liverhccseg}
Moritz Gross, Sandeep Arora, Steffen Huber, Ahmet~S. K{\"u}c{\"u}kkaya, and
  John~A. Onofrey.
\newblock {LiverHccSeg}: A publicly available multiphasic {MRI} dataset with
  liver and {HCC} tumor segmentations and inter-rater agreement analysis.
\newblock \emph{Data in Brief}, 51:\penalty0 109662, 2023.

\bibitem[Haber and Modersitzki(2006)]{haber2006ngf}
Eldad Haber and Jan Modersitzki.
\newblock Intensity gradient based registration and fusion of multi-modal
  images.
\newblock In \emph{Medical Image Computing and Computer Assisted Intervention
  (MICCAI)}, pages 726--733, 2006.

\bibitem[Haralick et~al.(1973)Haralick, Shanmugam, and
  Dinstein]{haralick1973texture}
Robert~M. Haralick, K. Shanmugam, and Its'hak Dinstein.
\newblock Textural features for image classification.
\newblock \emph{IEEE Transactions on Systems, Man, and Cybernetics},
  SMC-3\penalty0 (6):\penalty0 610--621, 1973.

\bibitem[Harrison et~al.(2010)Harrison, Raunio, Holli, Luukkaala, Savio,
  Elovaara, Soimakallio, Eskola, and Dastidar]{harrison2010mstexture}
Lara C.~V. Harrison, Minna Raunio, Kirsi~K. Holli, Tiina Luukkaala, Sami Savio,
  Irina Elovaara, Seppo Soimakallio, Hannu~J. Eskola, and Prasun Dastidar.
\newblock {MRI} texture analysis in multiple sclerosis: Toward a clinical
  analysis protocol.
\newblock \emph{Academic Radiology}, 17\penalty0 (6):\penalty0 696--707, 2010.

\bibitem[Heimann et~al.(2009)Heimann, {van Ginneken}, Styner, Arzhaeva, Aurich,
  Bauer, Beck, Becker, Beichel, Bekes, et~al.]{heimann2009comparison}
Tobias Heimann, Bram {van Ginneken}, Martin~A. Styner, Yulia Arzhaeva, Volker
  Aurich, Christian Bauer, Andreas Beck, Christoph Becker, Reinhard Beichel,
  Gy{\"o}rgy Bekes, et~al.
\newblock Comparison and evaluation of methods for liver segmentation from {CT}
  datasets.
\newblock \emph{IEEE Transactions on Medical Imaging}, 28\penalty0
  (8):\penalty0 1251--1265, 2009.

\bibitem[Herlidou-M{\^e}me et~al.(2003)Herlidou-M{\^e}me, Constans, Carsin,
  Olivie, Eliat, Nadal-Desbarats, Gondry, Le~Rumeur, Idy-Peretti, and
  de~Certaines]{herlidou2003mritexture}
S. Herlidou-M{\^e}me, J.~M. Constans, B. Carsin, D. Olivie, P.~A. Eliat, L.
  Nadal-Desbarats, C. Gondry, E. Le~Rumeur, I. Idy-Peretti, and J.~D. de
  Certaines.
\newblock {MRI} texture analysis on texture test objects, normal brain and
  intracranial tumors.
\newblock \emph{Magnetic Resonance Imaging}, 21\penalty0 (9):\penalty0
  989--993, 2003.

\bibitem[Hermann et~al.(2020)Hermann, Chen, and
  Kornblith]{hermann2020texturebias}
Katherine~L. Hermann, Ting Chen, and Simon Kornblith.
\newblock The origins and prevalence of texture bias in convolutional neural
  networks.
\newblock In \emph{Advances in Neural Information Processing Systems
  (NeurIPS)}, pages 19000--19015, 2020.

\bibitem[Hoffmann et~al.(2022)Hoffmann, Billot, Greve, Iglesias, Fischl, and
  Dalca]{hoffmann2022synthmorph}
Malte Hoffmann, Benjamin Billot, Douglas~N. Greve, Juan~Eugenio Iglesias, Bruce
  Fischl, and Adrian~V. Dalca.
\newblock {SynthMorph}: Learning contrast-invariant registration without
  acquired images.
\newblock \emph{IEEE Transactions on Medical Imaging}, 41\penalty0
  (3):\penalty0 543--558, 2022.

\bibitem[Holm(1979)]{holm1979}
Sture Holm.
\newblock A simple sequentially rejective multiple test procedure.
\newblock \emph{Scandinavian Journal of Statistics}, 6\penalty0 (2):\penalty0
  65--70, 1979.

\bibitem[Hoopes et~al.(2022)Hoopes, Mora, Dalca, Fischl, and
  Hoffmann]{hoopes2022synthstrip}
Andrew Hoopes, Jocelyn~S. Mora, Adrian~V. Dalca, Bruce Fischl, and Malte
  Hoffmann.
\newblock {SynthStrip}: Skull-stripping for any brain image.
\newblock \emph{NeuroImage}, 260:\penalty0 119474, 2022.

\bibitem[Hylton et~al.(2012)Hylton, Blume, Bernreuter, Pisano, Rosen, Morris,
  Weatherall, Lehman, Newstead, Polin, Marques, Esserman, and
  Schnall]{hylton2012ispy1}
Nola~M. Hylton, Jeffrey~D. Blume, Wanda~K. Bernreuter, Etta~D. Pisano, Mark~A.
  Rosen, Elizabeth~A. Morris, Paul~T. Weatherall, Constance~D. Lehman,
  Gillian~M. Newstead, Sandra Polin, Helga~S. Marques, Laura~J. Esserman, and
  Mitchell~D. Schnall.
\newblock Locally advanced breast cancer: {MR} imaging for prediction of
  response to neoadjuvant chemotherapy---results from {ACRIN} 6657/{I-SPY}
  {TRIAL}.
\newblock \emph{Radiology}, 263\penalty0 (3):\penalty0 663--672, 2012.

\bibitem[Iglesias et~al.(2023)Iglesias, Billot, Balbastre, Magdamo, Arnold,
  Das, Edlow, Alexander, Golland, and Fischl]{iglesias2023synthsr}
Juan~E. Iglesias, Benjamin Billot, Ya{\"e}l Balbastre, Colin Magdamo, Steven~E.
  Arnold, Sudeshna Das, Brian~L. Edlow, Daniel~C. Alexander, Polina Golland,
  and Bruce Fischl.
\newblock {SynthSR}: A public {AI} tool to turn heterogeneous clinical brain
  scans into high-resolution {T1}-weighted images for {3D} morphometry.
\newblock \emph{Science Advances}, 9\penalty0 (5):\penalty0 eadd3607, 2023.

\bibitem[Isensee et~al.(2021)Isensee, Jaeger, Kohl, Petersen, and
  Maier-Hein]{isensee2021nnunet}
Fabian Isensee, Paul~F. Jaeger, Simon A.~A. Kohl, Jens Petersen, and Klaus~H.
  Maier-Hein.
\newblock {nnU-Net}: A self-configuring method for deep learning-based
  biomedical image segmentation.
\newblock \emph{Nature Methods}, 18\penalty0 (2):\penalty0 203--211, 2021.

\bibitem[Isensee et~al.(2024)Isensee, Wald, Ulrich, Baumgartner, Roy,
  Maier-Hein, and Jaeger]{isensee2024revisited}
Fabian Isensee, Tassilo Wald, Constantin Ulrich, Michael Baumgartner, Saikat
  Roy, Klaus Maier-Hein, and Paul~F. Jaeger.
\newblock {nnU-Net} revisited: A call for rigorous validation in {3D} medical
  image segmentation.
\newblock In \emph{Medical Image Computing and Computer Assisted Intervention
  (MICCAI)}, pages 488--498, 2024.

\bibitem[Jayachandran~Preetha et~al.(2021)Jayachandran~Preetha, Meredig,
  Brugnara, Mahmutoglu, Foltyn, Isensee, Kessler, Pfl{\"u}ger, Schell,
  Neuberger, Petersen, Wick, Heiland, Debus, Platten, Idbaih, Brandes, Winkler,
  van~den Bent, Nabors, Stupp, Maier-Hein, Gorlia, Tonn, Weller, Wick,
  Bendszus, and Vollmuth]{jayachandranpreetha2021synthetic}
Chandrakanth Jayachandran~Preetha, Hagen Meredig, Gianluca Brugnara, Mustafa~A.
  Mahmutoglu, Martha Foltyn, Fabian Isensee, Tobias Kessler, Irada Pfl{\"u}ger,
  Marianne Schell, Ulf Neuberger, Jens Petersen, Antje Wick, Sabine Heiland,
  J{\"u}rgen Debus, Michael Platten, Ahmed Idbaih, Alba~A. Brandes, Frank
  Winkler, Martin~J. van~den Bent, Burt Nabors, Roger Stupp, Klaus~H.
  Maier-Hein, Thierry Gorlia, J{\"o}rg-Christian Tonn, Michael Weller, Wolfgang
  Wick, Martin Bendszus, and Philipp Vollmuth.
\newblock Deep-learning-based synthesis of post-contrast {T1}-weighted {MRI}
  for tumour response assessment in neuro-oncology: a multicentre,
  retrospective cohort study.
\newblock \emph{The Lancet Digital Health}, 3\penalty0 (12):\penalty0
  e784--e794, 2021.

\bibitem[Ji et~al.(2022)Ji, Bai, Ge, Yang, Zhu, Zhang, Li, Zhang, Ma, Wan, and
  Luo]{ji2022amos}
Yuanfeng Ji, Haotian Bai, Chongjian Ge, Jie Yang, Ye Zhu, Ruimao Zhang, Zhen
  Li, Lingyan Zhang, Wanling Ma, Xiang Wan, and Ping Luo.
\newblock {AMOS}: A large-scale abdominal multi-organ benchmark for versatile
  medical image segmentation.
\newblock In \emph{Advances in Neural Information Processing Systems
  (NeurIPS)}, pages 36722--36732, 2022.

\bibitem[Karani et~al.(2018)Karani, Chaitanya, Baumgartner, and
  Konukoglu]{karani2018lifelong}
Neerav Karani, Krishna Chaitanya, Christian Baumgartner, and Ender Konukoglu.
\newblock A lifelong learning approach to brain {MR} segmentation across
  scanners and protocols.
\newblock In \emph{Medical Image Computing and Computer Assisted Intervention
  (MICCAI)}, pages 476--484, 2018.

\bibitem[Kassner and Thornhill(2010)]{kassner2010textureneuro}
A. Kassner and R.~E. Thornhill.
\newblock Texture analysis: A review of neurologic {MR} imaging applications.
\newblock \emph{American Journal of Neuroradiology}, 31\penalty0 (5):\penalty0
  809--816, 2010.

\bibitem[Kavur et~al.(2021)Kavur, Gezer, Barı{\c{s}}, Aslan, Conze, Groza,
  Pham, Chatterjee, Ernst, {\"O}zkan, et~al.]{kavur2021chaos}
A.~Emre Kavur, N.~Sinem Gezer, Mustafa Barı{\c{s}}, Sinem Aslan, Pierre-Henri
  Conze, Vladimir Groza, Duc~Duy Pham, Soumick Chatterjee, Philipp Ernst,
  Sava{\c{s}} {\"O}zkan, et~al.
\newblock {CHAOS Challenge} -- combined ({CT-MR}) healthy abdominal organ
  segmentation.
\newblock \emph{Medical Image Analysis}, 69:\penalty0 101950, 2021.

\bibitem[Kim et~al.(2023)Kim, Kim, and Kim]{kim2023tldr}
Sunghwan Kim, Dae-hwan Kim, and Hoseong Kim.
\newblock Texture learning domain randomization for domain generalized
  segmentation.
\newblock In \emph{Proceedings of the IEEE/CVF International Conference on
  Computer Vision (ICCV)}, pages 677--687, 2023.

\bibitem[Laso et~al.(2024)Laso, Cerri, Sorby-Adams, Guo, Mateen, Goebl, Wu,
  Liu, Li, Young, Billot, Puonti, et~al.]{laso2024wmhsynthseg}
Pablo Laso, Stefano Cerri, Annabel Sorby-Adams, Jennifer Guo, Farrah Mateen,
  Philipp Goebl, Jiaming Wu, Peirong Liu, Hongwei Li, Sean~I. Young, Benjamin
  Billot, Oula Puonti, et~al.
\newblock Quantifying white matter hyperintensity and brain volumes in
  heterogeneous clinical and low-field portable {MRI}.
\newblock In \emph{IEEE International Symposium on Biomedical Imaging (ISBI)},
  pages 1--5, 2024.

\bibitem[Lesjak et~al.(2018)Lesjak, Galimzianova, Koren, Lukin, Pernu\v{s},
  Likar, and \v{S}piclin]{lesjak2018openms}
\v{Z}iga Lesjak, Alfiia Galimzianova, Ale\v{s} Koren, Matej Lukin, Franjo
  Pernu\v{s}, Bo\v{s}tjan Likar, and \v{Z}iga \v{S}piclin.
\newblock A novel public {MR} image dataset of multiple sclerosis patients with
  lesion segmentations based on multi-rater consensus.
\newblock \emph{Neuroinformatics}, 16\penalty0 (1):\penalty0 51--63, 2018.

\bibitem[Li et~al.(2017)Li, Yang, Song, and Hospedales]{li2017pacs}
Da Li, Yongxin Yang, Yi-Zhe Song, and Timothy~M. Hospedales.
\newblock Deeper, broader and artier domain generalization.
\newblock In \emph{Proceedings of the IEEE International Conference on Computer
  Vision (ICCV)}, pages 5542--5550, 2017.

\bibitem[Li et~al.(2024)Li, Li, Chen, Ou, Shu, and Miao]{li2024raffesdg}
Heng Li, Haojin Li, Jianyu Chen, Mingyang Ou, Hai Shu, and Heng Miao.
\newblock {RaffeSDG}: Random frequency filtering enabled single-source domain
  generalization for medical image segmentation.
\newblock \emph{arXiv preprint arXiv:2405.01228}, 2024.

\bibitem[Li et~al.(2021{\natexlab{a}})Li, Gao, Cao, Huang, Weng, Mi, Yu, Li,
  and Xia]{li2021pden}
Lei Li, Ke Gao, Juan Cao, Ziyao Huang, Yepeng Weng, Xiaoyue Mi, Zhengze Yu,
  Xiaoya Li, and Boyang Xia.
\newblock Progressive domain expansion network for single domain
  generalization.
\newblock In \emph{Proceedings of the IEEE/CVF Conference on Computer Vision
  and Pattern Recognition (CVPR)}, pages 224--233, 2021{\natexlab{a}}.

\bibitem[Li et~al.(2022{\natexlab{a}})Li, Newitt, Gibbs, Wilmes, Jones, Arasu,
  Strand, Onishi, Nguyen, Kornak, et~al.]{li2022ispy2}
Wen Li, David~C. Newitt, Jessica Gibbs, Lisa~J. Wilmes, Ella~F. Jones,
  Vignesh~A. Arasu, Fredrik Strand, Natsuko Onishi, Alex Anh-Tu Nguyen, John
  Kornak, et~al.
\newblock {I-SPY 2 Breast Dynamic Contrast Enhanced MRI (I-SPY2 TRIAL)}.
\newblock The Cancer Imaging Archive, 2022{\natexlab{a}}.
\newblock Version 1. DOI: 10.7937/TCIA.D8Z0-9T85.

\bibitem[Li et~al.(2022{\natexlab{b}})Li, Dai, Ge, Liu, Shan, and
  Duan]{li2022dsu}
Xiaotong Li, Yongxing Dai, Yixiao Ge, Jun Liu, Ying Shan, and Ling-Yu Duan.
\newblock Uncertainty modeling for out-of-distribution generalization.
\newblock In \emph{International Conference on Learning Representations
  (ICLR)}, 2022{\natexlab{b}}.

\bibitem[Li et~al.(2021{\natexlab{b}})Li, Yu, Tan, Mei, Tang, Shen, Yuille, and
  Xie]{li2021shapetexture}
Yingwei Li, Qihang Yu, Mingxing Tan, Jieru Mei, Peng Tang, Wei Shen, Alan
  Yuille, and Cihang Xie.
\newblock Shape-texture debiased neural network training.
\newblock In \emph{International Conference on Learning Representations
  (ICLR)}, 2021{\natexlab{b}}.

\bibitem[Liu et~al.(2021)Liu, Chen, Qin, Dou, and Heng]{liu2021feddg}
Quande Liu, Cheng Chen, Jing Qin, Qi Dou, and Pheng-Ann Heng.
\newblock {FedDG}: Federated domain generalization on medical image
  segmentation via episodic learning in continuous frequency space.
\newblock In \emph{Proceedings of the IEEE/CVF Conference on Computer Vision
  and Pattern Recognition (CVPR)}, pages 1013--1023, 2021.

\bibitem[Lou et~al.(2025)Lou, Ying, Liu, Zhou, Zhang, and Yu]{lou2025sdrformer}
Meng Lou, Hanning Ying, Xiaoqing Liu, Hong-Yu Zhou, Yuqin Zhang, and Yizhou Yu.
\newblock {SDR-Former}: A {Siamese} dual-resolution transformer for liver
  lesion classification using {3D} multi-phase imaging.
\newblock \emph{Neural Networks}, 185:\penalty0 107228, 2025.

\bibitem[Ma et~al.(2025)Ma, Yang, Kim, Chen, Baharoon, Fallahpour, Asakereh,
  Lyu, and Wang]{ma2025medsam2}
Jun Ma, Zongxin Yang, Sumin Kim, Bihui Chen, Mohammed Baharoon, Adibvafa
  Fallahpour, Reza Asakereh, Hongwei Lyu, and Bo Wang.
\newblock {MedSAM2}: {Segment Anything} in {3D} medical images and videos.
\newblock \emph{arXiv preprint arXiv:2504.03600}, 2025.

\bibitem[Menze et~al.(2015)Menze, Jakab, Bauer, Kalpathy-Cramer, Farahani,
  Kirby, et~al.]{menze2015brats}
Bjoern~H. Menze, Andras Jakab, Stefan Bauer, Jayashree Kalpathy-Cramer, Keyvan
  Farahani, Justin Kirby, et~al.
\newblock The multimodal brain tumor image segmentation benchmark ({BRATS}).
\newblock \emph{IEEE Transactions on Medical Imaging}, 34\penalty0
  (10):\penalty0 1993--2024, 2015.

\bibitem[Molinier et~al.(2026)Molinier, M\"{o}ller, Dagonneau, Curto-Vilalta,
  Graf, Atad, Rueckert, Kirschke, and Cohen-Adad]{molinier2026auglab}
Nathan Molinier, Hendrik M\"{o}ller, Thomas Dagonneau, Anna Curto-Vilalta,
  Robert Graf, Matan Atad, Daniel Rueckert, Jan~S. Kirschke, and Julien
  Cohen-Adad.
\newblock One sequence to segment them all: Efficient data augmentation for
  {CT} and {MRI} cross-domain {3D} spine segmentation.
\newblock In \emph{Medical Image Computing and Computer Assisted Intervention
  (MICCAI)}, pages 391--401. Springer Nature Switzerland, 2026.

\bibitem[Mummadi et~al.(2021)Mummadi, Subramaniam, Hutmacher, Vitay, Fischer,
  and Metzen]{mummadi2021shapebias}
Chaithanya~Kumar Mummadi, Ranjitha Subramaniam, Robin Hutmacher, Julien Vitay,
  Volker Fischer, and Jan~Hendrik Metzen.
\newblock Does enhanced shape bias improve neural network robustness to common
  corruptions?
\newblock In \emph{International Conference on Learning Representations
  (ICLR)}, 2021.

\bibitem[Narayana et~al.(2020)Narayana, Coronado, Sujit, Wolinsky, Lublin, and
  Gabr]{narayana2020mslesions}
Ponnada~A. Narayana, Ivan Coronado, Sheeba~J. Sujit, Jerry~S. Wolinsky, Fred~D.
  Lublin, and Refaat~E. Gabr.
\newblock Deep learning for predicting enhancing lesions in multiple sclerosis
  from noncontrast {MRI}.
\newblock \emph{Radiology}, 294\penalty0 (2):\penalty0 398--404, 2020.

\bibitem[Nie et~al.(2018)Nie, Trullo, Lian, Wang, Petitjean, Ruan, Wang, and
  Shen]{nie2018synthesis}
Dong Nie, Roger Trullo, Jun Lian, Li Wang, Caroline Petitjean, Su Ruan, Qian
  Wang, and Dinggang Shen.
\newblock Medical image synthesis with deep convolutional adversarial networks.
\newblock \emph{IEEE Transactions on Biomedical Engineering}, 65\penalty0
  (12):\penalty0 2720--2730, 2018.

\bibitem[Ouyang et~al.(2023)Ouyang, Chen, Li, Li, Qin, Bai, and
  Rueckert]{ouyang2022gin}
Cheng Ouyang, Chen Chen, Surui Li, Zeju Li, Chen Qin, Wenjia Bai, and Daniel
  Rueckert.
\newblock Causality-inspired single-source domain generalization for medical
  image segmentation.
\newblock \emph{IEEE Transactions on Medical Imaging}, 42\penalty0
  (4):\penalty0 1095--1106, 2023.

\bibitem[Oyama et~al.(2019)Oyama, Hiraoka, Obayashi, Saikawa, Furui, Shiraishi,
  Kumagai, Hayashi, and Kotoku]{oyama2019hepatictexture}
Asuka Oyama, Yasuaki Hiraoka, Ippei Obayashi, Yusuke Saikawa, Shigeru Furui,
  Kenshiro Shiraishi, Shinobu Kumagai, Tatsuya Hayashi, and Jun'ichi Kotoku.
\newblock Hepatic tumor classification using texture and topology analysis of
  non-contrast-enhanced three-dimensional {T1}-weighted {MR} images with a
  radiomics approach.
\newblock \emph{Scientific Reports}, 9:\penalty0 8764, 2019.

\bibitem[Partridge et~al.(2018)Partridge, Zhang, Newitt, Gibbs, Chenevert,
  Rosen, Bolan, Marques, Romanoff, Cimino, Joe, Umphrey, Ojeda-Fournier, Dogan,
  Oh, Abe, Drukteinis, Esserman, and Hylton]{partridge2018acrin6698}
Savannah~C. Partridge, Zheng Zhang, David~C. Newitt, Jessica~E. Gibbs,
  Thomas~L. Chenevert, Mark~A. Rosen, Patrick~J. Bolan, Helga~S. Marques,
  Justin Romanoff, Lisa Cimino, Bonnie~N. Joe, Heidi~R. Umphrey, Haydee
  Ojeda-Fournier, Basak Dogan, Karen Oh, Hiroyuki Abe, Jennifer~S. Drukteinis,
  Laura~J. Esserman, and Nola~M. Hylton.
\newblock Diffusion-weighted {MRI} findings predict pathologic response in
  neoadjuvant treatment of breast cancer: The {ACRIN} 6698 multicenter trial.
\newblock \emph{Radiology}, 289\penalty0 (3):\penalty0 618--627, 2018.

\bibitem[Podobnik et~al.(2023)Podobnik, Strojan, Peterlin, Ibragimov, and
  Vrtovec]{podobnik2023hanseg}
Ga{\v{s}}per Podobnik, Primo{\v{z}} Strojan, Primo{\v{z}} Peterlin, Bulat
  Ibragimov, and Toma{\v{z}} Vrtovec.
\newblock {HaN-Seg}: The head and neck organ-at-risk {CT} and {MR} segmentation
  dataset.
\newblock \emph{Medical Physics}, 50\penalty0 (3):\penalty0 1917--1927, 2023.

\bibitem[Qiao et~al.(2020)Qiao, Zhao, and Peng]{qiao2020mada}
Fengchun Qiao, Long Zhao, and Xi Peng.
\newblock Learning to learn single domain generalization.
\newblock In \emph{Proceedings of the IEEE/CVF Conference on Computer Vision
  and Pattern Recognition (CVPR)}, pages 12553--12562, 2020.

\bibitem[Qiao et~al.(2024)Qiao, Wang, Qu, Su, Jiang, and Guo]{qiao2024ras}
Qiang Qiao, Wenyu Wang, Meixia Qu, Kun Su, Bin Jiang, and Qiang Guo.
\newblock Medical image segmentation via single-source domain generalization
  with random amplitude spectrum synthesis.
\newblock In \emph{Medical Image Computing and Computer Assisted Intervention
  (MICCAI)}, pages 435--445, 2024.

\bibitem[Quinton et~al.(2023)Quinton, Popoff, Presles, Leclerc, Meriaudeau,
  Nodari, Lopez, Pellegrinelli, Chevallier, Ginhac, Vrigneaud, and
  Alberini]{quinton2023atlas}
F{\'e}lix Quinton, Romain Popoff, Beno{\^i}t Presles, Sarah Leclerc, Fabrice
  Meriaudeau, Guillaume Nodari, Olivier Lopez, Julie Pellegrinelli, Olivier
  Chevallier, Dominique Ginhac, Jean-Marc Vrigneaud, and Jean-Louis Alberini.
\newblock A {Tumour and Liver Automatic Segmentation} ({ATLAS}) dataset on
  contrast-enhanced magnetic resonance imaging for hepatocellular carcinoma.
\newblock \emph{Data}, 8\penalty0 (5):\penalty0 79, 2023.

\bibitem[Raudaschl et~al.(2017)Raudaschl, Zaffino, Sharp, Spadea, Chen, Dawant,
  Albrecht, Gass, Langguth, L{\"u}thi, et~al.]{raudaschl2017pddca}
Patrik~F. Raudaschl, Paolo Zaffino, Gregory~C. Sharp, Maria~Francesca Spadea,
  Antong Chen, Benoit~M. Dawant, Thomas Albrecht, Tobias Gass, Christoph
  Langguth, Marcel L{\"u}thi, et~al.
\newblock Evaluation of segmentation methods on head and neck {CT}:
  Auto-segmentation challenge 2015.
\newblock \emph{Medical Physics}, 44\penalty0 (5):\penalty0 2020--2036, 2017.

\bibitem[Richter et~al.(2016)Richter, Vineet, Roth, and
  Koltun]{richter2016playing}
Stephan~R. Richter, Vibhav Vineet, Stefan Roth, and Vladlen Koltun.
\newblock Playing for data: Ground truth from computer games.
\newblock In \emph{European Conference on Computer Vision (ECCV)}, pages
  102--118, 2016.

\bibitem[Saha et~al.(2018)Saha, Harowicz, Grimm, Kim, Ghate, Walsh, and
  Mazurowski]{saha2018duke}
Ashirbani Saha, Michael~R. Harowicz, Lars~J. Grimm, Connie~E. Kim, Sujata~V.
  Ghate, Ruth Walsh, and Maciej~A. Mazurowski.
\newblock A machine learning approach to radiogenomics of breast cancer: A
  study of 922 subjects and 529 {DCE-MRI} features.
\newblock \emph{British Journal of Cancer}, 119\penalty0 (4):\penalty0
  508--516, 2018.

\bibitem[Shin et~al.(2023)Shin, Kim, Kim, Jun, Eo, and Hwang]{shin2023sdcuda}
Hyungseob Shin, Hyeongyu Kim, Sewon Kim, Yohan Jun, Taejoon Eo, and Dosik
  Hwang.
\newblock {SDC-UDA}: Volumetric unsupervised domain adaptation framework for
  slice-direction continuous cross-modality medical image segmentation.
\newblock In \emph{Proceedings of the IEEE/CVF Conference on Computer Vision
  and Pattern Recognition (CVPR)}, pages 7412--7421, 2023.

\bibitem[Simpson et~al.(2019)Simpson, Antonelli, Bakas, Bilello, Farahani, van
  Ginneken, Kopp-Schneider, Landman, Litjens, Menze, et~al.]{simpson2019msd}
Amber~L. Simpson, Michela Antonelli, Spyridon Bakas, Michel Bilello, Keyvan
  Farahani, Bram van Ginneken, Annette Kopp-Schneider, Bennett~A. Landman,
  Geert Litjens, Bjoern Menze, et~al.
\newblock A large annotated medical image dataset for the development and
  evaluation of segmentation algorithms.
\newblock \emph{arXiv preprint arXiv:1902.09063}, 2019.

\bibitem[Su et~al.(2023)Su, Yao, Yang, Huang, Wang, and Sun]{su2023slaug}
Zixian Su, Kai Yao, Xi Yang, Kaizhu Huang, Qiufeng Wang, and Jie Sun.
\newblock Rethinking data augmentation for single-source domain generalization
  in medical image segmentation.
\newblock In \emph{Proceedings of the AAAI Conference on Artificial
  Intelligence (AAAI)}, pages 2366--2374, 2023.

\bibitem[Suzuki et~al.(2013)Suzuki, Huynh, Liu, Calabrese, Zhou, Oto, and
  Hori]{lee2007gaclivers}
Kenji Suzuki, Hieu~Trung Huynh, Yipeng Liu, Dominic Calabrese, Karen Zhou,
  Aytekin Oto, and Masatoshi Hori.
\newblock Computerized segmentation of liver in hepatic {CT} and {MRI} by means
  of level-set geodesic active contouring.
\newblock In \emph{Annual International Conference of the IEEE Engineering in
  Medicine and Biology Society (EMBC)}, pages 2984--2987, 2013.

\bibitem[Thaler et~al.(2026)Thaler, Urschler, Kozi{\'n}ski, Gsell, Plank, and
  {\v{S}}tern]{thaler2025semrandconv}
Franz Thaler, Martin Urschler, Mateusz Kozi{\'n}ski, Matthias A.~F. Gsell,
  Gernot Plank, and Darko {\v{S}}tern.
\newblock Semantic-aware random convolution and source matching for domain
  generalization in medical image segmentation.
\newblock \emph{IEEE Access}, 14:\penalty0 64338--64356, 2026.

\bibitem[Theodoridis et~al.(2022)Theodoridis, Hofmann, Maucher, and
  Schilling]{theodoridis2022trapped}
Johannes Theodoridis, Jessica Hofmann, Johannes Maucher, and Andreas Schilling.
\newblock Trapped in texture bias? {A} large scale comparison of deep instance
  segmentation.
\newblock In \emph{European Conference on Computer Vision (ECCV)}, pages
  609--627, 2022.

\bibitem[Tobin et~al.(2017)Tobin, Fong, Ray, Schneider, Zaremba, and
  Abbeel]{tobin2017domain}
Josh Tobin, Rachel Fong, Alex Ray, Jonas Schneider, Wojciech Zaremba, and
  Pieter Abbeel.
\newblock Domain randomization for transferring deep neural networks from
  simulation to the real world.
\newblock In \emph{IEEE/RSJ International Conference on Intelligent Robots and
  Systems (IROS)}, pages 23--30, 2017.

\bibitem[Valabregue et~al.(2026)Valabregue, Khemir, Badinet, Rousseau, Auzias,
  and Dorent]{valabregue2026siam}
Romain Valabregue, Ines Khemir, Eric Badinet, Fran\c{c}ois Rousseau, Guillaume
  Auzias, and Reuben Dorent.
\newblock {SIAM}: Head and brain {MRI} segmentation from few high-quality
  templates via synthetic training.
\newblock \emph{arXiv preprint arXiv:2605.02737}, 2026.

\bibitem[van~der Graaf et~al.(2024)van~der Graaf, van Hooff, Buckens, Rutten,
  van Susante, Kroeze, de~Kleuver, van Ginneken, and
  Lessmann]{vandergraaf2024spider}
Jasper~W. van~der Graaf, Miranda~L. van Hooff, Constantinus F.~M. Buckens,
  Matthieu Rutten, Job L.~C. van Susante, Robert~Jan Kroeze, Marinus de
  Kleuver, Bram van Ginneken, and Nikolas Lessmann.
\newblock Lumbar spine segmentation in {MR} images: A dataset and a public
  benchmark.
\newblock \emph{Scientific Data}, 11\penalty0 (1):\penalty0 264, 2024.

\bibitem[von K{\"u}gelgen et~al.(2021)von K{\"u}gelgen, Sharma, Gresele,
  Brendel, Sch{\"o}lkopf, Besserve, and Locatello]{vonkugelgen2021content}
Julius von K{\"u}gelgen, Yash Sharma, Luigi Gresele, Wieland Brendel, Bernhard
  Sch{\"o}lkopf, Michel Besserve, and Francesco Locatello.
\newblock Self-supervised learning with data augmentations provably isolates
  content from style.
\newblock In \emph{Advances in Neural Information Processing Systems
  (NeurIPS)}, 2021.

\bibitem[Wang et~al.(2020)Wang, Yu, Li, Yang, Fu, and Heng]{wang2020dofe}
Shujun Wang, Lequan Yu, Kang Li, Xin Yang, Chi-Wing Fu, and Pheng-Ann Heng.
\newblock {DoFE}: Domain-oriented feature embedding for generalizable fundus
  image segmentation on unseen datasets.
\newblock \emph{IEEE Transactions on Medical Imaging}, 39\penalty0
  (12):\penalty0 4237--4248, 2020.

\bibitem[Warrington et~al.(2025)Warrington, Torchi, Mougin, Campbell, Ntata,
  Craig, Assimopoulos, Alfaro-Almagro, Miller, Jenkinson, Morgan, and
  Sotiropoulos]{warrington2025onharmony}
Shaun Warrington, Andrea Torchi, Olivier Mougin, Jon Campbell, Asante Ntata,
  Martin Craig, Stephania Assimopoulos, Fidel Alfaro-Almagro, Karla~L. Miller,
  Mark Jenkinson, Paul~S. Morgan, and Stamatios~N. Sotiropoulos.
\newblock A multi-site, multi-modal travelling-heads resource for brain {MRI}
  harmonisation.
\newblock \emph{Scientific Data}, 12\penalty0 (1):\penalty0 609, 2025.

\bibitem[Wasserthal and {Akinci D'Antonoli}(2025)]{totalsegmri2025zenodo}
Jakob Wasserthal and Tugba {Akinci D'Antonoli}.
\newblock {TotalSegmentator MRI} dataset: 616 {MRI} images with segmentations
  for 50 anatomical regions.
\newblock Zenodo, 2025.
\newblock Version 2.0.0. DOI: 10.5281/zenodo.14710732.

\bibitem[Wasserthal et~al.(2023)Wasserthal, Breit, Meyer, Pradella, Hinck,
  Sauter, Heye, Boll, Cyriac, Yang, Bach, and Segeroth]{wasserthal2023totalseg}
Jakob Wasserthal, Hanns-Christian Breit, Manfred~T. Meyer, Maurice Pradella,
  Daniel Hinck, Alexander~W. Sauter, Tobias Heye, Daniel~T. Boll, Joshy Cyriac,
  Shan Yang, Michael Bach, and Martin Segeroth.
\newblock {TotalSegmentator}: Robust segmentation of 104 anatomic structures in
  {CT} images.
\newblock \emph{Radiology: Artificial Intelligence}, 5\penalty0 (5):\penalty0
  e230024, 2023.

\bibitem[Wen et~al.(2023)Wen, van~den Bent, Youssef, Cloughesy, Ellingson,
  Weller, Galanis, Barboriak, de~Groot, Gilbert, Huang, Lassman, Mehta,
  Molinaro, Preusser, Rahman, Shankar, Stupp, Villanueva-Meyer, Wick,
  Macdonald, Reardon, Vogelbaum, and Chang]{wen2023rano2}
Patrick~Y. Wen, Martin van~den Bent, Gilbert Youssef, Timothy~F. Cloughesy,
  Benjamin~M. Ellingson, Michael Weller, Evanthia Galanis, Daniel~P. Barboriak,
  John de Groot, Mark~R. Gilbert, Raymond Huang, Andrew~B. Lassman, Minesh
  Mehta, Annette~M. Molinaro, Matthias Preusser, Rifaquat Rahman, Lalitha~K.
  Shankar, Roger Stupp, Javier~E. Villanueva-Meyer, Wolfgang Wick, David~R.
  Macdonald, David~A. Reardon, Michael~A. Vogelbaum, and Susan~M. Chang.
\newblock {RANO} 2.0: Update to the {Response Assessment in Neuro-Oncology}
  criteria for high- and low-grade gliomas in adults.
\newblock \emph{Journal of Clinical Oncology}, 41\penalty0 (33):\penalty0
  5187--5199, 2023.

\bibitem[Xu et~al.(2021{\natexlab{a}})Xu, Zhang, Zhang, Wang, and
  Tian]{xu2021fact}
Qinwei Xu, Ruipeng Zhang, Ya Zhang, Yanfeng Wang, and Qi Tian.
\newblock A {Fourier}-based framework for domain generalization.
\newblock In \emph{Proceedings of the IEEE/CVF Conference on Computer Vision
  and Pattern Recognition (CVPR)}, pages 14383--14392, 2021{\natexlab{a}}.

\bibitem[Xu et~al.(2021{\natexlab{b}})Xu, Liu, Yang, Raffel, and
  Niethammer]{xu2021randconv}
Zhenlin Xu, Deyi Liu, Junlin Yang, Colin Raffel, and Marc Niethammer.
\newblock Robust and generalizable visual representation learning via random
  convolutions.
\newblock In \emph{International Conference on Learning Representations
  (ICLR)}, 2021{\natexlab{b}}.

\bibitem[Zhang et~al.(2008)Zhang, Tong, Wang, and Li]{zhang2008mstexture}
Jing Zhang, Longzheng Tong, Lei Wang, and Ning Li.
\newblock Texture analysis of multiple sclerosis: A comparative study.
\newblock \emph{Magnetic Resonance Imaging}, 26\penalty0 (8):\penalty0
  1160--1166, 2008.

\bibitem[Zhang et~al.(2020)Zhang, Wang, Yang, Sanford, Harmon, Turkbey, Wood,
  Roth, Myronenko, Xu, and Xu]{zhang2020bigaug}
Ling Zhang, Xiaosong Wang, Dong Yang, Thomas Sanford, Stephanie Harmon, Baris
  Turkbey, Bradford~J. Wood, Holger Roth, Andriy Myronenko, Daguang Xu, and
  Ziyue Xu.
\newblock Generalizing deep learning for medical image segmentation to unseen
  domains via deep stacked transformation.
\newblock \emph{IEEE Transactions on Medical Imaging}, 39\penalty0
  (7):\penalty0 2531--2540, 2020.

\bibitem[Zhang and Mazurowski(2024)]{zhang2024rarelyshape}
Yixin Zhang and Maciej~A. Mazurowski.
\newblock Convolutional neural networks rarely learn shape for semantic
  segmentation.
\newblock \emph{Pattern Recognition}, 146:\penalty0 110018, 2024.

\bibitem[Zhang et~al.(2025)Zhang, Keles, Durak, Taktak, Susladkar, Gorade, Jha,
  Ormeci, Medetalibeyoglu, Yao, et~al.]{zhang2025pansegdata}
Zheyuan Zhang, Elif Keles, Gorkem Durak, Yavuz Taktak, Onkar Susladkar, Vandan
  Gorade, Debesh Jha, Asli~C. Ormeci, Alpay Medetalibeyoglu, Lanhong Yao,
  et~al.
\newblock Large-scale multi-center {CT} and {MRI} segmentation of pancreas with
  deep learning.
\newblock \emph{Medical Image Analysis}, 99:\penalty0 103382, 2025.

\bibitem[Zhou et~al.(2021)Zhou, Yang, Qiao, and Xiang]{zhou2021mixstyle}
Kaiyang Zhou, Yongxin Yang, Yu Qiao, and Tao Xiang.
\newblock Domain generalization with {MixStyle}.
\newblock In \emph{International Conference on Learning Representations
  (ICLR)}, 2021.

\bibitem[Zhou et~al.(2022)Zhou, Qi, Yang, Ni, and Shi]{zhou2022dualnorm}
Ziqi Zhou, Lei Qi, Xin Yang, Dong Ni, and Yinghuan Shi.
\newblock Generalizable cross-modality medical image segmentation via style
  augmentation and dual normalization.
\newblock In \emph{Proceedings of the IEEE/CVF Conference on Computer Vision
  and Pattern Recognition (CVPR)}, pages 20856--20865, 2022.

\end{thebibliography}
}

\clearpage
\maketitlesupplementary

This supplement covers the datasets
and test protocol (\cref{sec:suppl-data}), the training and competitor
configurations (\cref{sec:suppl-config}), the statistical tests
(\cref{sec:suppl-stats}), the benchmark of \cref{tab:meta} in and out of
domain (\cref{sec:suppl-persetting}) and qualitative examples
(\cref{sec:suppl-qualitative}). It then gives the texture ablation of
\cref{subsec:e-texture} with its controls and every step of the ablation
(\cref{sec:suppl-ladder}), the texture fidelity per task
(\cref{sec:suppl-ngf}), SynthSeg-EM at Palette's synthesis rate
(\cref{sec:suppl-sem50}) and the training cost (\cref{sec:suppl-latency}).

\section{Datasets and evaluation protocol}
\label{sec:suppl-data}

We evaluate on held-out test cases only. Each model is trained on one domain
of its task and evaluated on all test domains of that task, including the
training domain. Training and validation subjects never appear in any reported
number. All data are retrospective and de-identified, and are used under their
licenses or data use agreements.

\begin{table*}[t]
\centering
\footnotesize
\setlength{\tabcolsep}{4pt}
\newcolumntype{P}[1]{>{\raggedright\arraybackslash}p{#1}}
\begin{tabular}{@{}lP{1.8cm}P{3.5cm}P{3.6cm}rll@{}}
\toprule
Task & Target & Dataset (role) & Domains & Train & Test cases & License \\
\midrule
\multicolumn{7}{@{}l}{\emph{Appearance-defined}} \\
Glioma   & tumor, 4 regions & BraTS2024-GLI~\cite{deverdier2024brats2024} (train) & T1w, T1-CE, T2w, FLAIR & 630 & 70 & CC BY 4.0 \\
MS       & MS lesions & Open-MS~\cite{lesjak2018openms} (train) & FLAIR, T1w, \emph{T2w} & 22 & 8 & CC BY \\
Breast   & tumor & I-SPY2~\cite{li2022ispy2} (train) & T1-CE, T2w & 476 & 84 patients$^a$ & CC BY 4.0 \\
         & & Duke~\cite{saha2018duke,garrucho2025mamamia} (external) & T1-CE, pre-contrast & -- & 291 & CC BY-NC 4.0 \\
         & & I-SPY1~\cite{hylton2012ispy1,garrucho2025mamamia} (external) & T1-CE, pre-contrast & -- & 167$^b$ & CC BY 3.0 \\
         & & ACRIN-6698~\cite{partridge2018acrin6698} (external) & DWI & -- & 371 & CC BY 4.0 \\
HCC      & liver cancer & ATLAS~\cite{quinton2023atlas} (train) & T1-CE & 48 & 12 & CC BY-NC-SA 4.0 \\
         & & LLD-MMRI~\cite{lou2025sdrformer} (external) & T1 phases, T2w, DWI, Dixon in-/out-phase & -- & 157 per domain & DUA$^c$ \\
         & & LiverHccSeg~\cite{gross2023liverhccseg} (external) & T1 phases & -- & 14 per phase & CC BY 4.0 \\
\midrule
\multicolumn{7}{@{}l}{\emph{Interface-bounded}} \\
Abdomen  & liver, kidneys, spleen & CHAOS~\cite{kavur2021chaos} (train) & T1in, T2spir, \emph{T1out}, \emph{CT} & 16 & 4 MR, 20 CT & CC BY-NC-SA 4.0 \\
         & & AMOS~\cite{ji2022amos} (external) & CT, T2w & -- & 100 CT, 20 T2w & CC BY-SA 4.0 \\
         & & SLIVER07~\cite{heimann2009comparison} (external) & CT & -- & 20 & challenge rules \\
Brain    & 31 brain regions & ON-Harmony~\cite{warrington2025onharmony} (train) & T1w, FLAIR, DWI, \emph{BOLD}, \emph{EPI}, \emph{SWI} & 84$^d$ & 8 sessions & CC0 \\
Mandible & mandible & ToothFairy2~\cite{bolelli2025toothfairy2} (train) & CBCT & 408 & 71 & CC BY-SA 4.0 \\
         & & HaN-Seg~\cite{podobnik2023hanseg} (external) & CT, T1w & -- & 42 CT, 41 T1w & CC BY-NC-ND 4.0 \\
         & & PDDCA~\cite{raudaschl2017pddca} (external) & CT & -- & 40 & NIH controlled access \\
Spine    & vertebrae, discs, canal & SG~\cite{molinier2026auglab} (train) & CT, Dixon in-phase, \emph{Dixon fat}, \emph{water} & n/a$^e$ & 27--29 per domain & non-public \\
         & & SPIDER~\cite{vandergraaf2024spider} (external) & T1w, T2w & -- & 171 T1w, 219 T2w & CC BY 4.0 \\
Pelvis   & 11 bones, muscles & TotalSegmentator CT~\cite{wasserthal2023totalseg} (train) & CT & 170 & 30 & CC BY 4.0 \\
         & & TotalSegmentator MRI~\cite{dantonoli2025totalsegmri} (train) & MRI (mixed sequences) & 156$^f$ & 27 & CC BY-NC-SA 2.0 \\
Pancreas & whole gland & PanSegData~\cite{zhang2025pansegdata} (train) & T1-CE, T2w & 170 & 42 & CC BY-NC 4.0 \\
         & & TotalSegmentator MRI v2~\cite{dantonoli2025totalsegmri,totalsegmri2025zenodo} (external) & T1 GRE, T2-like & -- & 97 T1 GRE, 12 T2-like & CC BY-NC-SA 2.0 \\
         & & MSD Task07~\cite{simpson2019msd,antonelli2022decathlon} (external) & CT & -- & 280 & CC BY-SA 4.0 \\
\bottomrule
\end{tabular}
\caption{All datasets, by task (summary in \cref{tab:tasks} of the main paper). Target: the segmented structures.
Domains: the domains on which the dataset is tested. The training cohort trains one model per non-italic domain,
and italic domains are test-only, as are external cohorts. Train: subjects in the three train/validation folds
(identical across folds and methods). Test cases are given per domain where they differ, and a case imaged in
several domains counts once. All tasks but Spine have the texture
ablation. T1-CE: contrast-enhanced T1; T1in/T1out: in-/opposed-phase T1; T2spir: fat-suppressed T2; DWI:
diffusion-weighted; BOLD, EPI: functional and echo-planar MRI; SWI: susceptibility-weighted MRI (first-echo magnitude); GRE: gradient echo; CBCT: dental cone-beam CT.
$^a$One patient can yield two T2w images (both field-of-view variants), tested as one patient. $^b$After excluding
three bilateral cancers and one implant by a rule fixed before prediction. $^c$Data-use agreement that forbids
redistribution, so no LLD-MMRI image appears in our figures. $^d$$76$ for the FLAIR-trained models; the eight test
sessions are four subjects, each scanned at two sites. $^e$SG has $144$ subjects in total. $^f$Of $183$ kept MRI
cases; Pelvis CT and MRI are different patients. License: as stated by each source.}
\label{tab:datasets}
\end{table*}

\paragraph{Notes per task.}
\emph{Glioma}: four post-treatment regions, non-enhancing tumor core (NETC:
necrosis, cysts), surrounding non-enhancing FLAIR hyperintensity (SNFH, the
edema), enhancing tumor (ET) and resection cavity (RC).
\emph{Breast}: all cohorts are malignant-only. I-SPY2's reference is the
trial's functional tumor volume, Duke and I-SPY1 share MAMA-MIA's expert
primary-lesion protocol, and ACRIN-6698's reference (no patient in common with
our I-SPY2 subjects) is its whole-tumor DWI region.
\emph{HCC}: only the tumor is scored. ATLAS's T1-CE mixes contrast phases, so
all external T1 phases, pre-contrast included, are in-domain. Dixon images are
held out, with T2w and DWI. LLD-MMRI's masks come from a human-in-the-loop
MedSAM2 pipeline~\cite{ma2025medsam2}.
\emph{Abdomen}: in the pooled CT group, the liver comes from CHAOS, AMOS and
SLIVER07 and the spleen and kidneys from AMOS (CHAOS CT labels the liver only).
\emph{Brain}: the references are silver-standard FreeSurfer
segmentations~\cite{fischl2012freesurfer,fischl2002wholebrain} of each session's
T1w, grouped into 31 regions and registered with ANTs~\cite{avants2008ants} to
the session's other domains. The release names its T2-FLAIR images \texttt{\_T2w}.
\emph{Mandible}: scored on the mandible alone (teeth excluded, as in the external
references). ToothFairy2's volumes are stored superior-inferior inverted, which
the header does not show, so we flip the external volumes into its
convention before inference. Without this flip, SRCSM (no flip augmentation)
is penalized most. With it, SRCSM leads this task.
\emph{Spine}: vertebrae, discs and canal. SG is a multi-vendor cohort of five
vendors~\cite{molinier2026auglab}.
\emph{Pelvis}: eleven bones and muscles. The MRI release mixes sequences, so
its column is a heterogeneous test. CT is subsampled to $200$ cases.
\emph{Pancreas}: the cohort was referred for cystic lesions or suspected cancer,
the gland mask includes them, and inter-observer agreement is
$\kappa=0.62$--$0.64$. One center ($150$ subjects) is excluded because its masks
do not overlie the pancreas after a fix of its rotated T1-CE arrays, as are $43$
single-domain subjects. TotalSegmentator MRI's masks are model-assisted and
radiologist-reviewed, its T2-like scans are pooled with T2w and its T1 GRE
scans are held out for both training domains. MSD's reference is the union of its pancreas and tumor
labels (one case larger than any training mask excluded before prediction).

\paragraph{Field-of-view matching.} A model tested on a field of view it never
saw in training can fail for reasons that have nothing to do with the
domain. Where an external cohort images more of the body than the training
cohort, we therefore crop its volumes before prediction, so that the shift
left between training and test is, as far as possible, the domain
alone. Abdomen (AMOS, SLIVER07): the axial slab CHAOS covers, placed
with the median CHAOS margins around the kidneys (AMOS) or the liver
(SLIVER07). Mandible (HaN-Seg, PDDCA): a $144\times128\times80$\,mm box centered
on the mandible, close to the 90th percentile of ToothFairy2's training
extent, enlarged (at most to $154\times154\times89$\,mm) only when needed to
contain the whole mandible. Breast (Duke, ACRIN-6698): the lesion-side
half of bilateral volumes, then, for full-thorax acquisitions, an
anterior-posterior window from $27$\,mm in front of the skin to $147$\,mm
behind it, the measured geometry of I-SPY2's unilateral acquisitions, extended
if needed to contain the lesion; I-SPY1 is natively unilateral and is not
cropped. Pancreas (TotalSegmentator MRI, MSD): per case, each axis longer
than the $95$th percentile of PanSegData's training extent is cut to a window
of its $90$th-percentile length, placed so that the pancreas centroid sits at
the median relative position of the training scans and widened to contain the
whole mask plus $10$\,mm. No mask is clipped. The network sees, and is scored
on, only the cropped volume, and the crops are identical for all methods. Each
crop is placed using the reference mask (organ, mandible or lesion position),
which a deployed model would not have. Comparisons between methods are unaffected, but absolute external
Dice may be optimistic.
 
\section{Training configuration}
\label{sec:suppl-config}

All methods share one nnU-Net~\cite{isensee2021nnunet} configuration. Only
the input augmentation differs, and nothing is tuned per task.

\paragraph{Palette design and synthesis rate.} Palette's transform
and hyper-parameters were developed on the T1w and T2w scans of BraTS
2017~\cite{menze2015brats,bakas2017brats}, a dataset outside the benchmark,
from segmentation results on these scans.
Its synthesis rate, the share of training iterations on which the transform
replaces the image, was then chosen among $25\%$, $50\%$ and $90\%$ on Abdomen T1in
with Palette+AugLab, on the CHAOS test set. The all-domain Dice was $87.2$, $87.4$ and
$87.0$, and neither $25\%$ nor $90\%$ differed significantly from $50\%$
(Holm-corrected paired tests). We kept $50\%$, and these models are the
benchmark's Abdomen T1in Palette+AugLab models. All values were then frozen for
all tasks, and Palette alone uses the same rate.

\paragraph{Training schedule.} We train the 3D full-resolution nnU-Net with
SGD (Nesterov momentum $0.99$), an initial learning rate of $10^{-2}$ with the
nnU-Net \texttt{polyLR} decay, $250$ mini-batches per epoch, a combined Dice and
cross-entropy loss and deep supervision. Patch size, spacing and batch size
are whatever the nnU-Net planner selects for each dataset, identical for all
methods. The epoch budget is fixed per task and shared by all methods on it:
$2500$ (Glioma), $2000$ (Brain, MS, HCC, Pancreas), $1000$ (Mandible, Breast)
and $200$ (Abdomen, Pelvis). Spine's training followed its own schedule.
Each method is trained as three models on three train/validation folds, all
scored on the same held-out test set. The folds are the same across methods.

\paragraph{Palette hyper-parameters.} We chose them once (above) and then
froze them for all tasks. The $k$-means class count is drawn per sample from
$\{2,\dots,6\}$, and $k$-means is skipped in favor of a single global remap
with probability $0.10$. Each intensity class is sub-parcellated by Voronoi
with probability $0.60$ into $s$ sub-regions, with $s$ drawn from
$\{2,\dots,10\}$, and is otherwise left as one region. The signed affine
coefficient $\alpha \in \pm U(0.5, 2.0)$ is applied per sub-region as in
\cref{eq:affine}, always, to whatever partition results from the
$k$-means/Voronoi steps. The label remap, which makes a task label its own region (Step A (ii)) and
remaps that region a second time in Step B, is applied independently per label
with probability $0.5$, and skipped for any label with under $4$ foreground
voxels in that sample. A Gaussian blur $\sigma$ is drawn independently from
$\{0,0,0,0.3,0.5,0.8\}$ at two points, between the region remap and the label
remap and after the label remap, so it is applied half the time at each point.
Finally, a z-score over the foreground normalizes the image, with background
voxels set to zero. The transform is applied on the GPU, on the fly, to a
fixed $50\%$ of training iterations. The other half of the iterations use the
untransformed real image.

\paragraph{Validation-time configuration.} All reported models, including all
competitors and the models of the texture ablation, select their best checkpoint on unaugmented
validation images.

\paragraph{Competitor configurations.} Both SynthSeg variants use a GPU implementation of the SynthSeg generator,
with uniform intensity priors and with the generator's own spatial and flip steps disabled (their spatial
augmentation is the one listed in \cref{tab:suppl-aug-probs}). They receive each
task's training label map. SynthSeg-EM additionally subdivides it on the fly
by expectation-maximization clustering of the image ($2$ sub-regions per
foreground label, $3$--$10$ for the background, $20$ iterations), where the
original work precomputes these maps~\cite[Sec.~5.4]{billot2023synthseg}. Each
sub-region then receives a randomly sampled intensity, as in SynthSeg. Both
SynthSeg variants and SRCSM synthesize on every training iteration because
their original papers train that way, and we keep that setting. Palette
synthesizes on $50\%$ of iterations (\cref{tab:suppl-aug-probs} lists the
probability of each augmentation). We run SRCSM as published, including its
test-time source matching, in which each test image is histogram-matched to the
average intensity histogram of the training images (re-implemented from the
authors' code). We make two adjustments for our data. MR intensities are first
clipped at $0$, because resampling leaves small negative values that would
otherwise map the background to a tissue intensity. The CT window is
$[-1024, 3071]$ instead of $[-1023, 1024]$, because CBCT and bone exceed
$1024$. Held-out cases are never part of the source histogram. All methods are
predicted with the same nnU-Net predictor, without test-time augmentation. SRCSM and AugLab otherwise use their published default
configurations. No competing method was re-tuned in our favor, and all use
the same folds, schedule and epoch budget as above.

\begin{table*}[t]
\centering
\footnotesize
\setlength{\tabcolsep}{3.6pt}
\begin{tabular}{llccccccc}
\toprule
 & & \multicolumn{2}{c}{Texture discarded} & \multicolumn{5}{c}{Real texture kept} \\
\cmidrule(lr){3-4}\cmidrule(lr){5-9}
 & Transform & SynthSeg-noEM & SynthSeg-EM & Plain nnU-Net & SRCSM & AugLab & Palette & Palette+AugLab \\
\midrule
Synthesis & SynthSeg generator & 1.0 & 1.0 & -- & -- & -- & -- & -- \\
 & semantic random convolution & -- & -- & -- & 1.0 & -- & -- & -- \\
 & Palette transform & -- & -- & -- & -- & -- & 0.5 & 0.5 \\
\midrule
Intensity & Gaussian noise & 0.1 & 0.1 & 0.1 & -- & 0.1 & -- & 0.1 \\
 & Gaussian blur & 0.2 & 0.2 & 0.2 & -- & 0.2 & -- & 0.2 \\
 & brightness & 0.15 & 0.15 & 0.15 & -- & 0.15 & -- & 0.15 \\
 & contrast & 0.15 & 0.15 & 0.15 & -- & 0.15 & -- & 0.15 \\
 & gamma / inverted gamma & 0.3 / 0.1 & 0.3 / 0.1 & 0.3 / 0.1 & -- & 0.3 / 0.1 & -- & 0.3 / 0.1 \\
 & simulated low resolution & 0.25 & 0.25 & 0.25 & -- & 0.25 & -- & 0.25 \\
 & bias field & 0.15 & 0.15 & -- & -- & 0.15 & -- & 0.15 \\
 & intensity function, $5\times$ & 0.1 & 0.1 & -- & -- & 0.1 & -- & 0.1 \\
 & Scharr / unsharp mask & -- & -- & -- & -- & 0.25 / 0.25 & -- & 0.25 / 0.25 \\
 & random convolution & -- & -- & -- & -- & 0.2 & -- & 0.2 \\
 & label-wise intensity redistribution & -- & -- & -- & -- & 0.4 & -- & 0.4 \\
 & intensity inversion & -- & -- & -- & -- & 0.25 & -- & 0.25 \\
 & histogram equalization & -- & -- & -- & -- & 0.25 & -- & 0.25 \\
\midrule
Spatial & rotation / scaling & 0.2 / 0.2 & 0.2 / 0.2 & 0.2 / 0.2 & -- & 0.2 / 0.2 & 0.2 / 0.2 & 0.2 / 0.2 \\
 & affine + elastic deformation & -- & -- & -- & 1.0 & -- & -- & -- \\
 & flip & 0.5 & 0.5 & 0.5$^a$ & -- & 0.5 & 0.5 & 0.5 \\
\bottomrule
\end{tabular}
\caption{Per-iteration probability of each augmentation, per method (--: not
applied). The synthesis rows are each method's own contrast step. The SynthSeg
variants and SRCSM synthesize on every iteration, as in their original papers,
and Palette and Palette+AugLab on half of them. Palette, the texture fill of the
texture ablation, has no intensity augmentation besides the Palette transform. The remaining rows are each method's generic
augmentation pipeline: nnU-Net's defaults for Plain nnU-Net, AugLab's for AugLab and Palette+AugLab, the training
augmentation of the SynthSeg variants, and SRCSM's own spatial recipe. Intensity function, $5\times$: five fixed
monotone functions, each applied with the probability shown. $^a$nnU-Net mirroring, each
axis independently.}
\label{tab:suppl-aug-probs}
\end{table*}
 \paragraph{Training images of \cref{fig:method-examples}.} Each row shows one
training scan drawn with a fixed seed, an MS FLAIR scan (Open-MS), an
abdominal T1in scan (CHAOS) and a brain T1w scan (ON-Harmony), on the axial slice with the largest labeled area.
Each method's training augmentation is applied to the whole scan, twice, with
fixed seeds. All intensity and contrast transforms, including blur and
simulated low resolution, run as in training, except that Palette's synthesis,
applied with probability $0.5$ in training, is applied in every draw. Spatial
augmentations are disabled so that all panels show the same slice, and Plain
nnU-Net is not shown. Each panel is normalized to its own 1st--99th percentile
range and shown in radiological convention.
\begin{figure*}[t]
  \centering
  \includegraphics[width=\textwidth]{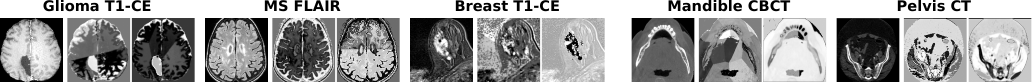}
  \caption{Palette Augmentation on one training scan of five tasks: the source
  slice, then two random draws. Left: appearance-defined targets; right: interface-bounded ones (MRI, CBCT,
  CT). Palette gives each region of an unsupervised partition of the image a random new contrast computed from its
  real intensities, so the texture inside each region survives.}
  \label{fig:suppl-pa-examples}
\end{figure*}
 
\section{Statistical testing}
\label{sec:suppl-stats}

\paragraph{Units.} Within a task, the unit of each test is the
\emph{patient}. All values of one patient (labels, folds, held-out domains,
training domains, both I-SPY2 field-of-view variants) move together, so folds,
images and domains are never separate units. For Brain, the unit is the
session, because its four subjects could never reach significance. Two
sessions of one subject are not fully independent, so Brain's $p$-values are,
if anything, optimistic. Across tasks, the unit is the training domain (one
task trained on one domain) for the counts of \cref{tab:suppl-settings-won}, and the
task for the permutation test of the target-type grouping (\cref{subsec:e-ablation}). We never pool the patients of several tasks into
one test, because that would weight tasks by cohort size. The tests treat the
three trained models of a training domain as fixed. They account for the
sampling of test patients but not for training variability, whose spread over
folds is given in \cref{tab:suppl-ind-ood-dice,tab:suppl-ind-ood-dice-task}.

\paragraph{Estimand.} Each table reports the mean over test domain groups,
with equal weight per group (and per training domain, then per task). We do
not weight by case, because a domain's case count reflects how large a public
cohort happens to be rather than how much it says about generalization. For
example, Abdomen's CT group has $140$ cases and its three CHAOS MR domains $4$
patients each. Cohorts that share a
domain are pooled into one \emph{domain group} before averaging (Abdomen CT:
CHAOS, AMOS and SLIVER07; Mandible CT: HaN-Seg and PDDCA; Breast T1-CE and
pre-contrast: I-SPY2, Duke, I-SPY1; HCC's T1 phases; Pancreas T2w: PanSegData
and TotalSegmentator MRI). Within a group, each fold contributes an equal
share of its defined values.

\paragraph{Test.} We test the printed difference itself with a paired
sign-flip test on patients. Under the null hypothesis that two methods (or two
models of the texture ablation) are exchangeable on a patient, the weighted contribution of that
patient to the difference is equally likely to carry either
sign~\cite{ernst2004permutation}. A pooled Wilcoxon signed-rank test would
instead test a case-weighted difference and so reintroduce the imbalance
above. Method comparisons (\cref{tab:meta,tab:suppl-ood-tests}) are one-sided
and Holm-corrected~\cite{holm1979} across competitors. We enumerate all
$2^{M}$ sign patterns of the $M{=}20$ patients with the largest contributions and treat the
rest as a Gaussian term with its exact null variance, so the test is exact up
to twenty patients. Texture-ablation steps
(\cref{tab:texture,tab:texture-steps,tab:ladder-full})
use the \emph{domain-stratified} version, with the held-out domain groups as
strata. This version is two-sided, exact up to $20$ patients and otherwise
estimated from $10^5$ random flips. Its $p$-values are within-task and not
corrected across tasks, because the cross-task claim is tested once, by the permutation test of the target-type
grouping (\cref{subsec:e-ablation}). With eight units (MS, Brain), no
one-sided $p$ can fall below $1/256$.

\paragraph{Across training domains.} \Cref{tab:suppl-settings-won} counts the
training domains in which Palette or Palette+AugLab has a higher Dice than each competitor, with a
one-sided exact sign test, Holm-corrected across the five competitors. Training
domains of one task share test patients, so they are not fully independent.
The within-task tests complement this count.

\begin{table}[t]
\centering
\footnotesize
\setlength{\tabcolsep}{3pt}
\begin{tabular}{@{}lcc@{}}
\toprule
Method & \makecell{Palette\\higher} & \makecell{Palette+AugLab\\higher} \\
\midrule
\multicolumn{3}{@{}l}{\emph{Competitors}} \\
\quad SynthSeg-noEM & 21/21 ($2\!\times\!10^{-6}$) & 21/21 ($2\!\times\!10^{-6}$) \\
\quad SynthSeg-EM   & 17/21 ($0.007$) & 20/21 ($3\!\times\!10^{-5}$) \\
\quad Plain nnU-Net & 21/21 ($2\!\times\!10^{-6}$) & 21/21 ($2\!\times\!10^{-6}$) \\
\quad SRCSM         & 18/21 ($0.002$) & 18/21 ($7\!\times\!10^{-4}$) \\
\quad AugLab        & 15/21 ($0.04$) & 19/21 ($2\!\times\!10^{-4}$) \\
\midrule
\multicolumn{3}{@{}l}{\emph{Ours}} \\
\quad\textbf{Palette} & --- & 8/21 ($0.38^\S$) \\
\quad\textbf{Palette+AugLab} & 13/21 ($0.38^\S$) & --- \\
\bottomrule
\end{tabular}
\caption{Comparison across tasks, on the all-domain Dice of \cref{tab:meta}. Each cell counts the training
domains in which Palette or Palette+AugLab has a higher Dice than the row's method (---: self-comparison). In
brackets: one-sided exact sign test over training domains, Holm-corrected over the five competitors
($^\S$: Palette vs.\ Palette+AugLab, one two-sided test read from each side).}
\label{tab:suppl-settings-won}
\end{table}

\section{Benchmark results}
\label{sec:suppl-persetting}

\Cref{tab:meta} in the main paper reports Dice per task, over all test domains
of the task. \Cref{tab:suppl-ind-ood-dice-task} splits each task into in-domain and
out-of-domain Dice, \cref{tab:suppl-ind-ood-dice} does so per training domain,
and \cref{tab:suppl-ood-tests} repeats the within-task tests of \cref{tab:meta}
in and out of domain.

\paragraph{In and out of domain.} In domain, Plain nnU-Net has the best Dice on
six of the ten tasks (Glioma, MS, Breast, HCC, Mandible, Spine), Palette on
three, SRCSM on one and Palette+AugLab on none. Out of domain, among the six
methods of the main comparison, Palette+AugLab is best on eight of the ten
tasks. SRCSM leads on Mandible and SynthSeg-EM on Pancreas. With Palette
included, Palette+AugLab is best on five tasks, and Palette leads on MS,
Abdomen, Brain and Pancreas. Where a margin is not significant within one
training domain, that domain cannot separate the methods (MS and Brain have
eight test units). Our claims rest on the within-task tests, which pool the
training domains of a task.

\begin{table*}[p]
\centering
\footnotesize
\setlength{\tabcolsep}{3pt}
\renewcommand{\arraystretch}{0.88}
\begin{tabular}{@{}ll>{\raggedright\arraybackslash\scriptsize}p{3.6cm}*{7}{c}@{}}
\toprule
 & & & \multicolumn{2}{c}{Synthesized from labels} & \multicolumn{5}{c}{Start from the real image} \\
\cmidrule(lr){4-5}\cmidrule(lr){6-10}
Training domain & & Test domains & \makecell{SynthSeg\\-noEM} & \makecell{SynthSeg\\-EM} & \makecell{Plain\\nnU-Net} & SRCSM & AugLab & \textbf{Palette} & \textbf{Palette+AugLab} \\
\midrule
\multicolumn{10}{@{}l}{\emph{Appearance-defined}} \\
Glioma T1w & IND & T1w & 5.1\,{\scriptsize$\pm$1.1} & 42.9\,{\scriptsize$\pm$0.2} & \textbf{53.5}\,{\scriptsize$\pm$0.7} & 48.2\,{\scriptsize$\pm$0.9} & 49.8\,{\scriptsize$\pm$1.0} & \underline{51.9}\,{\scriptsize$\pm$1.8} & 48.2\,{\scriptsize$\pm$1.2} \\
\rowcolor{gray!12} & OOD & T1-CE, FLAIR, T2w & 9.9\,{\scriptsize$\pm$0.6} & 43.2\,{\scriptsize$\pm$0.3} & 15.9\,{\scriptsize$\pm$0.7} & 40.8\,{\scriptsize$\pm$0.9} & \underline{45.1}\,{\scriptsize$\pm$0.8} & 44.8\,{\scriptsize$\pm$2.6} & \textbf{45.8}\,{\scriptsize$\pm$1.5} \\
Glioma T1-CE & IND & T1-CE & 10.0\,{\scriptsize$\pm$2.6} & 46.2\,{\scriptsize$\pm$0.5} & \textbf{67.3}\,{\scriptsize$\pm$0.5} & 58.4\,{\scriptsize$\pm$1.0} & 62.3\,{\scriptsize$\pm$0.6} & \underline{65.8}\,{\scriptsize$\pm$0.7} & 58.5\,{\scriptsize$\pm$1.0} \\
\rowcolor{gray!12} & OOD & T1w, FLAIR, T2w & 9.4\,{\scriptsize$\pm$1.0} & 41.8\,{\scriptsize$\pm$0.5} & 15.3\,{\scriptsize$\pm$0.3} & 34.1\,{\scriptsize$\pm$0.4} & 41.4\,{\scriptsize$\pm$0.6} & \underline{42.1}\,{\scriptsize$\pm$0.9} & \textbf{43.3}\,{\scriptsize$\pm$1.8} \\
Glioma T2w & IND & T2w & 8.5\,{\scriptsize$\pm$0.7} & 43.0\,{\scriptsize$\pm$0.3} & \textbf{54.0}\,{\scriptsize$\pm$1.2} & 50.3\,{\scriptsize$\pm$0.9} & 52.1\,{\scriptsize$\pm$0.9} & \underline{53.2}\,{\scriptsize$\pm$0.5} & 50.9\,{\scriptsize$\pm$0.7} \\
\rowcolor{gray!12} & OOD & T1-CE, T1w, FLAIR & 8.3\,{\scriptsize$\pm$0.3} & 44.5\,{\scriptsize$\pm$0.3} & 6.1\,{\scriptsize$\pm$1.0} & 23.3\,{\scriptsize$\pm$0.4} & \underline{45.5}\,{\scriptsize$\pm$0.9} & 41.2\,{\scriptsize$\pm$0.5} & \textbf{46.1}\,{\scriptsize$\pm$0.8} \\
Glioma FLAIR & IND & FLAIR & 14.7\,{\scriptsize$\pm$0.8} & 44.8\,{\scriptsize$\pm$0.7} & \textbf{55.3}\,{\scriptsize$\pm$0.5} & 49.9\,{\scriptsize$\pm$0.4} & 53.2\,{\scriptsize$\pm$1.0} & \underline{54.8}\,{\scriptsize$\pm$0.2} & 52.1\,{\scriptsize$\pm$0.8} \\
\rowcolor{gray!12} & OOD & T1-CE, T1w, T2w & 6.7\,{\scriptsize$\pm$0.3} & \textbf{41.5}\,{\scriptsize$\pm$0.4} & 10.7\,{\scriptsize$\pm$0.8} & 29.6\,{\scriptsize$\pm$0.2} & 34.7\,{\scriptsize$\pm$1.0} & 29.8\,{\scriptsize$\pm$0.4} & \underline{39.9}\,{\scriptsize$\pm$0.9} \\
\addlinespace[2pt]
MS FLAIR & IND & FLAIR & 10.4\,{\scriptsize$\pm$1.8} & 40.7\,{\scriptsize$\pm$0.5} & \textbf{70.8}\,{\scriptsize$\pm$0.5} & 44.9\,{\scriptsize$\pm$3.1} & 63.3\,{\scriptsize$\pm$2.1} & \underline{66.5}\,{\scriptsize$\pm$1.5} & 57.3\,{\scriptsize$\pm$3.2} \\
\rowcolor{gray!12} & OOD & T1w, T2w & 1.7\,{\scriptsize$\pm$1.4} & \underline{28.8}\,{\scriptsize$\pm$0.4} & 2.4\,{\scriptsize$\pm$0.2} & 19.4\,{\scriptsize$\pm$2.9} & 17.6\,{\scriptsize$\pm$2.4} & 27.3\,{\scriptsize$\pm$5.2} & \textbf{30.6}\,{\scriptsize$\pm$1.8} \\
MS T1w & IND & T1w & 2.9\,{\scriptsize$\pm$0.8} & 33.1\,{\scriptsize$\pm$1.5} & \textbf{48.0}\,{\scriptsize$\pm$0.5} & 41.3\,{\scriptsize$\pm$1.5} & 39.6\,{\scriptsize$\pm$1.4} & \underline{45.2}\,{\scriptsize$\pm$1.1} & 39.2\,{\scriptsize$\pm$1.0} \\
\rowcolor{gray!12} & OOD & FLAIR, T2w & 4.6\,{\scriptsize$\pm$1.7} & 36.1\,{\scriptsize$\pm$1.4} & 1.1\,{\scriptsize$\pm$0.2} & 20.1\,{\scriptsize$\pm$2.2} & 33.9\,{\scriptsize$\pm$1.5} & \textbf{40.0}\,{\scriptsize$\pm$0.7} & \underline{36.4}\,{\scriptsize$\pm$0.2} \\
\addlinespace[2pt]
Breast T1-CE & IND & T1-CE (I-SPY2, Duke, I-SPY1) & 24.7\,{\scriptsize$\pm$1.0} & 57.6\,{\scriptsize$\pm$0.3} & \textbf{65.2}\,{\scriptsize$\pm$0.3} & 27.7\,{\scriptsize$\pm$1.9} & 64.7\,{\scriptsize$\pm$1.3} & \underline{64.9}\,{\scriptsize$\pm$0.6} & 63.6\,{\scriptsize$\pm$0.2} \\
\rowcolor{gray!12} & OOD & T2w; Duke, I-SPY1: pre-contrast; ACRIN-6698: DWI & 13.9\,{\scriptsize$\pm$0.5} & \underline{34.6}\,{\scriptsize$\pm$0.6} & 23.7\,{\scriptsize$\pm$0.3} & 13.3\,{\scriptsize$\pm$1.3} & 33.2\,{\scriptsize$\pm$0.3} & 29.6\,{\scriptsize$\pm$0.3} & \textbf{34.7}\,{\scriptsize$\pm$0.5} \\
Breast T2w & IND & T2w & 12.8\,{\scriptsize$\pm$0.8} & 28.8\,{\scriptsize$\pm$0.7} & \textbf{43.2}\,{\scriptsize$\pm$0.4} & 12.3\,{\scriptsize$\pm$1.8} & 37.9\,{\scriptsize$\pm$1.3} & \underline{42.4}\,{\scriptsize$\pm$0.5} & 36.2\,{\scriptsize$\pm$1.0} \\
\rowcolor{gray!12} & OOD & T1-CE (I-SPY2, Duke, I-SPY1); Duke, I-SPY1: pre-contrast; ACRIN-6698: DWI & 17.7\,{\scriptsize$\pm$1.3} & \textbf{42.3}\,{\scriptsize$\pm$0.6} & 33.5\,{\scriptsize$\pm$1.6} & 12.6\,{\scriptsize$\pm$2.7} & 39.4\,{\scriptsize$\pm$1.1} & \underline{41.9}\,{\scriptsize$\pm$0.8} & \underline{41.9}\,{\scriptsize$\pm$0.9} \\
\addlinespace[2pt]
HCC T1-CE & IND & T1, all phases (ATLAS, LiverHccSeg, LLD-MMRI) & 12.8\,{\scriptsize$\pm$0.6} & 35.9\,{\scriptsize$\pm$1.4} & \textbf{48.9}\,{\scriptsize$\pm$1.9} & 34.4\,{\scriptsize$\pm$2.0} & 43.7\,{\scriptsize$\pm$0.9} & \underline{47.9}\,{\scriptsize$\pm$1.7} & 42.1\,{\scriptsize$\pm$2.4} \\
\rowcolor{gray!12} & OOD & LLD-MMRI: Dixon in-phase, Dixon out-phase, T2w, DWI & 11.4\,{\scriptsize$\pm$1.4} & \underline{34.7}\,{\scriptsize$\pm$1.7} & 22.3\,{\scriptsize$\pm$2.1} & 20.7\,{\scriptsize$\pm$0.1} & 30.4\,{\scriptsize$\pm$3.8} & 33.4\,{\scriptsize$\pm$5.0} & \textbf{35.7}\,{\scriptsize$\pm$0.7} \\
\midrule
\multicolumn{10}{@{}l}{\emph{Interface-bounded}} \\
Abdomen T1in & IND & T1in & 53.1\,{\scriptsize$\pm$1.0} & 83.6\,{\scriptsize$\pm$1.0} & 80.0\,{\scriptsize$\pm$3.0} & \textbf{88.9}\,{\scriptsize$\pm$0.5} & 86.0\,{\scriptsize$\pm$1.3} & \underline{87.1}\,{\scriptsize$\pm$1.1} & 86.3\,{\scriptsize$\pm$0.5} \\
\rowcolor{gray!12} & OOD & T2spir, T1out, CT (CHAOS, AMOS, SLIVER07); AMOS: T2w & 65.8\,{\scriptsize$\pm$2.0} & 84.7\,{\scriptsize$\pm$0.2} & 16.8\,{\scriptsize$\pm$2.4} & 83.9\,{\scriptsize$\pm$1.2} & 84.4\,{\scriptsize$\pm$0.5} & \textbf{86.6}\,{\scriptsize$\pm$0.2} & \underline{85.9}\,{\scriptsize$\pm$0.3} \\
Abdomen T2spir & IND & T2spir & 77.8\,{\scriptsize$\pm$0.8} & 89.2\,{\scriptsize$\pm$0.5} & 76.3\,{\scriptsize$\pm$0.8} & \textbf{93.1}\,{\scriptsize$\pm$0.8} & 88.9\,{\scriptsize$\pm$1.7} & \underline{90.0}\,{\scriptsize$\pm$0.4} & 89.7\,{\scriptsize$\pm$0.7} \\
\rowcolor{gray!12} & OOD & T1in, T1out, CT (CHAOS, AMOS, SLIVER07); AMOS: T2w & 53.7\,{\scriptsize$\pm$0.5} & 82.1\,{\scriptsize$\pm$0.8} & 17.9\,{\scriptsize$\pm$3.1} & 84.6\,{\scriptsize$\pm$0.1} & 83.4\,{\scriptsize$\pm$0.8} & \textbf{85.0}\,{\scriptsize$\pm$1.1} & \underline{84.8}\,{\scriptsize$\pm$0.5} \\
\addlinespace[2pt]
Brain T1w & IND & T1w & 88.2\,{\scriptsize$\pm$0.1} & 88.0\,{\scriptsize$\pm$0.1} & 90.0\,{\scriptsize$\pm$1.6} & 90.2\,{\scriptsize$\pm$0.2} & \underline{92.1}\,{\scriptsize$\pm$0.0} & \textbf{93.4}\,{\scriptsize$\pm$0.1} & 90.8\,{\scriptsize$\pm$0.0} \\
\rowcolor{gray!12} & OOD & FLAIR, BOLD, DWI, EPI, SWI & 61.7\,{\scriptsize$\pm$0.5} & \underline{62.8}\,{\scriptsize$\pm$0.4} & 13.6\,{\scriptsize$\pm$1.0} & 61.4\,{\scriptsize$\pm$0.3} & 62.1\,{\scriptsize$\pm$0.8} & 61.6\,{\scriptsize$\pm$0.5} & \textbf{63.3}\,{\scriptsize$\pm$0.5} \\
Brain FLAIR & IND & FLAIR & 84.3\,{\scriptsize$\pm$0.7} & 85.1\,{\scriptsize$\pm$0.3} & 83.6\,{\scriptsize$\pm$3.2} & 87.2\,{\scriptsize$\pm$0.2} & \underline{87.7}\,{\scriptsize$\pm$0.2} & \textbf{88.7}\,{\scriptsize$\pm$0.3} & 87.2\,{\scriptsize$\pm$0.1} \\
\rowcolor{gray!12} & OOD & T1w, BOLD, DWI, EPI, SWI & 63.1\,{\scriptsize$\pm$0.7} & \textbf{64.2}\,{\scriptsize$\pm$0.5} & 26.4\,{\scriptsize$\pm$4.6} & 62.4\,{\scriptsize$\pm$0.4} & 63.1\,{\scriptsize$\pm$0.5} & 62.8\,{\scriptsize$\pm$0.2} & \underline{63.7}\,{\scriptsize$\pm$0.4} \\
Brain DWI & IND & DWI & 67.6\,{\scriptsize$\pm$3.1} & 72.5\,{\scriptsize$\pm$0.8} & 74.0\,{\scriptsize$\pm$1.8} & \underline{75.3}\,{\scriptsize$\pm$0.6} & \underline{75.3}\,{\scriptsize$\pm$0.4} & \textbf{76.8}\,{\scriptsize$\pm$0.6} & 74.6\,{\scriptsize$\pm$0.9} \\
\rowcolor{gray!12} & OOD & T1w, FLAIR, BOLD, EPI, SWI & 58.2\,{\scriptsize$\pm$2.8} & 62.1\,{\scriptsize$\pm$0.7} & 34.6\,{\scriptsize$\pm$1.5} & \underline{64.9}\,{\scriptsize$\pm$1.0} & 61.3\,{\scriptsize$\pm$1.0} & \textbf{65.2}\,{\scriptsize$\pm$0.6} & 62.7\,{\scriptsize$\pm$0.6} \\
\addlinespace[2pt]
Mandible CBCT & IND & CBCT & 84.7\,{\scriptsize$\pm$0.7} & 96.0\,{\scriptsize$\pm$0.1} & \textbf{98.8}\,{\scriptsize$\pm$0.0} & 97.0\,{\scriptsize$\pm$0.1} & 98.3\,{\scriptsize$\pm$0.0} & \underline{98.6}\,{\scriptsize$\pm$0.0} & 98.0\,{\scriptsize$\pm$0.1} \\
\rowcolor{gray!12} & OOD & HaN-Seg, PDDCA: CT; HaN-Seg: T1w & 38.0\,{\scriptsize$\pm$1.2} & 66.4\,{\scriptsize$\pm$1.1} & 39.4\,{\scriptsize$\pm$1.3} & \textbf{71.2}\,{\scriptsize$\pm$1.0} & \underline{68.3}\,{\scriptsize$\pm$1.1} & 68.2\,{\scriptsize$\pm$0.9} & 67.6\,{\scriptsize$\pm$0.3} \\
\addlinespace[2pt]
Spine CT & IND & CT & 51.4\,{\scriptsize$\pm$1.2} & 86.2\,{\scriptsize$\pm$0.0} & \textbf{90.0}\,{\scriptsize$\pm$0.1} & 87.8\,{\scriptsize$\pm$0.1} & 89.2\,{\scriptsize$\pm$0.1} & \underline{89.6}\,{\scriptsize$\pm$0.0} & 89.2\,{\scriptsize$\pm$0.1} \\
\rowcolor{gray!12} & OOD & Dixon fat, Dixon in-phase, Dixon water; SPIDER: T1w, T2w & 45.8\,{\scriptsize$\pm$1.2} & 77.7\,{\scriptsize$\pm$0.3} & 14.4\,{\scriptsize$\pm$1.6} & 60.9\,{\scriptsize$\pm$6.2} & 75.2\,{\scriptsize$\pm$0.0} & \underline{77.9}\,{\scriptsize$\pm$0.1} & \textbf{78.4}\,{\scriptsize$\pm$0.3} \\
Spine Dixon in-phase & IND & Dixon in-phase & 48.0\,{\scriptsize$\pm$2.2} & 84.4\,{\scriptsize$\pm$0.4} & \textbf{90.6}\,{\scriptsize$\pm$0.0} & 87.0\,{\scriptsize$\pm$0.1} & 89.2\,{\scriptsize$\pm$0.1} & \underline{90.0}\,{\scriptsize$\pm$0.1} & 88.9\,{\scriptsize$\pm$0.1} \\
\rowcolor{gray!12} & OOD & CT, Dixon fat, Dixon water; SPIDER: T1w, T2w & 48.4\,{\scriptsize$\pm$2.0} & 81.7\,{\scriptsize$\pm$0.3} & 65.8\,{\scriptsize$\pm$1.0} & 79.5\,{\scriptsize$\pm$0.1} & 83.2\,{\scriptsize$\pm$0.1} & \underline{83.3}\,{\scriptsize$\pm$0.1} & \textbf{83.4}\,{\scriptsize$\pm$0.0} \\
\addlinespace[2pt]
Pelvis CT & IND & CT & 28.3\,{\scriptsize$\pm$1.0} & 85.2\,{\scriptsize$\pm$0.6} & 70.5\,{\scriptsize$\pm$4.8} & 91.1\,{\scriptsize$\pm$0.3} & \underline{91.6}\,{\scriptsize$\pm$0.5} & \textbf{92.8}\,{\scriptsize$\pm$0.5} & 90.0\,{\scriptsize$\pm$0.6} \\
\rowcolor{gray!12} & OOD & MRI & 5.9\,{\scriptsize$\pm$0.5} & \underline{47.8}\,{\scriptsize$\pm$0.6} & 0.7\,{\scriptsize$\pm$0.4} & 43.6\,{\scriptsize$\pm$1.1} & 45.4\,{\scriptsize$\pm$1.2} & 41.8\,{\scriptsize$\pm$1.4} & \textbf{48.3}\,{\scriptsize$\pm$1.3} \\
Pelvis MRI & IND & MRI & 5.2\,{\scriptsize$\pm$0.5} & 50.0\,{\scriptsize$\pm$0.7} & 37.6\,{\scriptsize$\pm$1.5} & 49.9\,{\scriptsize$\pm$3.6} & \underline{54.7}\,{\scriptsize$\pm$2.0} & \textbf{57.9}\,{\scriptsize$\pm$1.3} & 52.4\,{\scriptsize$\pm$0.8} \\
\rowcolor{gray!12} & OOD & CT & 20.4\,{\scriptsize$\pm$2.4} & 67.2\,{\scriptsize$\pm$2.0} & 10.4\,{\scriptsize$\pm$1.9} & 67.0\,{\scriptsize$\pm$3.5} & 65.4\,{\scriptsize$\pm$2.1} & \underline{70.2}\,{\scriptsize$\pm$0.0} & \textbf{71.6}\,{\scriptsize$\pm$0.4} \\
\addlinespace[2pt]
Pancreas T1-CE & IND & T1-CE & 3.3\,{\scriptsize$\pm$0.4} & 73.5\,{\scriptsize$\pm$0.1} & \textbf{81.4}\,{\scriptsize$\pm$0.1} & 77.1\,{\scriptsize$\pm$0.8} & 79.1\,{\scriptsize$\pm$0.3} & \underline{80.4}\,{\scriptsize$\pm$0.5} & 75.7\,{\scriptsize$\pm$0.3} \\
\rowcolor{gray!12} & OOD & T2w (PanSegData, TotalSeg MRI); TotalSeg MRI: T1 GRE; MSD: CT & 1.0\,{\scriptsize$\pm$0.2} & 65.4\,{\scriptsize$\pm$0.1} & 35.6\,{\scriptsize$\pm$1.1} & 63.1\,{\scriptsize$\pm$1.4} & \underline{66.7}\,{\scriptsize$\pm$1.4} & \textbf{67.6}\,{\scriptsize$\pm$1.4} & 65.4\,{\scriptsize$\pm$0.6} \\
Pancreas T2w & IND & T2w (PanSegData, TotalSeg MRI) & 1.8\,{\scriptsize$\pm$0.2} & 69.0\,{\scriptsize$\pm$0.3} & 64.5\,{\scriptsize$\pm$0.2} & \underline{71.8}\,{\scriptsize$\pm$0.4} & 71.4\,{\scriptsize$\pm$0.6} & \textbf{74.5}\,{\scriptsize$\pm$0.0} & 71.0\,{\scriptsize$\pm$0.5} \\
\rowcolor{gray!12} & OOD & T1-CE; TotalSeg MRI: T1 GRE; MSD: CT & 1.6\,{\scriptsize$\pm$0.2} & \underline{68.2}\,{\scriptsize$\pm$0.4} & 4.9\,{\scriptsize$\pm$0.4} & 61.0\,{\scriptsize$\pm$0.5} & 66.1\,{\scriptsize$\pm$0.7} & \textbf{69.0}\,{\scriptsize$\pm$1.2} & 67.6\,{\scriptsize$\pm$0.7} \\
\bottomrule
\end{tabular}
\caption{In-domain (IND) and out-of-domain (OOD) Dice (\%, $\uparrow$) of every training domain (one task trained on one domain), mean\,$\pm$\,std over the three folds (population std of the three per-fold values). IND: the test domain groups of the training domain itself, whichever cohort they come from (a cohort shift only). For HCC, all T1 phases, pre-contrast included, are in-domain. OOD: all other test domain groups of the task. Each row is the equal-weight mean of its domain groups, named in the third column (cohorts that share a domain are pooled into one group as in \cref{tab:meta}, and external cohorts are named), so the OOD rows are the per-domain values behind the out-of-domain comparison. Bold: best per row; underlined: second (ties share a mark). Palette: the transform without AugLab. Task-level rows: \cref{tab:suppl-ind-ood-dice-task}.}
\label{tab:suppl-ind-ood-dice}
\end{table*}

\begin{table*}[t]
\centering
\footnotesize
\setlength{\tabcolsep}{3pt}
\renewcommand{\arraystretch}{0.88}
\begin{tabular}{@{}ll>{\raggedright\arraybackslash\scriptsize}p{3.6cm}*{7}{c}@{}}
\toprule
 & & & \multicolumn{2}{c}{Synthesized from labels} & \multicolumn{5}{c}{Start from the real image} \\
\cmidrule(lr){4-5}\cmidrule(lr){6-10}
Task & & Training domains pooled & \makecell{SynthSeg\\-noEM} & \makecell{SynthSeg\\-EM} & \makecell{Plain\\nnU-Net} & SRCSM & AugLab & \textbf{Palette} & \textbf{Palette+AugLab} \\
\midrule
Glioma & IND & T1w, T1-CE, T2w, FLAIR & 9.6\,{\scriptsize$\pm$0.8} & 44.2\,{\scriptsize$\pm$0.3} & \textbf{57.5}\,{\scriptsize$\pm$0.4} & 51.7\,{\scriptsize$\pm$0.5} & 54.3\,{\scriptsize$\pm$0.6} & \underline{56.4}\,{\scriptsize$\pm$0.8} & 52.4\,{\scriptsize$\pm$0.7} \\
\rowcolor{gray!12} & OOD &  & 8.6\,{\scriptsize$\pm$0.4} & \underline{42.7}\,{\scriptsize$\pm$0.1} & 12.0\,{\scriptsize$\pm$0.3} & 32.0\,{\scriptsize$\pm$0.3} & 41.7\,{\scriptsize$\pm$0.5} & 39.5\,{\scriptsize$\pm$1.1} & \textbf{43.8}\,{\scriptsize$\pm$1.2} \\
MS & IND & FLAIR, T1w & 6.7\,{\scriptsize$\pm$0.9} & 36.9\,{\scriptsize$\pm$0.7} & \textbf{59.4}\,{\scriptsize$\pm$0.0} & 43.1\,{\scriptsize$\pm$1.6} & 51.5\,{\scriptsize$\pm$1.2} & \underline{55.9}\,{\scriptsize$\pm$1.3} & 48.3\,{\scriptsize$\pm$1.9} \\
\rowcolor{gray!12} & OOD &  & 3.1\,{\scriptsize$\pm$0.7} & 32.3\,{\scriptsize$\pm$0.9} & 1.3\,{\scriptsize$\pm$0.0} & 22.4\,{\scriptsize$\pm$1.2} & 24.3\,{\scriptsize$\pm$2.1} & \textbf{33.0}\,{\scriptsize$\pm$3.3} & \underline{32.9}\,{\scriptsize$\pm$1.4} \\
Breast & IND & T1-CE, T2w & 18.7\,{\scriptsize$\pm$0.8} & 43.2\,{\scriptsize$\pm$0.5} & \textbf{54.2}\,{\scriptsize$\pm$0.3} & 20.0\,{\scriptsize$\pm$1.0} & 51.3\,{\scriptsize$\pm$0.5} & \underline{53.7}\,{\scriptsize$\pm$0.5} & 49.9\,{\scriptsize$\pm$0.6} \\
\rowcolor{gray!12} & OOD &  & 16.1\,{\scriptsize$\pm$0.9} & \underline{38.8}\,{\scriptsize$\pm$0.5} & 28.9\,{\scriptsize$\pm$1.0} & 13.0\,{\scriptsize$\pm$1.3} & 36.8\,{\scriptsize$\pm$0.5} & 36.3\,{\scriptsize$\pm$0.6} & \textbf{38.9}\,{\scriptsize$\pm$0.5} \\
HCC & IND & T1-CE & 12.8\,{\scriptsize$\pm$0.6} & 35.9\,{\scriptsize$\pm$1.4} & \textbf{48.9}\,{\scriptsize$\pm$1.9} & 34.4\,{\scriptsize$\pm$2.0} & 43.7\,{\scriptsize$\pm$0.9} & \underline{47.9}\,{\scriptsize$\pm$1.7} & 42.1\,{\scriptsize$\pm$2.4} \\
\rowcolor{gray!12} & OOD &  & 11.4\,{\scriptsize$\pm$1.4} & \underline{34.7}\,{\scriptsize$\pm$1.7} & 22.3\,{\scriptsize$\pm$2.1} & 20.7\,{\scriptsize$\pm$0.1} & 30.4\,{\scriptsize$\pm$3.8} & 33.4\,{\scriptsize$\pm$5.0} & \textbf{35.7}\,{\scriptsize$\pm$0.7} \\
\addlinespace[3pt]
Abdomen & IND & T1in, T2spir & 65.4\,{\scriptsize$\pm$0.7} & 86.4\,{\scriptsize$\pm$0.7} & 78.2\,{\scriptsize$\pm$1.4} & \textbf{91.0}\,{\scriptsize$\pm$0.5} & 87.5\,{\scriptsize$\pm$1.5} & \underline{88.5}\,{\scriptsize$\pm$0.7} & 88.0\,{\scriptsize$\pm$0.1} \\
\rowcolor{gray!12} & OOD &  & 60.0\,{\scriptsize$\pm$1.1} & 83.3\,{\scriptsize$\pm$0.5} & 15.1\,{\scriptsize$\pm$0.8} & 84.0\,{\scriptsize$\pm$0.7} & 83.7\,{\scriptsize$\pm$0.2} & \textbf{85.8}\,{\scriptsize$\pm$0.5} & \underline{85.4}\,{\scriptsize$\pm$0.4} \\
Brain & IND & T1w, FLAIR, DWI & 80.0\,{\scriptsize$\pm$0.9} & 81.9\,{\scriptsize$\pm$0.3} & 82.5\,{\scriptsize$\pm$1.3} & 84.2\,{\scriptsize$\pm$0.3} & \underline{85.0}\,{\scriptsize$\pm$0.1} & \textbf{86.3}\,{\scriptsize$\pm$0.1} & 84.2\,{\scriptsize$\pm$0.3} \\
\rowcolor{gray!12} & OOD &  & 63.2\,{\scriptsize$\pm$0.9} & 65.3\,{\scriptsize$\pm$0.3} & 25.5\,{\scriptsize$\pm$2.6} & 65.6\,{\scriptsize$\pm$0.2} & 64.6\,{\scriptsize$\pm$0.7} & \textbf{66.0}\,{\scriptsize$\pm$0.4} & \underline{65.7}\,{\scriptsize$\pm$0.4} \\
Mandible & IND & CBCT & 84.7\,{\scriptsize$\pm$0.7} & 96.0\,{\scriptsize$\pm$0.1} & \textbf{98.8}\,{\scriptsize$\pm$0.0} & 97.0\,{\scriptsize$\pm$0.1} & 98.3\,{\scriptsize$\pm$0.0} & \underline{98.6}\,{\scriptsize$\pm$0.0} & 98.0\,{\scriptsize$\pm$0.1} \\
\rowcolor{gray!12} & OOD &  & 38.0\,{\scriptsize$\pm$1.2} & 66.4\,{\scriptsize$\pm$1.1} & 39.4\,{\scriptsize$\pm$1.3} & \textbf{71.2}\,{\scriptsize$\pm$1.0} & \underline{68.3}\,{\scriptsize$\pm$1.1} & 68.2\,{\scriptsize$\pm$0.9} & 67.6\,{\scriptsize$\pm$0.3} \\
Spine & IND & CT, Dixon in-phase & 49.7\,{\scriptsize$\pm$1.6} & 85.3\,{\scriptsize$\pm$0.2} & \textbf{90.3}\,{\scriptsize$\pm$0.0} & 87.4\,{\scriptsize$\pm$0.0} & 89.2\,{\scriptsize$\pm$0.1} & \underline{89.8}\,{\scriptsize$\pm$0.0} & 89.1\,{\scriptsize$\pm$0.1} \\
\rowcolor{gray!12} & OOD &  & 47.7\,{\scriptsize$\pm$1.2} & 79.7\,{\scriptsize$\pm$0.3} & 35.7\,{\scriptsize$\pm$1.0} & 70.7\,{\scriptsize$\pm$3.0} & 79.1\,{\scriptsize$\pm$0.1} & \underline{80.4}\,{\scriptsize$\pm$0.1} & \textbf{80.7}\,{\scriptsize$\pm$0.1} \\
Pelvis & IND & CT, MRI & 16.7\,{\scriptsize$\pm$0.4} & 67.6\,{\scriptsize$\pm$0.5} & 54.0\,{\scriptsize$\pm$2.4} & 70.5\,{\scriptsize$\pm$1.8} & \underline{73.1}\,{\scriptsize$\pm$1.2} & \textbf{75.3}\,{\scriptsize$\pm$0.9} & 71.2\,{\scriptsize$\pm$0.6} \\
\rowcolor{gray!12} & OOD &  & 13.2\,{\scriptsize$\pm$1.2} & \underline{57.5}\,{\scriptsize$\pm$1.2} & 5.5\,{\scriptsize$\pm$0.9} & 55.3\,{\scriptsize$\pm$1.4} & 55.4\,{\scriptsize$\pm$0.6} & 56.0\,{\scriptsize$\pm$0.7} & \textbf{60.0}\,{\scriptsize$\pm$0.6} \\
Pancreas & IND & T1-CE, T2w & 2.5\,{\scriptsize$\pm$0.3} & 71.2\,{\scriptsize$\pm$0.2} & 72.9\,{\scriptsize$\pm$0.1} & 74.4\,{\scriptsize$\pm$0.5} & \underline{75.3}\,{\scriptsize$\pm$0.4} & \textbf{77.5}\,{\scriptsize$\pm$0.3} & 73.4\,{\scriptsize$\pm$0.3} \\
\rowcolor{gray!12} & OOD &  & 1.3\,{\scriptsize$\pm$0.1} & \underline{67.1}\,{\scriptsize$\pm$0.3} & 16.2\,{\scriptsize$\pm$0.4} & 62.0\,{\scriptsize$\pm$1.0} & 66.7\,{\scriptsize$\pm$0.9} & \textbf{68.5}\,{\scriptsize$\pm$0.9} & 66.7\,{\scriptsize$\pm$0.4} \\
\bottomrule
\end{tabular}
\caption{Task-level in-domain (IND) and out-of-domain (OOD) Dice (\%, $\uparrow$), mean\,$\pm$\,std over the three folds. The per-domain rows and the IND / OOD rule are in \cref{tab:suppl-ind-ood-dice}. Task rows pool every training domain of the task as \cref{tab:meta} does, but each domain group is scored only by the models for which it is in-domain (IND) or out-of-domain (OOD), groups weighted equally. Std over the three folds: fold $k$ of all training domains of the task pooled (a task's training domains share one split). Bold: best per row; underlined: second (ties share a mark). Palette: the transform without AugLab.}
\label{tab:suppl-ind-ood-dice-task}
\end{table*}
 \begin{table*}[t]
\centering
\footnotesize
\setlength{\tabcolsep}{3pt}
\resizebox{\textwidth}{!}{\begin{tabular}{@{}llllll@{}}
\toprule
 & \multicolumn{3}{c}{\textbf{Palette+AugLab}} & \multicolumn{2}{c}{\textbf{Palette}} \\
\cmidrule(lr){2-4}\cmidrule(lr){5-6}
Task & All domains & OOD & IND & OOD & IND \\
\midrule
Glioma & 5/5 & 5/5 & 3/5 (nE, EM, SR); behind nn, AL & 3/5 (nE, nn, SR); behind EM, AL & 4/5 (nE, EM, SR, AL) \\
MS & 5/5 & 4/5 (nE, nn, SR, AL) & 3/5 (nE, EM, SR); behind nn, AL & 4/5 (nE, nn, SR, AL) & 4/5 (nE, EM, SR, AL) \\
Breast & 5/5 & 4/5 (nE, nn, SR, AL) & 3/5 (nE, EM, SR); behind nn, AL & 3/5 (nE, nn, SR); behind EM & 4/5 (nE, EM, SR, AL) \\
HCC & 5/5 & 4/5 (nE, nn, SR, AL) & 3/5 (nE, EM, SR); behind nn & 4/5 (nE, nn, SR, AL) & 4/5 (nE, EM, SR, AL) \\
Abdomen & 4/5 (nE, EM, nn, AL) & 4/5 (nE, EM, nn, AL) & 0/5 & 4/5 (nE, EM, nn, AL) & 0/5 \\
Brain & 3/5 (nE, nn, AL) & 3/5 (nE, nn, AL) & 2/5 (nE, EM); behind AL & 1/5 (nn) & 5/5 \\
Mandible & 3/5 (nE, EM, nn); behind AL & 3/5 (nE, EM, nn); behind AL & 3/5 (nE, EM, SR); behind nn, AL & 3/5 (nE, EM, nn) & 4/5 (nE, EM, SR, AL); behind nn \\
Spine & 5/5 & 5/5 & 3/5 (nE, EM, SR); behind nn, AL & 5/5 & 4/5 (nE, EM, SR, AL); behind nn \\
Pelvis & 5/5 & 5/5 & 3/5 (nE, EM, nn); behind AL & 2/5 (nE, nn) & 5/5 \\
Pancreas & 3/5 (nE, nn, SR) & 3/5 (nE, nn, SR) & 2/5 (nE, EM); behind AL & 5/5 & 5/5 \\
\bottomrule
\end{tabular}}
\caption{Competitors won against on all domains, out of domain (OOD) and in domain (IND), per task. The test is the within-task test of the bottom rows of \cref{tab:meta} (Holm-corrected one-sided sign-flip test over patients, $p<0.05$), applied to the OOD or IND domain groups only (rule of \cref{tab:suppl-ind-ood-dice}). In brackets: the competitors won against when not all. Behind: the competitors significantly ahead (same test, other direction). nE: SynthSeg-noEM; EM: SynthSeg-EM; nn: Plain nnU-Net; SR: SRCSM; AL: AugLab.}
\label{tab:suppl-ood-tests}
\end{table*}

\section{Qualitative out-of-domain examples}
\label{sec:suppl-qualitative}

\begin{figure*}[t]
\centering
\includegraphics[width=\linewidth]{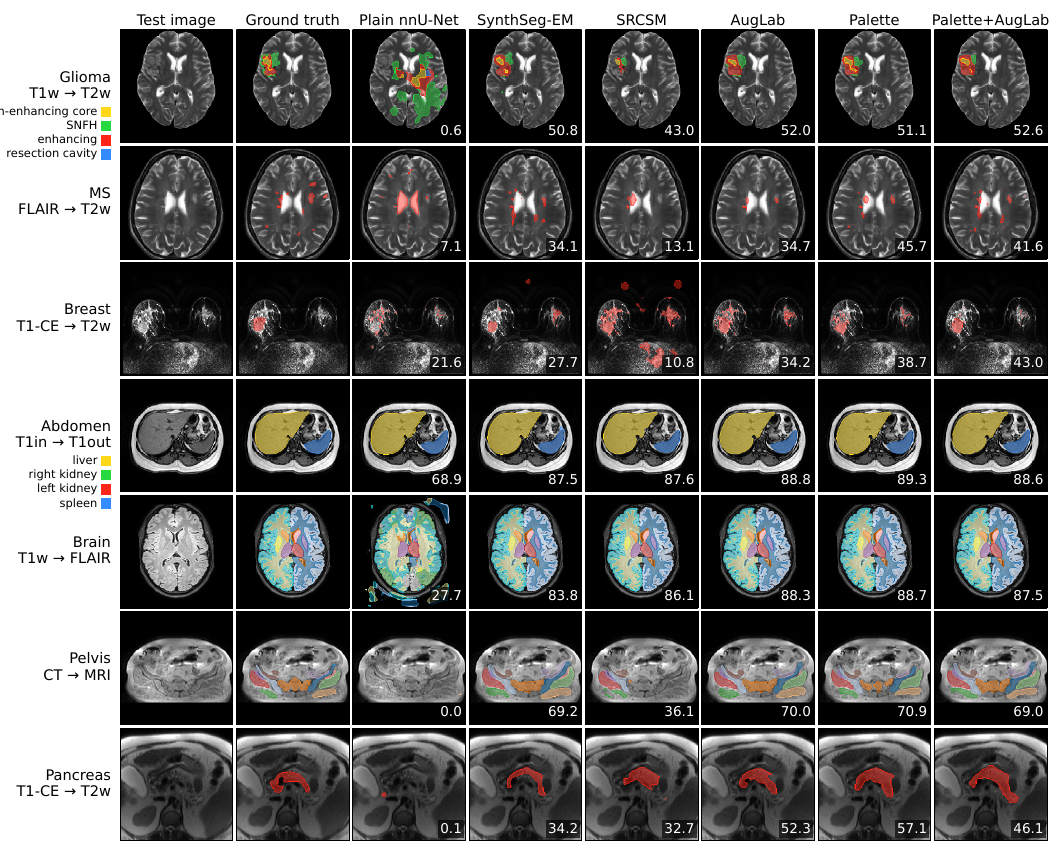}
\caption{Out-of-domain segmentations, one held-out scan for each of seven tasks (training
$\to$ test domain on the left), same slice in all columns, prediction
overlaid on the test image. The number in each panel is that method's Dice
($\times100$, mean over the task's labels) for the whole scan, from the
evaluation files. \textbf{The scans were chosen to illustrate the task-level
ordering of \cref{tab:meta}, not as typical or random cases} (selection rule:
\cref{sec:suppl-qualitative}). Columns: all methods of \cref{tab:meta} except SynthSeg-noEM. Candidates: the
held-out-domain scans of the task's own test set (Glioma $210$: T1-CE, FLAIR, T2w; MS $16$: T1w, T2w; Breast
$168$: T2w, $84$ patients with two field-of-view crops each; Abdomen $8$: T2spir, T1out; Brain $8$: FLAIR; Pelvis
$17$: MRI; Pancreas $42$: T2w). Axial slices
in radiological convention (patient right on the image left), anterior up,
cropped around the ground truth and all predictions. The image column shows
the original scan; SRCSM segments a histogram-matched copy of it. Colors:
Glioma and Abdomen as in the legends; Brain and Pelvis one color per class;
single-label tasks red. Abdomen's CHAOS CT scans are not candidates (their
ground truth has the liver only), nor Pelvis MRI scans with under $1000$
hip or sacrum voxels. Tasks not shown: HCC (its
held-out domains come only from LLD-MMRI, whose data-use agreement does not
allow showing images), Mandible (its held-out scans come only from HaN-Seg,
CC BY-NC-ND, and PDDCA, NIH controlled access; ToothFairy2 is its training
cohort) and Spine (its SG scans are not public). Image licenses: BraTS 2024 CC BY 4.0, Open MS CC BY, I-SPY2 CC
BY 4.0, CHAOS CC BY-NC-SA 4.0, ON-Harmony CC0, TotalSegmentator MRI CC BY-NC-SA 2.0,
PanSegData CC BY-NC 4.0.}
\label{fig:qualitative-ood}
\end{figure*}

\Cref{fig:qualitative-ood} shows one held-out test scan for each of seven tasks (HCC, Spine and Mandible not shown), segmented by
models trained on a different domain. The scans were chosen to illustrate
the task-level ordering of \cref{tab:meta}, so they are not typical or random
cases. We select them by a fixed rule rather than by eye. The models are the
fold-0 models of the runs reported in \cref{tab:meta} (SRCSM with its
test-time source matching; Palette is the texture fill of the ablation),
trained on the task's first training domain. The candidates are the
held-out-domain scans of the task's own test set listed in the caption. For each candidate we
compute the Kendall $\tau$ between its six case-level Dice values and the six
task-level Dice values of \cref{tab:meta} and keep the scan with the highest
$\tau$. Ties go to the scan whose Dice values are closest to the task-level
values (smallest summed absolute difference), so that the scan is also
typical in level. The slice is the one with the largest ground-truth area.

The chosen scans reproduce the task ordering exactly ($\tau{=}1$) on Glioma,
MS, Breast and Pancreas. No candidate does so on Abdomen
($\tau{=}0.73$), Brain ($\tau{=}0.60$, FLAIR scans only) or Pelvis ($\tau{=}0.60$). On the Brain FLAIR
scan, Palette is highest, Palette+AugLab is below AugLab and SynthSeg-EM is $5$ points
behind Palette, where \cref{tab:meta} has all five within one Dice point. On the Pelvis
MRI scan, Palette is highest, as in \cref{tab:meta}, but Palette+AugLab is below AugLab and SynthSeg-EM, and SRCSM is $35$
points behind Palette, where \cref{tab:meta} has it $3$ points behind. Plain nnU-Net, trained without contrast randomization, fails
on five of the seven scans: it marks tumor over much of the brain on Glioma
T2w, labels the bright ventricles as MS lesions on T2w, labels much of the
scalp and background as brain structures on Brain FLAIR, segments no structure correctly on the Pelvis MRI and finds no pancreas on T2w. It holds on Abdomen T1out,
the domain closest to its T1in training data. Because
the scans were selected to agree with \cref{tab:meta}, they illustrate its
ranking but add no evidence for it; the rankings and tests are those of
\cref{tab:meta} and \cref{sec:suppl-persetting}.

\FloatBarrier
\onecolumn\twocolumn
\section{Texture ablation}
\label{sec:suppl-ladder}

\begin{figure}[t]
\centering
\includegraphics[width=\linewidth]{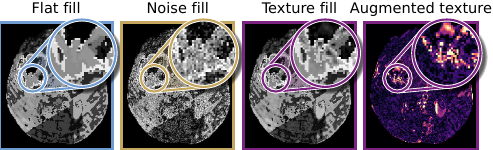}
\caption{The slice of \cref{fig:fill-swap-example} with the noise fill: each region's target mean (flat), plus
per-voxel Gaussian noise as in SynthSeg (noise), or the remapped real intensities (texture, Palette). Augmented texture:
absolute difference between the texture and flat fills (brighter: larger). Insets: zoom on the
enhancing tumor (circle).}
\label{fig:fill-swap-noise}
\end{figure}

The main paper tests texture with one step, flat $\to$ texture fill
(\cref{subsec:m-ablation}). Both models are rungs of a ladder that builds Palette+AugLab
from Plain nnU-Net one ingredient at a time: Plain nnU-Net $\rightarrow$
$+k$-means $\rightarrow$ $+$label remap $\rightarrow$ $+$Voronoi $\rightarrow$
flat fill $\rightarrow$ texture fill (Palette) $\rightarrow$ $+$AugLab (Palette+AugLab).
The three partition rungs use a SynthSeg-style \emph{noise fill},
$\mu_R + \sigma_R \epsilon$ with $\epsilon\sim\mathcal{N}(0,1)$ i.i.d.\ per
voxel and $\sigma_R$ drawn uniformly from $[0.05, 0.25]$ per region. The
flat fill replaces the noise with each region's target mean on the
$k$-means $\times$ Voronoi partition, labels included, and the texture fill
replaces it with the remapped real intensities on that partition (\cref{fig:fill-swap-noise}).

\begin{table}[t]
\centering
\footnotesize
\setlength{\tabcolsep}{4pt}
\begin{tabular}{@{}lcccc@{}}
\toprule
Task & \makecell{Flat-fill\\Dice (\%)} & \makecell{Texture\\step} & \makecell{Texture step\\inside AugLab} & \makecell{Noise\\step} \\
\midrule
\multicolumn{5}{@{}l}{\textbf{Appearance-defined}} \\
Glioma & 35.8 & $+3.68^{*}$ & $+0.27$ & $-0.83^{*}$ \\
MS & 24.9 & $+8.74^{*}$ & $+2.92^{*}$ & $-0.50$ \\
Breast & 34.4 & $+1.36^{*}$ & $+0.54^{*}$ & $-0.18$ \\
HCC & 32.1 & $+1.30$ & $+3.42^{*}$ & $+10.88^{*}$ \\
\midrule
\multicolumn{5}{@{}l}{\textbf{Interface-bounded}} \\
Abdomen & 85.4 & $+0.43$ & $+0.14$ & $-3.18^{*}$ \\
Brain & 63.9 & $-0.72^{*}$ & $-0.06$ & $+0.07$ \\
Mandible & 67.7 & $+0.48$ & $-0.78^{*}$ & $+2.04^{*}$ \\
Pelvis & 56.0 & $+0.04$ & $-0.37$ & $-1.90^{*}$ \\
Pancreas & 68.8 & $-0.48^{*}$ & $-0.97^{*}$ & $+0.46^{*}$ \\
\midrule
\multicolumn{2}{@{}l}{Appearance vs.\ interface, $p$} & 0.008 & 0.008 & 0.40 \\
\bottomrule
\end{tabular}
\caption{\Cref{tab:texture} with the noise step: out-of-domain Dice of the flat fill and its change (points) when the flat fill is replaced, on the same partition, by the texture fill (texture step, Palette), the texture fill inside AugLab (flat fill+AugLab $\to$ Palette+AugLab) or SynthSeg-style noise (noise step). $^*$: $p<0.05$, two-sided within-task sign-flip test, uncorrected across tasks. Appearance vs.\ interface: exact permutation test over the $126$ splits of the nine tasks into four and five.}
\label{tab:texture-noise}
\end{table}
 
\begin{figure}[t]
\centering
\includegraphics[width=\linewidth]{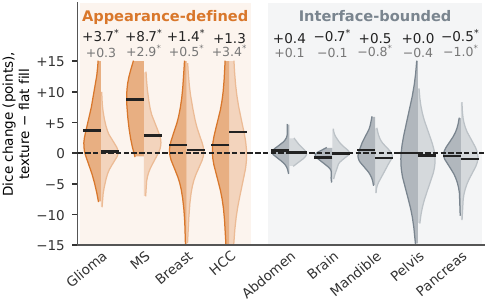}
\caption{The texture step: out-of-domain Dice change per test patient (violins: central $95\%$, weighted
as the estimate, cut at $\pm15$). Left half: flat $\to$ texture fill (Palette) on the same partition; right,
lighter half: the same step inside AugLab (flat fill+AugLab $\to$ Palette+AugLab). Bars: task estimates (each training domain's held-out
domain groups weighted equally, then training domains weighted equally). Numbers: without AugLab (top) and inside AugLab (below, grey).
$^*$: $p<0.05$, two-sided within-task
domain-stratified sign-flip test (\cref{sec:suppl-stats}),
uncorrected across tasks. \Cref{tab:texture-steps} gives the test patients and per-domain values, and \cref{tab:texture-noise} the task estimates with the noise step.}
\label{fig:texture-violins}
\end{figure}

\paragraph{Texture step and noise control.} \Cref{tab:texture-noise} gives the
task estimates with the noise step. \Cref{tab:texture-steps} gives, per
training domain, the texture step, the noise step read from the same flat fill
and the texture step inside AugLab. \Cref{fig:texture-violins} shows the
texture step per test patient. On appearance-defined targets, the texture fill
raises out-of-domain Dice over the flat fill in all nine training domains
(one-sided exact sign test over training domains, $p=0.002$), significantly in
seven. The noise fill raises it in five ($p=0.50$) and significantly lowers it
in four (Glioma T1w and T1-CE, MS FLAIR, Breast T2w). On interface-bounded
targets, neither step has a consistent sign (five and four of ten training
domains). SynthSeg-style noise therefore does not reproduce the texture gain.
This control tests one noise model, Gaussian noise drawn independently per
voxel, and does not cover other within-region signals.

\begin{table*}[t]
\centering
\footnotesize
\setlength{\tabcolsep}{5pt}
\begin{tabular}{@{}lccccc@{}}
\toprule
 & \multicolumn{3}{c}{Without AugLab} & \multicolumn{2}{c}{Inside AugLab} \\
\cmidrule(lr){2-4}\cmidrule(l){5-6}
Task / training domain & \makecell{Flat-fill\\Dice} & \makecell{Texture step\\flat $\to$ texture} & \makecell{Noise step\\flat $\to$ noise} & \makecell{Flat fill+AugLab\\Dice} & \makecell{Texture step\\flat+AugLab $\to$ Palette+AugLab} \\
\midrule
\multicolumn{6}{@{}l}{\emph{Appearance-defined}} \\
\textbf{Glioma} & 35.8 & $+3.68^{*}$ ($\le10^{-5}$) & $-0.83$ (0.014) & 43.5 & $+0.27$ (0.25) \\
\quad T1w & 41.8 & $+3.02$ ($\le10^{-5}$) & $-2.95$ ($\le10^{-5}$) & 45.1 & $+0.73$ (0.082) \\
\quad T1-CE & 33.7 & $+8.37$ ($\le10^{-5}$) & $-4.35$ ($\le10^{-5}$) & 43.5 & $-0.14$ (0.7) \\
\quad T2w & 38.7 & $+2.53$ (4e-5) & $+1.94$ (0.0018) & 45.4 & $+0.68$ (0.07) \\
\quad FLAIR & 29.0 & $+0.80$ (0.13) & $+2.03$ (6e-5) & 40.1 & $-0.21$ (0.6) \\
\textbf{MS} & 24.9 & $+8.74^{*}$ (0.0078) & $-0.50$ (0.58) & 30.6 & $+2.92^{*}$ (0.039) \\
\quad FLAIR & 20.2 & $+7.06$ (0.0078) & $-3.82$ (0.016) & 25.6 & $+5.07$ (0.0078) \\
\quad T1w & 29.6 & $+10.41$ (0.0078) & $+2.83$ (0.16) & 35.7 & $+0.77$ (0.56) \\
\textbf{Breast} & 34.4 & $+1.36^{*}$ ($\le10^{-5}$) & $-0.18$ (0.35) & 37.7 & $+0.54^{*}$ (0.0021) \\
\quad T1-CE & 29.0 & $+0.60$ (0.024) & $+0.19$ (0.45) & 33.0 & $+1.64$ ($\le10^{-5}$) \\
\quad T2w & 39.8 & $+2.11$ ($\le10^{-5}$) & $-0.54$ (0.035) & 42.5 & $-0.56$ (0.0082) \\
\textbf{HCC} & 32.1 & $+1.30$ (0.055) & $+10.88$ ($\le10^{-5}$) & 32.2 & $+3.42^{*}$ (8e-4) \\
\quad T1-CE$^\ddagger$ & 32.1 & $+1.30$ (0.055) & $+10.88$ ($\le10^{-5}$) & 32.2 & $+3.42$ (8e-4) \\
\midrule
\multicolumn{6}{@{}l}{\emph{Interface-bounded}} \\
\textbf{Abdomen} & 85.4 & $+0.43$ (0.14) & $-3.18$ ($\le10^{-5}$) & 85.2 & $+0.14$ (0.69) \\
\quad T1in & 86.3 & $+0.25$ (0.79) & $-1.63$ ($\le10^{-5}$) & 85.7 & $+0.17$ (0.68) \\
\quad T2spir & 84.4 & $+0.61$ (0.041) & $-4.74$ ($\le10^{-5}$) & 84.7 & $+0.12$ (0.76) \\
\textbf{Brain} & 63.9 & $-0.72^{*}$ (0.0078) & $+0.07$ (0.61) & 63.3 & $-0.06$ (0.75) \\
\quad T1w & 62.7 & $-1.07$ (0.0078) & $+0.41$ (0.023) & 63.6 & $-0.25$ (0.39) \\
\quad FLAIR & 63.5 & $-0.70$ (0.023) & $+0.65$ (0.016) & 63.7 & $+0.02$ (0.89) \\
\quad DWI & 65.5 & $-0.38$ (0.086) & $-0.86$ (0.016) & 62.7 & $+0.06$ (0.86) \\
\textbf{Mandible} & 67.7 & $+0.48$ (0.097) & $+2.04$ ($\le10^{-5}$) & 68.4 & $-0.78^{*}$ (0.0034) \\
\quad CBCT$^\ddagger$ & 67.7 & $+0.48$ (0.097) & $+2.04$ ($\le10^{-5}$) & 68.4 & $-0.78$ (0.0034) \\
\textbf{Pelvis} & 56.0 & $+0.04$ (0.97) & $-1.90$ (0.032) & 60.4 & $-0.37$ (0.64) \\
\quad CT & 39.2 & $+2.55$ (0.071) & $-0.25$ (0.86) & 49.2 & $-0.84$ (0.35) \\
\quad MRI & 72.7 & $-2.47$ (0.07) & $-3.55$ (0.00069) & 71.5 & $+0.10$ (0.95) \\
\textbf{Pancreas} & 68.8 & $-0.48^{*}$ (0.025) & $+0.46$ (0.014) & 67.4 & $-0.97^{*}$ ($\le10^{-5}$) \\
\quad T1-CE & 68.7 & $-1.14$ ($\le10^{-5}$) & $+1.33$ ($\le10^{-5}$) & 67.2 & $-1.81$ ($\le10^{-5}$) \\
\quad T2w & 68.8 & $+0.17$ (0.76) & $-0.41$ (0.096) & 67.7 & $-0.13$ (0.7) \\
\bottomrule
\end{tabular}
\caption{The texture step and its noise control, per task (bold) and training domain: out-of-domain Dice of the flat fill, and the Dice change (points) when the flat fill is replaced by the remapped real intensities (texture step, Palette) or by SynthSeg-style Gaussian noise around each region's target mean (noise step). The partition, region means and label remap are unchanged. Right: the same texture step inside AugLab. $p$ in brackets: two-sided domain-stratified sign-flip test on patients (\cref{sec:suppl-stats}), within the task or training domain and not corrected across tasks. $^*$ on task rows: $p<0.05$. $\le10^{-5}$: no random flip out of $10^5$ was as extreme. With eight test patients (MS) or eight sessions from four subjects (Brain), a two-sided $p$ cannot fall below $1/128$. Task rows average the training-domain rows. $^\ddagger$Mandible's and HCC's held-out domains all come from external cohorts. Test patients: Glioma $70$, MS $8$, Breast $913$, HCC $157$, Abdomen $164$, Brain $8$ sessions of $4$ subjects, Mandible $82$, Pelvis $57$, Pancreas $431$.}
\label{tab:texture-steps}
\end{table*}
 
\paragraph{Target erasure by the flat fill.} With few intensity classes, a
target can share a region with the tissue around it. If its label remap does
not fire, the flat fill paints both with the same value, and the target becomes
invisible while still labeled. We measured this on the training inputs,
without training, over $20$ draws of $15$ training cases of each of the $19$
training domains (\cref{tab:erasure}). The flat fill erases a target in
$6.7\%$ of draws on appearance-defined tasks and $6.3\%$ on interface-bounded
ones, and never when that label's remap fires. Most erasures come from the
draws that skip $k$-means and remap the foreground as one region. The texture
fill almost never erases a target ($\le0.2\%$). Erasure does not follow the
texture step either. Pelvis ($10.6\%$) and Mandible ($8.3\%$) gain nothing
from texture, whereas MS ($12.2\%$) gains the most.

\begin{table}[t]
\centering
\footnotesize
\setlength{\tabcolsep}{2.6pt}
\begin{tabular}{@{}lccccccc@{}}
\toprule
 & \multicolumn{4}{c}{Flat fill} & \multicolumn{2}{c}{Texture fill} & Flat fill \\
\cmidrule(lr){2-5}\cmidrule(lr){6-7}\cmidrule(lr){8-8}
Task & \makecell{erased} & \makecell{remap\\fired} & \makecell{remap\\not fired} & \makecell{equal\\pairs} & \makecell{erased} & \makecell{equal\\pairs} & \makecell{erased,\\patches} \\
\midrule
\multicolumn{8}{@{}l}{\emph{Appearance-defined}} \\
Glioma & 3.5 & 0.0 & 7.1 & 22.4 & 0.0 & 2.2 & 5.5 \\
MS & 12.2 & 0.0 & 23.4 & 35.9 & 0.0 & 2.2 & 18.8 \\
Breast & 5.0 & 0.0 & 10.9 & 26.6 & 0.2 & 2.2 & 6.1 \\
HCC & 6.2 & 0.0 & 12.9 & 24.1 & 0.0 & 1.9 & 5.9 \\
\quad mean & 6.7 & 0.0 & 13.6 & 27.2 & 0.0 & 2.1 & 9.1 \\
\midrule
\multicolumn{8}{@{}l}{\emph{Interface-bounded}} \\
Abdomen & 5.1 & 0.0 & 9.9 & 20.7 & 0.0 & 1.4 & 5.4 \\
Brain & 1.9 & 0.0 & 3.9 & 17.7 & 0.0 & 1.9 & 1.9 \\
Mandible & 8.3 & 0.0 & 15.7 & 19.7 & 0.0 & 2.1 & 7.6 \\
Pelvis & 10.6 & 0.0 & 22.0 & 31.9 & 0.0 & 1.9 & 13.2 \\
Pancreas & 5.7 & 0.0 & 11.4 & 28.0 & 0.0 & 1.8 & 6.3 \\
\quad mean & 6.3 & 0.0 & 12.6 & 23.6 & 0.0 & 1.8 & 6.9 \\
\bottomrule
\end{tabular}
\caption{How often the flat fill hides a target in the training inputs (\%). One record is one draw of the partition and fill for one target label of one training case (19 training domains $\times$ 15 cases $\times$ 20 draws, before the blur passes). Erased: at least $90\%$ of the label's boundary voxel pairs (inside, outside) have the same value, split by whether that label's remap fired in the draw. Equal pairs: mean fraction of boundary pairs with the same value. Whole volumes at half resolution, except the last column (training-size patches at full resolution). Training domains averaged within a task, tasks within a group.}
\label{tab:erasure}
\end{table}
 
\paragraph{Target type and difficulty.} Appearance-defined targets are also
the harder ones (noise-fill Dice $16$--$43$, against $39$--$85$;
\cref{tab:ladder-full}), so the grouping could reflect headroom. We measure
difficulty with the noise fill, because the flat-fill Dice enters the texture
step itself, and regressing the step on it would give a negative slope by
construction.
At task level, difficulty does not predict the texture step within each group.
Interface-bounded training domains with noise-fill Dice from $63.1$ to $84.7$ stay
within $\pm2.5$, and appearance-defined training domains of equal difficulty differ
widely (noise-fill Dice $29$--$32$: Breast T1-CE $+0.6$, Glioma FLAIR $+0.8$,
Glioma T1-CE $+8.4$, MS T1w $+10.4$). Pelvis CT ($39.0$), the one
interface-bounded training domain as hard as the appearance-defined ones, gains $+2.5$
($p=0.07$), within their range.

Within a task the target type is fixed, so a structure-level test separates
type from difficulty. For each training domain of a task with several labels
(Glioma, Abdomen, Brain, Pelvis: $11$ training domains), we rerun the
ablation ladder per structure with the same evaluation code (the reruns
reproduce the texture step of each ladder) and relate each structure's texture
step to its noise-fill Dice (\cref{tab:label-difficulty}). We fixed the tests
and the decision rule before computing. Difficulty would explain the gain if,
on the seven interface-bounded training domains, harder structures gained more
in at least five, significantly in at least three of the five with eight or
more structures, and if the hardest third gained significantly in at least
three of those five (estimand and sign-flip test of \cref{tab:texture-steps}).
Harder structures gain more in three of seven, significantly in none. The
hardest third gains significantly in none and loses significantly on Brain
T1w, Brain DWI and Pelvis MRI. In Glioma (\cref{tab:glioma-regions}), the
texture step is largest on the edema (SNFH) with all training domains ($+4.8$ to $+20.3$), while the harder enhancing
tumor and non-enhancing core gain little.

\begin{table}[t]
\centering
\footnotesize
\setlength{\tabcolsep}{3pt}
\begin{tabular}{@{}llccc@{}}
\toprule
Task & \makecell{Training\\domain} & \makecell{Struc-\\tures} & $\rho$ ($p$) & \makecell{Hardest third:\\step ($p$)} \\
\midrule
\multicolumn{5}{@{}l}{\emph{Appearance-defined}} \\
Glioma & T1w & 4 & $+0.40$ (0.75) & -- \\
Glioma & T1-CE & 4 & $-0.40$ (0.75) & -- \\
Glioma & T2w & 4 & $-0.80$ (0.33) & -- \\
Glioma & FLAIR & 4 & $-0.60$ (0.42) & -- \\
\midrule
\multicolumn{5}{@{}l}{\emph{Interface-bounded}} \\
Abdomen & T1in & 4 & $-0.40$ (0.75) & -- \\
Abdomen & T2spir & 4 & $+0.80$ (0.33) & -- \\
Brain & T1w & 31 & $+0.15$ (0.43) & $-0.9$ (0.008) \\
Brain & FLAIR & 31 & $+0.11$ (0.56) & $-0.7$ (0.20) \\
Brain & DWI & 31 & $-0.35$ (0.06) & $-0.8$ (0.02) \\
Pelvis & CT & 11 & $-0.32$ (0.34) & $+2.1$ (0.24) \\
Pelvis & MRI & 11 & $-0.47$ (0.14) & $-4.5$ (0.02) \\
\bottomrule
\end{tabular}
\caption{Texture step (flat $\to$ texture fill, out-of-domain Dice) against structure difficulty, within each training domain of the tasks with several labels. Difficulty: a structure's out-of-domain Dice under the noise fill (lower: harder). $\rho$: Spearman correlation across structures between a structure's texture step and its difficulty (positive: harder structures gain more), with a permutation $p$ that is exact for four structures, where it cannot fall below $0.083$. Hardest third: the third of structures with the lowest noise-fill Dice, with the texture step recomputed on these structures only, for tasks with at least eight structures. $p$ of the step: two-sided domain-stratified sign-flip test on patients, as in \cref{tab:texture-steps}. Interface-bounded: $\rho>0$ in 3 of 7 training domains, significant in none.}
\label{tab:label-difficulty}
\end{table}

\begin{table}[t]
\centering
\footnotesize
\setlength{\tabcolsep}{3.5pt}
\begin{tabular}{@{}lcccc|cccc@{}}
\toprule
 & \multicolumn{4}{c|}{Noise-fill Dice (difficulty)} & \multicolumn{4}{c}{Texture step} \\
Region & T1w & T1-CE & T2w & FLAIR & T1w & T1-CE & T2w & FLAIR \\
\midrule
SNFH & 49.6 & 38.6 & 53.6 & 25.8 & $+6.8^{*}$ & $+20.3^{*}$ & $+5.1^{*}$ & $+4.8^{*}$ \\
ET & 26.1 & 12.0 & 31.7 & 25.4 & $+1.7^{*}$ & $+4.6^{*}$ & $+0.7$ & $-2.2^{*}$ \\
NETC & 20.2 & 11.7 & 21.5 & 20.1 & $+1.7$ & $+1.0$ & $+0.8$ & $-0.6$ \\
RC & 52.8 & 48.6 & 49.5 & 49.6 & $+1.3$ & $+3.9^{*}$ & $+2.3$ & $+0.2$ \\
\bottomrule
\end{tabular}
\caption{Glioma by tumor region, for each training domain: out-of-domain Dice under the noise fill (difficulty) and texture step (flat $\to$ texture fill). SNFH: surrounding non-enhancing FLAIR hyperintensity (the edema); ET: enhancing tumor; NETC: non-enhancing tumor core (necrosis and cysts); RC: resection cavity. $^{*}$: $p<0.05$, two-sided domain-stratified sign-flip test on patients as in \cref{tab:texture-steps}, Holm-corrected over the four regions within each training domain. Test patients: 70 (NETC 48--55, the patients with a defined NETC Dice: a non-enhancing core in the reference or in a prediction).}
\label{tab:glioma-regions}
\end{table}
 
\paragraph{All rungs.} \Cref{tab:ladder-full} gives the out-of-domain Dice of
the nine ladders rung by rung, with each step tested against the rung before
it. $k$-means significantly raises out-of-domain Dice in all nineteen training
domains, by $+3.5$ to $+65$ points, and the label remap significantly raises
it in fourteen. Averaged over the training domains of each task, the label
remap adds $+5.0$ on appearance-defined tasks and $+2.7$ on interface-bounded
ones, Voronoi sub-regions $+2.6$ and $+2.3$, and AugLab $+2.2$ and $+0.2$. We
test the group difference only for the texture step (\cref{tab:texture}). On
Mandible, HCC, Pancreas T1-CE and Brain FLAIR, the noise-fill rung is the
ladder's maximum.

\begin{table*}[t]
\centering
\small
\setlength{\tabcolsep}{3pt}
\begin{tabular}{lccccccccc}
\toprule
Rung & Glioma & Glioma & Glioma & Glioma & MS & MS & Breast & Breast & HCC \\
     & T1w & T1-CE & T2w & FLAIR & FLAIR & T1w & T1-CE & T2w & T1-CE \\
\midrule
Plain nnU-Net & 15.9 & 15.3 & 6.1 & 10.7 & 2.4 & 1.1 & 23.7 & 33.5 & 22.3 \\
+$k$-means & $37.4^{***}$ & $28.7^{***}$ & $37.8^{***}$ & $25.4^{***}$ & $11.2^{**}$ & $9.8^{**}$ & $28.8^{***}$ & $37.0^{***}$ & $30.5^{***}$ \\
+label remap & $40.7^{***}$ & $29.5^{*}$ & $39.6^{**}$ & 25.9 & $17.5^{**}$ & $22.4^{**}$ & 28.5 & $38.8^{***}$ & $38.8^{***}$ \\
+Voronoi & $38.8^{***}{\downarrow}$ & 29.4 & 40.7 & $31.1^{***}$ & 16.4 & $32.4^{**}$ & $29.2^{**}$ & 39.3 & $43.0^{***}$ \\
flat fill & $41.8^{***}$ & $33.7^{***}$ & $38.7^{**}{\downarrow}$ & $29.0^{***}{\downarrow}$ & $20.2^{*}$ & 29.6 & 29.0 & $39.8^{*}$ & $32.1^{***}{\downarrow}$ \\
texture fill & $44.8^{***}$ & $42.1^{***}$ & $41.2^{***}$ & 29.8 & $27.3^{**}$ & $40.0^{**}$ & $29.6^{*}$ & $41.9^{***}$ & 33.4 \\
+AugLab & 45.8 & $43.3^{*}$ & $46.1^{***}$ & $39.9^{***}$ & 30.6 & $36.4^{*}{\downarrow}$ & $34.7^{***}$ & 41.9 & $35.7^{**}$ \\
\bottomrule
\end{tabular}

\vspace{0.6em}
\begin{tabular}{lcccccccccc}
\toprule
Rung & Abdomen & Abdomen & Brain & Brain & Brain & Mandible & Pelvis & Pelvis & Pancreas & Pancreas \\
     & T1in & T2spir & T1w & FLAIR & DWI & CBCT & CT & MRI & T1-CE & T2w \\
\midrule
Plain nnU-Net & 16.8 & 17.9 & 13.6 & 26.4 & 34.6 & 39.4 & 0.7 & 10.4 & 35.6 & 4.9 \\
+$k$-means & $81.4^{***}$ & $76.0^{***}$ & $62.2^{**}$ & $63.3^{**}$ & $60.5^{**}$ & $64.6^{***}$ & $26.6^{***}$ & $59.8^{***}$ & $65.3^{***}$ & $66.1^{***}$ \\
+label remap & $85.4^{***}$ & $80.2^{***}$ & $62.9^{*}$ & 63.2 & $63.6^{**}$ & $65.6^{***}$ & $34.9^{***}$ & $68.0^{***}$ & $63.1^{***}{\downarrow}$ & 66.0 \\
+Voronoi & $84.7^{**}{\downarrow}$ & 79.7 & 63.1 & $64.1^{**}$ & $64.7^{**}$ & $69.8^{***}$ & $39.0^{**}$ & 69.1 & $70.1^{***}$ & $68.4^{***}$ \\
flat fill & $86.3^{***}$ & $84.4^{***}$ & $62.7^{*}{\downarrow}$ & $63.5^{*}{\downarrow}$ & $65.5^{*}$ & $67.7^{***}{\downarrow}$ & 39.2 & $72.7^{***}$ & $68.7^{***}{\downarrow}$ & 68.8 \\
texture fill & 86.6 & $85.0^{*}$ & $61.6^{**}{\downarrow}$ & $62.8^{*}{\downarrow}$ & 65.2 & 68.2 & 41.8 & 70.2 & $67.6^{***}{\downarrow}$ & 69.0 \\
+AugLab & $85.9^{**}{\downarrow}$ & 84.8 & 63.3 & 63.7 & $62.7^{**}{\downarrow}$ & 67.6 & $48.3^{**}$ & 71.6 & $65.4^{***}{\downarrow}$ & $67.6^{***}{\downarrow}$ \\
\bottomrule
\end{tabular}
\caption{Out-of-domain Dice (\%) at each rung of each ladder,
with the significance of each step against the rung above
it: $^{*}p<0.05$, $^{**}p<0.01$, $^{***}p<0.001$. Test: domain-stratified
sign-flip test on patients over the ladder's held-out pool, as in
\cref{tab:texture}, uncorrected within the ladder (\cref{tab:texture-steps} also
tests the texture step once per task). $\downarrow$ marks a significant
\emph{decrease}. Rungs: Plain nnU-Net; $+k$-means, $+$label remap and $+$Voronoi,
all three with noise fill; flat fill; texture fill, i.e.\ Palette; and $+$AugLab, i.e.\ Palette+AugLab. MS and Brain have eight test units each, so their smallest
attainable $p$ is $2/256=0.0078$ (at most two stars). The held-out
domains of Mandible and HCC all come from external cohorts.}
\label{tab:ladder-full}
\end{table*}

\begin{table*}[t]
\centering
\small
\setlength{\tabcolsep}{5pt}
\begin{tabular}{lccccccc}
\toprule
     & \multicolumn{6}{c}{Median seconds per epoch} & Ratio (same node) \\
\cmidrule(lr){2-7}\cmidrule(l){8-8}
Task & \makecell{Plain\\nnU-Net} & Palette & AugLab & \makecell{Palette+\\AugLab} & \makecell{SynthSeg-\\EM} & SRCSM
     & \makecell{Palette+AugLab /\\AugLab} \\
\midrule
Glioma   & 13.8 & 16.6 & 44.3 & 45.2 & 50.6 & 180.8 & 1.02 \\
MS       & 11.3 & 15.8 & 15.4 & 15.2 & 16.7 & 21.3 & 0.99 \\
Breast   & 11.9 & 15.2 & 15.4 & 15.0 & 17.2 & 23.3 & 0.97 \\
HCC      & 11.0 & 15.1 & 15.0 & 15.3 & 16.4 & 13.8 & 1.02 \\
Abdomen  & 13.7 & 16.4 & 26.3 & 27.5 & 32.8 & 30.5 & 1.05 \\
Brain    & 12.6 & 16.5 & 45.9 & 47.8 & 88.1 & 152.1 & 1.04 \\
Mandible & 14.1 & 14.8 & 15.8 & 15.6 & 18.7 & 22.4 & 0.99 \\
Pelvis   & 16.6 & 15.2 & 14.3 & 15.2 & 20.9 & 20.7 & 1.06 \\
Pancreas$^\dagger$& 22.8 & 25.6 & 25.1 & 26.3 & 28.8 & 24.5 & 1.05 \\
\midrule
geometric mean, $\times$ Palette & 0.84 & 1.00 & 1.31 & 1.34 & 1.61 & 2.04 & 1.02 \\
\bottomrule
\end{tabular}
\caption{Training cost: median seconds per epoch of each method (H100 GPUs;
$^\dagger$Pancreas on an L40S, so only its ratios compare with the other rows).
Plain nnU-Net, Palette, AugLab and Palette+AugLab share one node per task; SynthSeg-EM and
SRCSM ran on a second node of the same class. Bottom row: each method's epoch time relative to
Palette, geometric mean over tasks (SynthSeg-EM and SRCSM through the AugLab run of their own node).
Palette+AugLab adds $2\%$ to AugLab's epoch time. SynthSeg-noEM and Spine were not measured.}
\label{tab:latency}
\end{table*}
 \section{Texture fidelity per method}
\label{sec:suppl-ngf}

We compute NGF between a source scan $x$ and an augmented volume $y$ as the
mean, over a region $\Omega$, of the squared cosine between their image
gradients~\cite{haber2006ngf}:
\begin{equation}
  \mathrm{NGF}(x, y) = \frac{1}{|\Omega|} \sum_{v \in \Omega}
  \frac{(\nabla x_v \cdot \nabla y_v)^2}
       {\left(\|\nabla x_v\|^2 + \varepsilon^2\right)\left(\|\nabla y_v\|^2 + \varepsilon^2\right)},
  \label{eq:ngf}
\end{equation}
with 3D Sobel gradients and $\varepsilon = 10^{-5}$, which only prevents a
division by zero. The source scan is z-scored. $\Omega$ is the foreground of
the source scan (MR: intensities above $10\%$ of the 99th percentile; CT:
above $-500$ HU), eroded by $3$ voxels, without the voxels where the source
gradient is zero.

\Cref{tab:ngf} gives the per-task NGF values behind \cref{fig:ngf-methods},
each method measured as used in training (synthesis rate and training blur
included). AugLab keeps more source texture than SRCSM on average ($0.677$
vs.\ $0.656$), although SRCSM is slightly ahead on Breast and Pelvis. AugLab
keeps less than Palette on each task and far more than the label-generative
methods. Palette+AugLab keeps less than either of its parts ($0.646$, against
$0.877$ for Palette and $0.677$ for AugLab) and less than AugLab on eight of
the nine tasks, because AugLab's operators act on the remapped image.

\begin{table*}[t]
\centering
\footnotesize
\setlength{\tabcolsep}{3.5pt}
\begin{tabular}{lcccccccccc}
\toprule
Method & Glioma & MS & Breast & HCC & Abdomen & Brain & Mandible & Pelvis & Pancreas & Mean \\
\midrule
Palette & \textbf{88.8} & \textbf{89.2} & \textbf{85.6} & \textbf{89.9} & \textbf{85.7} & \textbf{82.7} & \textbf{91.1} & \textbf{87.9} & \textbf{88.3} & \textbf{87.7} \\
Palette+AugLab & 67.8 & 66.7 & 63.1 & 62.7 & 64.7 & 63.4 & 65.7 & 65.2 & 62.1 & 64.6 \\
AugLab & 69.6 & 69.7 & 65.0 & 70.1 & 67.3 & 66.1 & 64.9 & 65.4 & 70.9 & 67.7 \\
SRCSM & 67.0 & 67.6 & 65.1 & 68.4 & 63.3 & 61.0 & 64.8 & 65.9 & 67.8 & 65.6 \\
SynthSeg-EM & 45.5 & 40.4 & 42.1 & 43.3 & 46.9 & 45.3 & 42.6 & 42.4 & 45.9 & 43.8 \\
SynthSeg-noEM & 33.7 & 33.3 & 32.9 & 33.7 & 38.2 & 43.7 & 36.6 & 34.8 & 31.0 & 35.3 \\
flat fill & 77.2 & 71.6 & 74.5 & 72.4 & 78.6 & 76.8 & 60.8 & 68.3 & 73.3 & 72.6 \\
noise fill & 74.1 & 71.1 & 72.3 & 71.4 & 75.8 & 72.6 & 67.8 & 70.1 & 71.3 & 71.9 \\
\midrule
\multicolumn{11}{l}{\emph{every draw synthesized (probability 1)}} \\
Palette & 79.5 & 80.7 & 74.9 & 82.2 & 74.9 & 68.6 & 82.2 & 79.9 & 77.7 & 77.8 \\
flat fill & 49.9 & 40.9 & 46.0 & 41.2 & 50.6 & 52.8 & 21.1 & 34.2 & 41.8 & 42.1 \\
noise fill & 50.6 & 44.9 & 46.5 & 45.4 & 48.6 & 47.9 & 38.1 & 43.7 & 45.7 & 45.7 \\
\midrule
\emph{source image (no augmentation)} & 100.0 & 100.0 & 100.0 & 100.0 & 100.0 & 100.0 & 100.0 & 100.0 & 100.0 & 100.0 \\
\emph{isotropic noise} & 33.3 & 33.3 & 33.3 & 33.3 & 33.3 & 33.3 & 33.4 & 33.3 & 33.3 & 33.3 \\
\bottomrule
\end{tabular}
\caption{Texture fidelity per task: NGF similarity of the augmented volume to its source scan in \% (100\% = all texture kept, $\approx\!33\%$ = isotropic noise) on the nine tasks with the texture ablation (Spine has none), mean over training domains of the mean over scans ($16$--$20$ per domain, $5$ draws each). Each method is measured as used in training, synthesis probability and blur included. Palette (the texture fill), the flat fill and the noise fill (\cref{sec:suppl-ladder}) synthesize in half of the draws, Palette+AugLab applies Palette in half of the draws inside the full AugLab chain, and SRCSM and SynthSeg synthesize in every draw. A draw without synthesis keeps the source intensities. Gaussian blur and simulated low resolution are applied as in training. Where the augmented gradient is zero, as inside a flat-filled region, NGF is 0. Rows under \emph{every draw synthesized}: the same transforms with the synthesis probability set to 1, for reference (not tested). Reference rows: the source image itself (no augmentation) and i.i.d. noise. Bold: highest NGF per column. Palette keeps more texture than all other methods on each task (paired one-sided Wilcoxon over scans, Holm-corrected over the $63$ comparisons; largest significant $p=2.7\times10^{-3}$).}
\label{tab:ngf}
\end{table*}
 
\section{SynthSeg-EM at Palette's synthesis rate}
\label{sec:suppl-sem50}

SynthSeg synthesizes on every training iteration~\cite{billot2023synthseg},
as in \cref{tab:meta}, whereas Palette synthesizes on half of them. To check
that Palette's lead does not come from its synthesis rate alone, we retrained
SynthSeg-EM on all $21$ training domains with only the rate changed, from $1$
to $0.5$.

\begin{table}[t]
\centering
\footnotesize
\setlength{\tabcolsep}{1.6pt}
\resizebox{\linewidth}{!}{\begin{tabular}{@{}l*{10}{c}@{}}
\toprule
 & Gli. & MS & Bre. & HCC & Abd. & Brain & Man. & Spi. & Pel. & Pan. \\
\midrule
\multicolumn{11}{@{}l}{\emph{Dice (\%) $\uparrow$}} \\
SynthSeg-EM, 100\% & 43.1 & 33.9 & 39.6 & 34.9 & 84.0 & 66.1 & 76.3 & 80.6 & 62.5 & 67.9 \\
SynthSeg-EM, 50\%  & 38.3 & 29.9 & 39.4 & \textbf{43.5} & 82.5 & 65.0 & 77.0 & 80.3 & 65.3 & 68.7 \\
Palette                 & 43.7 & \textbf{41.1} & 40.3 & 36.3 & \textbf{86.4} & \textbf{67.0} & \textbf{78.3} & 82.1 & \textbf{65.7} & \textbf{70.6} \\
Palette+AugLab          & \textbf{45.9} & 38.5 & \textbf{41.2} & 36.9 & 85.9 & 66.7 & 77.7 & \textbf{82.3} & 65.6 & 68.2 \\
\csname @@input\endcsname sec/_suppl_sem50_indood.tex \bottomrule
\end{tabular}}
\caption{SynthSeg-EM synthesizing on every training iteration (as in \cref{tab:meta}) or on half of them, next to Palette and Palette+AugLab, on the ten tasks (task-level estimand of \cref{tab:meta}). The in-domain and out-of-domain Dice rows use the estimand of \cref{tab:suppl-ind-ood-dice-task}. Bold: best per column within each block.}
\label{tab:suppl-sem50}
\end{table}

Halving the rate does not improve SynthSeg-EM overall (\cref{tab:suppl-sem50}).
Half-rate SynthSeg-EM has a higher Dice in $9$ of $21$ training domains
(two-sided exact sign test, $p=0.66$). HCC is the exception, where it is the
best method. Instead, half-rate SynthSeg-EM trades out-of-domain for in-domain
Dice. It is higher in domain in $21$ of $21$ training domains and lower out of
domain in $16$ of $21$. Palette is higher than half-rate SynthSeg-EM in $16$ of
$21$ training domains in domain and in $15$ of $21$ out of domain (one-sided,
Holm over four tests, $p=0.04$ and $0.078$). Halving the rate thus brings
SynthSeg-EM closer to Palette in domain, but still below it, and SynthSeg-EM
matches Palette out of domain only at full rate.

\section{Training cost}
\label{sec:suppl-latency}

Training used NVIDIA L40S and H100 GPUs. One fold takes from under an hour (Abdomen, $200$ epochs) to about
three days (Glioma, $2500$ epochs). We timed one training run per method and task with the same plain
single-validation trainer, taking the median seconds per epoch over a 25-epoch
run (epochs 5--24), four runs per 4-GPU node, on 9 of the 10 tasks (Spine was
not measured; \cref{tab:latency}). Plain nnU-Net, Palette, AugLab and Palette+AugLab ran
on one node per task, so their ratios in \cref{tab:latency} are within one
node. Palette uses Plain nnU-Net's data-loader settings and Palette+AugLab uses
AugLab's. Palette alone takes $1.20$ times Plain nnU-Net's epoch time on geometric
mean ($0.92$ to $1.40$ across tasks). Integrated into AugLab, Palette adds $2\%$
($0.97$ to $1.06$), the size of the run-to-run spread of a repeated AugLab run
($0.98$ to $1.02$). SynthSeg-EM and SRCSM take $1.20$ and $1.52$ times
Palette+AugLab's epoch time on geometric mean ($1.61$ and $2.04$ times Palette's), each
ratio taken through the AugLab run of its own node. Adding AugLab to Palette multiplies its epoch time by $1.34$ on geometric mean ($0.96$ to $2.91$). On Glioma, Abdomen and Brain, Plain nnU-Net and Palette load
data with 16 to 64 CPU workers while the AugLab-based methods use none, which
makes AugLab 1.9 to 3.6 times slower than Plain nnU-Net there. Inference is the same nnU-Net for
all methods, except that SRCSM first histogram-matches each test image to the
training images (not timed).

\end{document}